\pdfoutput=1
\documentclass{article}

\usepackage{microtype}
\usepackage{graphicx}
\usepackage{booktabs}
\usepackage{multirow}
\usepackage{amsmath,amssymb,amsthm,mathtools}
\usepackage{bm}
\usepackage{xcolor}
\usepackage{enumitem}
\usepackage{placeins}
\usepackage{tikz}
\usetikzlibrary{arrows.meta,positioning,fit,backgrounds,calc}
\PassOptionsToPackage{hyphens}{url}
\usepackage{hyperref}
\usepackage{url}
\hypersetup{
  colorlinks=true,
  linkcolor=blue!45!black,
  citecolor=blue!45!black,
  urlcolor=blue!45!black,
  pdftitle={KV-Kashin: Codebook-Free Two-Bit KV-Cache Compression},
  pdfauthor={Talgat Daulbaev, Ivan Oseledets}
}

\usepackage[preprint]{icml2027}

\theoremstyle{plain}
\newtheorem{theorem}{Theorem}[section]
\newtheorem{proposition}[theorem]{Proposition}
\newtheorem{corollary}[theorem]{Corollary}
\theoremstyle{remark}

\newcommand{\method}{\textsc{KV-Kashin}}

\newcommand{\vect}[1]{\bm{#1}}
\newcommand{\mat}[1]{\bm{#1}}
\newcommand{\newterm}[1]{\textbf{#1}}

\newcommand{\figref}[1]{Figure~\ref{#1}}
\newcommand{\Figref}[1]{Figure~\ref{#1}}
\newcommand{\tabref}[1]{Table~\ref{#1}}
\newcommand{\Tabref}[1]{Table~\ref{#1}}
\newcommand{\secref}[1]{Section~\ref{#1}}
\newcommand{\Secref}[1]{Section~\ref{#1}}
\newcommand{\algref}[1]{Algorithm~\ref{#1}}
\newcommand{\Algref}[1]{Algorithm~\ref{#1}}
\newcommand{\thmref}[1]{Theorem~\ref{#1}}

\newcommand{\propref}[1]{Proposition~\ref{#1}}

\newcommand{\corref}[1]{Corollary~\ref{#1}}

\newcommand{\appref}[1]{Appendix~\ref{#1}}

\newcommand{\R}{\mathbb{R}}
\newcommand{\E}{\mathbb{E}}
\newcommand{\tr}{\operatorname{tr}}
\newcommand{\diag}{\operatorname{diag}}
\newcommand{\sign}{\operatorname{sign}}
\newcommand{\softmax}{\operatorname{softmax}}
\newcommand{\KL}{\mathrm{KL}}
\newcommand{\Var}{\operatorname{Var}}
\newcommand{\Cov}{\operatorname{Cov}}

\DeclareMathOperator*{\argmin}{arg\,min}
\newcommand{\bpe}{\text{bpe}}

\newcommand{\codec}{\mathcal{Q}}
\newcommand{\surr}{\mathcal{J}}
\newcommand{\gC}{\mathcal{C}}
\newcommand{\gD}{\mathcal{D}}
\newcommand{\gG}{\mathcal{G}}

\newcommand{\vk}{\vect{k}}
\newcommand{\vq}{\vect{q}}
\newcommand{\vy}{\vect{y}}
\newcommand{\vs}{\vect{s}}
\newcommand{\vr}{\vect{r}}
\newcommand{\vh}{\vect{h}}
\newcommand{\vg}{\vect{g}}
\newcommand{\ve}{\vect{e}}
\newcommand{\vw}{\vect{w}}
\newcommand{\va}{\vect{a}}
\newcommand{\vz}{\vect{z}}
\newcommand{\vx}{\vect{x}}
\newcommand{\vc}{\vect{c}}
\newcommand{\vp}{\vect{p}}
\newcommand{\vu}{\vect{u}}
\newcommand{\vv}{\vect{v}}
\newcommand{\vmu}{\vect{\mu}}
\newcommand{\veps}{\vect{\varepsilon}}
\newcommand{\veta}{\vect{\eta}}
\newcommand{\valpha}{\vect{\alpha}}

\newcommand{\mA}{\mat{A}}
\newcommand{\mB}{\mat{B}}
\newcommand{\mE}{\mat{E}}
\newcommand{\mC}{\mat{C}}
\newcommand{\mD}{\mat{D}}
\newcommand{\mF}{\mat{F}}
\newcommand{\mG}{\mat{G}}
\newcommand{\mH}{\mat{H}}
\newcommand{\mI}{\mat{I}}

\newcommand{\mM}{\mat{M}}
\newcommand{\mN}{\mat{N}}
\newcommand{\mP}{\mat{P}}
\newcommand{\mQ}{\mat{Q}}
\newcommand{\mR}{\mat{R}}

\newcommand{\mU}{\mat{U}}
\newcommand{\mV}{\mat{V}}
\newcommand{\mW}{\mat{W}}
\newcommand{\mX}{\mat{X}}
\newcommand{\mY}{\mat{Y}}
\newcommand{\mZ}{\mat{Z}}
\newcommand{\mSigma}{\mat{\Sigma}}

\icmltitlerunning{KV-Kashin: Codebook-Free Two-Bit KV-Cache Compression}

\makeatletter
\renewcommand{\printAffiliationsAndNotice}[1]{\global\icml@noticeprintedtrue%
  \stepcounter{@affiliationcounter}%
  {\let\thefootnote\relax\footnotetext{\hspace*{-\footnotesep}\ificmlshowauthors #1\fi%
      \forloop{@affilnum}{1}{\value{@affilnum} < \value{@affiliationcounter}}{%
        \ifnum\value{@affilnum}>1; \fi%
        \textsuperscript{\arabic{@affilnum}}\ifcsname @affilname\the@affilnum\endcsname%
          \csname @affilname\the@affilnum\endcsname%
        \else
          {\bf AUTHORERR: Missing \textbackslash{}icmlaffiliation.}%
        \fi
      }.%
      \ifdefined\icmlcorrespondingauthor@text
         { }Correspondence to: \icmlcorrespondingauthor@text.%
      \fi

      \ \\
      \Notice@String
    }
  }
}
\makeatother

\begin{document}
\twocolumn[
\icmltitle{KV-Kashin: Codebook-Free Two-Bit KV-Cache Compression}
\begin{icmlauthorlist}
\icmlauthor{Talgat Daulbaev}{axxx,aai,ligand}
\icmlauthor{Ivan Oseledets}{axxx,msu}
\end{icmlauthorlist}

\icmlaffiliation{axxx}{AXXX, Moscow, Russia}
\icmlaffiliation{aai}{Applied AI Institute, Moscow, Russia}
\icmlaffiliation{ligand}{Ligand Pro, Moscow, Russia}
\icmlaffiliation{msu}{Moscow State University, Moscow, Russia}
\icmlkeywords{KV cache, quantization, attention}

\vskip 0.3in
]

\printAffiliationsAndNotice{}

\begin{abstract}
Most two-bit KV-cache key quantizers either choose rotations under a white-noise assumption, which degrades sharply on hard two-bit retrieval, or rely on vector-quantization codebooks that add decode-time table lookups.
We introduce \method{}, a decode-lookup-free two-bit key quantizer that represents each key as two sign vectors plus packed scalar gains in fixed randomized-DCT bases ($2.125$ bits/element at head dimension $d{=}128$, extending to $3$--$4$ bits).
It combines a query-weighted sign-refinement encoder, which sharply improves over greedy encoding, with a closed-form per-head transform update fitted to the quantizer's measured attention-weighted error.
In our packed SGLang server on one H200 GPU, \method{} expands KV capacity by $6.9\times$ over BF16, achieving up to $1.3\times$ end-to-end throughput and over $1.35\times$ (up to $2.26\times$) steady-state decode speedup on cold max-batch workloads ($\sim 1.5\times$ faster decode than NOVA-KV).
Paired with two-bit values, it achieves the lowest 32K WikiText-2 perplexity among two-bit methods, leads every transform baseline on 32K RULER-13 by over $7$ points, and matches codebook-based NOVA-KV ($90.8\%$ vs.\ $90.1\%$).
\end{abstract}

\section{Introduction}
\label{sec:intro}

Autoregressive language models store a key and a value vector for every past token in every layer.
At long contexts and large batch sizes, this key--value (KV) cache, rather than the model weights, dominates GPU memory and memory bandwidth~\citep{kivi2024,kvquant2024}.
Compressing keys to roughly two bits per element (\bpe) frees most of that memory, but any error in a stored key perturbs every later attention dot product.

\begin{figure*}[t]
\centering
\includegraphics[width=0.75\textwidth]{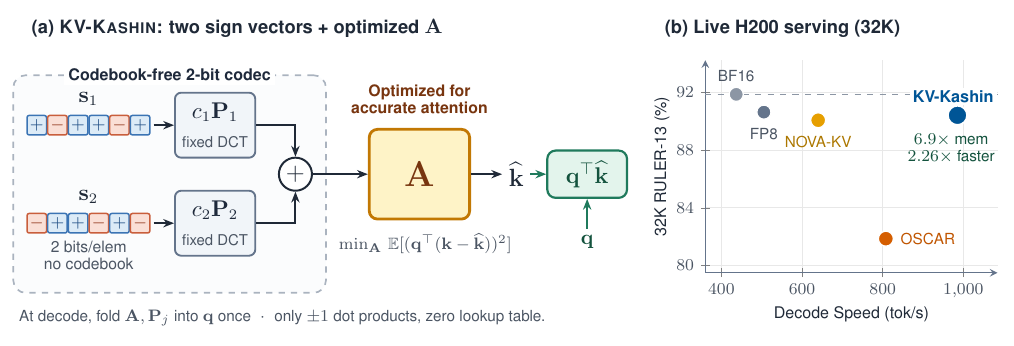}
\vspace{-3.2mm}
\caption{\textbf{(a)} \method{} represents each key as two $\pm 1$ sign vectors in fixed randomized-DCT bases $\mP_1,\mP_2$ (a codebook-free two-bit codec) mapped by a per-head matrix $\mA$ optimized for accurate attention logits via a closed-form surrogate (\secref{sec:closed_form}); at decode time, folding $\mA,\mP_j$ into $\vq$ once avoids key reconstruction and table lookups. \textbf{(b)} On live 32K \texttt{Qwen3-8B} serving in SGLang (solo H200, \tabref{tab:serving_main}), \method{} achieves $6.91\times$ BF16 capacity and $2.26\times$ steady decode ($1.54\times$ faster than codebook-based NOVA-KV) while matching its retrieval accuracy.}
\label{fig:hero}
\vspace{-4.2mm}
\end{figure*}

Transform quantizers such as QuaRot~\citep{quarot2024}, WUSH-KV~\citep{wushkv2026}, OSCAR~\citep{oscar2026}, and TurboQuant~\citep{turboquant2026} apply a linear transform to keys and quantize coordinates independently.
They choose the transform from key/query moments or a white-noise model without seeing the quantizer's actual error.
At two bits, scalar coordinate quantization corrupts active query subspaces; on the hardest 32K multi-key retrieval task (\texttt{mk3}), WUSH-KV, OSCAR, TurboQuant, and OptR~\citep{optr2026} drop to $3$--$39\%$ vs.\ $99\%$ for BF16 (\tabref{tab:ruler_32k_tasks}, \appref{app:qwen3_extended}).

Vector quantizers such as CommVQ~\citep{commvq2025} and NOVA-KV~\citep{novakv2026} recover retrieval accuracy with a learned codebook, but pay at decode time with codebook lookups on a memory-bound path, and post-RoPE VQ codebooks break under context-length extrapolation.

We propose \method{}, a codebook-free key quantizer with no decode-time lookups (\figref{fig:hero}).
For each KV head, we apply a learned invertible matrix $\mA$ and approximate the transformed key as a sum of $J$ binary terms in fixed sign-randomized DCT bases~\citep{kashin2025accelerated}.
A greedy pass picks one sign vector and scalar gain per term, subtracts it, and continues on the residual.
We then refine the signs with fast single-sign flips to cut query-weighted logit error well below greedy encoding (\secref{sec:sys_whitening}, \appref{app:calib_alg}). Each key stores $J$ sign vectors and packed gains ($2.125$~\bpe\ at $J{=}2$, head dim $d{=}128$; $3$--$4$-bit in \tabref{tab:higher_bit_app}, \appref{app:qwen3_extended}).
We implement this pipeline with fused Triton and Hopper WGMMA encoder kernels and a packed SGLang server that scores cached keys directly without reconstructing them.

Because query-weighted sign refinement makes residuals strongly anisotropic, we fit $\mA$ directly to measured error with a gradient-free closed-form update over invertible matrices $\mathrm{GL}_d(\R)$ (\propref{prop:closed_form}, \secref{sec:closed_form}).
Starting from WUSH-KV's white-noise transform $\mA_0$, we measure its empirical error covariance $\mN(\mA_0)$, compute an error-aware update $\mA_1$, and pick the best candidate per head ($\mI$, $\mA_0$, $\mA_1$, or optional further steps) on held-out sequences.

On \texttt{Qwen3-8B}, \method{} matches codebook-based NOVA-KV on 32K RULER-13 ($90.79\%$ vs.\ $90.06\%$ under shared NOVA INT2 values), beats every transform baseline by at least $7.78$ points, and hits the lowest point-estimate two-bit WikiText-2 PPL ($8.11$--$8.12$ at 32K; \tabref{tab:qwen3_controlled}).
Both pieces matter: even without a transform ($\mA{=}\mI$), our sign quantizer reaches $82.84\%$ on 32K RULER-13 (beating all transform baselines except OptR), and per-head error-aware calibration cuts 32K attention KL by $44\%$ ($45\%$ for $\mA_1$) while closing nearly half the remaining gap from $\mA_0$ to BF16 (\secref{sec:exp_ablations}).
These overall gains over baselines carry over across larger grouped-query (GQA), Llama, sliding-window, and multi-head latent attention (MLA) models, and the same closed-form step improves plain scalar INT2, though two-bit retrieval still trails BF16 on Llama and 64K contexts.

Our main contributions are:
\begin{itemize}[leftmargin=1.25em,itemsep=1.2pt,parsep=0pt,topsep=1.2pt,partopsep=0pt]
\item \textbf{A decode-lookup-free two-bit key quantizer with query-weighted sign refinement} (Sections~\ref{sec:codec} and~\ref{sec:sys_whitening}, \algref{alg:rank1_polish_app}, \appref{app:calib_alg}).
Each key stores two sign vectors in fixed randomized-DCT bases~\citep{kashin2025accelerated} plus 16-bit gains ($2.125$~\bpe\ at $d{=}128$).
Greedy initialization cuts expected squared error by $>40\%$ per term ($d{=}2^m$; \propref{prop:codec_contraction}); sign refinement cuts 2K normalized logit MSE (NMSE) by $55\%$ over greedy.
\item \textbf{Closed-form error-aware calibration} (\secref{sec:closed_form}).
We derive the closed-form $\mathrm{GL}_d(\R)$ transform update under measured error covariance $\mN(\mA)$, paired with held-out per-head selection.
It reduces to WUSH-KV's white-noise transform $\mA_0$ when quantization error is isotropic, and cuts 32K attention KL by $45\%$ in one step when refinement makes error anisotropic, with per-head selection guarding near-isotropic heads.
\item \textbf{Fused encoders and packed SGLang serving} (\secref{sec:systems}).
Fused Triton and Hopper WGMMA kernels speed up encoding by up to $26.4\times$ on \texttt{Qwen3-8B} and $37.3\times$ on \texttt{GPT-OSS-20B} over eager PyTorch.
In packed SGLang on an H200, \method{} stores $6.91\times$ more tokens than BF16, achieving $1.33\times$ higher cold max-batch 32K throughput ($2.26\times$ steady decode) by fitting larger batches.
\end{itemize}

\section{Method}
\label{sec:method}

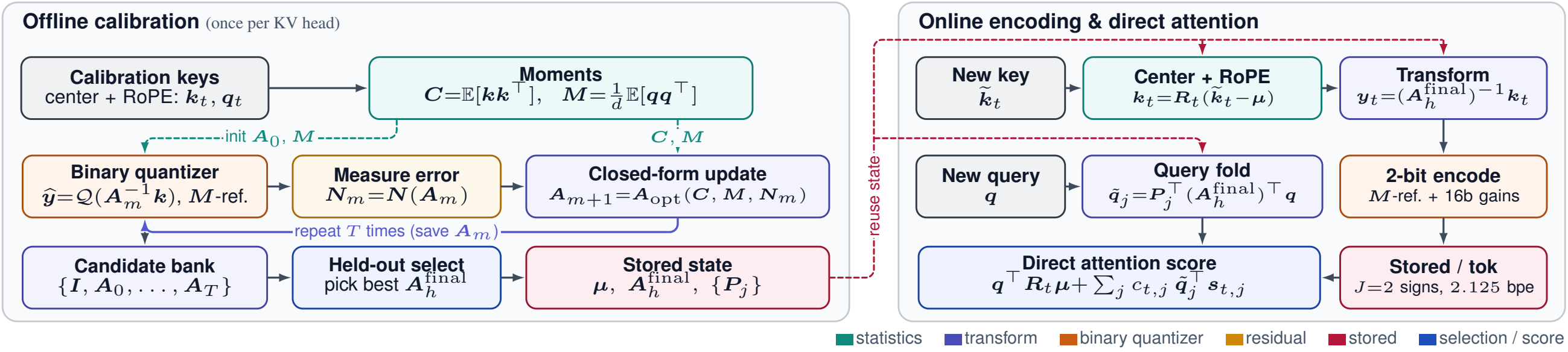
\begin{figure*}[t]
\centering
\begin{tikzpicture}[
    x=1mm, y=1mm,
    font=\sffamily\fontsize{5.9}{6.6}\selectfont,
    line cap=round,
    line join=round,
    box/.style={
        rounded corners=1.1mm,
        draw=#1!68!black,
        fill=#1!8,
        text=KInk,
        line width=0.55pt,
        align=center,
        inner xsep=0.65mm,
        inner ysep=0.45mm,
        outer sep=0pt
    },
    neutral/.style={box=KSlate},
    stat/.style={box=KTeal},
    transform/.style={box=KIndigo},
    codec/.style={box=KOrange},
    residual/.style={box=KAmber},
    cache/.style={box=KRose},
    score/.style={box=KBlue},
    flow/.style={-{Latex[length=1.35mm,width=0.95mm]}, line width=0.62pt,
                 draw=KSlate!88!black, shorten >=0.4pt, shorten <=0.25pt},
    loop/.style={-{Latex[length=1.35mm,width=0.95mm]}, line width=0.65pt,
                 draw=KIndigo!85!black, shorten >=0.4pt, shorten <=0.25pt,
                 rounded corners=0.9mm},
    aux/.style={-{Latex[length=1.3mm,width=0.92mm]}, line width=0.58pt,
                draw=KTeal!75!black, dash pattern=on 1.5pt off 1.0pt,
                shorten >=0.4pt, shorten <=0.25pt, rounded corners=0.9mm},
    reuse/.style={-{Latex[length=1.3mm,width=0.92mm]}, line width=0.58pt,
                  draw=KRose!78!black, dash pattern=on 1.5pt off 1.0pt,
                  shorten >=0.4pt, shorten <=0.25pt, rounded corners=0.9mm},
    lbl/.style={font=\sffamily\fontsize{5.1}{5.6}\selectfont, text=KSlate!92!black,
                fill=KBg, inner sep=0.6pt, outer sep=0pt},
    panel/.style={rounded corners=1.6mm, fill=KBg, draw=KSlate!32, line width=0.52pt},
    title/.style={font=\sffamily\bfseries\fontsize{6.5}{7.1}\selectfont, text=KInk, inner sep=0pt, outer sep=0pt}
]

\definecolor{KInk}{HTML}{0F172A}
\definecolor{KSlate}{HTML}{475569}
\definecolor{KIndigo}{HTML}{6366F1}
\definecolor{KTeal}{HTML}{14B8A6}
\definecolor{KOrange}{HTML}{F97316}
\definecolor{KAmber}{HTML}{F59E0B}
\definecolor{KRose}{HTML}{E11D48}
\definecolor{KBlue}{HTML}{2563EB}
\definecolor{KBg}{HTML}{F8FAFC}

\pgfmathsetmacro{\FW}{scalar(\linewidth)/1mm-0.2}
\pgfmathsetmacro{\GAP}{5.4}
\pgfmathsetmacro{\LW}{92.8}
\pgfmathsetmacro{\RW}{\FW-\GAP-\LW}

\pgfmathsetmacro{\pL}{2.2}
\pgfmathsetmacro{\gL}{2.8}
\pgfmathsetmacro{\wLA}{26.8}
\pgfmathsetmacro{\wLB}{22.8}
\pgfmathsetmacro{\wLC}{\LW-2*\pL-2*\gL-\wLA-\wLB}
\pgfmathsetmacro{\LxA}{\pL+\wLA/2}
\pgfmathsetmacro{\LxB}{\pL+\wLA+\gL+\wLB/2}
\pgfmathsetmacro{\LxC}{\pL+\wLA+\gL+\wLB+\gL+\wLC/2}
\pgfmathsetmacro{\wLBC}{\wLB+\gL+\wLC}
\pgfmathsetmacro{\LxBC}{\pL+\wLA+\gL+\wLBC/2}

\pgfmathsetmacro{\oR}{\LW+\GAP}
\pgfmathsetmacro{\pR}{2.2}
\pgfmathsetmacro{\gR}{2.4}
\pgfmathsetmacro{\wRA}{15.8}
\pgfmathsetmacro{\wRB}{25.8}
\pgfmathsetmacro{\wRC}{\RW-2*\pR-2*\gR-\wRA-\wRB}
\pgfmathsetmacro{\RxA}{\oR+\pR+\wRA/2}
\pgfmathsetmacro{\RxB}{\oR+\pR+\wRA+\gR+\wRB/2}
\pgfmathsetmacro{\RxC}{\oR+\pR+\wRA+\gR+\wRB+\gR+\wRC/2}
\pgfmathsetmacro{\wRAB}{\wRA+\gR+\wRB}
\pgfmathsetmacro{\RxAB}{\oR+\pR+\wRAB/2}
\pgfmathsetmacro{\gutX}{\LW+\GAP/2}

\pgfmathsetmacro{\botY}{3.2}
\pgfmathsetmacro{\panH}{35.0}
\pgfmathsetmacro{\topY}{\botY+\panH}
\pgfmathsetmacro{\bH}{6.8}
\pgfmathsetmacro{\rOne}{\topY-9.4}
\pgfmathsetmacro{\rTwo}{\topY-20.2}
\pgfmathsetmacro{\rThree}{\topY-30.2}
\pgfmathsetmacro{\chBus}{\topY-4.1}
\pgfmathsetmacro{\chTop}{\topY-14.9}
\pgfmathsetmacro{\chBot}{\topY-25.2}

\begin{scope}[on background layer]
    \draw[panel] (0,\botY) rectangle (\LW,\topY);
    \draw[panel] (\oR,\botY) rectangle (\FW,\topY);
\end{scope}

\node[title, anchor=north west] at (2.2,\topY-1.15) {Offline calibration \normalfont\fontsize{5.3}{5.8}\selectfont\textcolor{KSlate}{(once per KV head)}};
\node[title, anchor=north west] at (\oR+2.2,\topY-1.15) {Online encoding \& direct attention};

\node[neutral, minimum width=\wLA*1mm, minimum height=\bH mm, text width=\wLA*1mm-1.0mm] (cal)
    at (\LxA,\rOne) {\textbf{Calibration keys}\\[-0.2mm]center + RoPE: $\vk_t,\vq_t$};
\node[stat, minimum width=42mm, minimum height=\bH mm, align=center] (stats)
    at (\LxBC,\rOne) {\textbf{Moments}\\[-0.1mm]$\mC{=}\E[\vk\vk^\top],\;\; \mM{=}\frac{1}{d}\E[\vq\vq^\top]$};

\node[codec, minimum width=\wLA*1mm, minimum height=\bH mm, align=center] (codec)
    at (\LxA,\rTwo) {\textbf{Binary quantizer}\\[-0.2mm]$\widehat{\vy}{=}\codec(\mA_m^{-1}\vk)$, $\mM$-ref.};
\node[residual, minimum width=\wLB*1mm, minimum height=\bH mm, align=center] (noise)
    at (\LxB,\rTwo) {\textbf{Measure error}\\[-0.2mm]$\mN_m{=}\mN(\mA_m)$};
\node[transform, minimum width=\wLC*1mm, minimum height=\bH mm, align=center] (update)
    at (\LxC,\rTwo) {\textbf{Closed-form update}\\[-0.2mm]{\fontsize{5.4}{6.0}\selectfont $\mA_{m+1}{=}\mA_{\mathrm{opt}}(\mC,\mM,\mN_m)$}};

\node[transform, minimum width=\wLA*1mm, minimum height=\bH mm, align=center] (cand)
    at (\LxA,\rThree) {\textbf{Candidate bank}\\[-0.2mm]$\{\mI,\mA_0,\ldots,\mA_T\}$};
\node[score, minimum width=\wLB*1mm, minimum height=\bH mm, align=center] (select)
    at (\LxB,\rThree) {\textbf{Held-out select}\\[-0.2mm]pick best $\mA_h^{\mathrm{final}}$};
\node[cache, minimum width=\wLC*1mm, minimum height=\bH mm, align=center] (fixed)
    at (\LxC,\rThree) {\textbf{Stored state}\\[-0.2mm]$\vmu,\;\mA_h^{\mathrm{final}},\;\{\mP_j\}$};

\node[neutral, minimum width=\wRA*1mm, minimum height=\bH mm, text width=\wRA*1mm-0.8mm] (newkey)
    at (\RxA,\rOne) {\textbf{New key}\\[-0.2mm]$\widetilde{\vk}_t$};
\node[stat, minimum width=\wRB*1mm, minimum height=\bH mm, text width=\wRB*1mm-1.0mm] (center)
    at (\RxB,\rOne) {\textbf{Center + RoPE}\\[-0.2mm]{\fontsize{5.4}{6.0}\selectfont $\vk_t{=}\mR_t(\widetilde{\vk}_t{-}\vmu)$}};
\node[transform, minimum width=\wRC*1mm, minimum height=\bH mm, text width=\wRC*1mm-0.9mm] (map)
    at (\RxC,\rOne) {\textbf{Transform}\\[-0.2mm]{\fontsize{5.2}{5.8}\selectfont $\vy_t{=}(\mA_h^{\mathrm{final}})^{-1}\vk_t$}};

\node[neutral, minimum width=\wRA*1mm, minimum height=\bH mm, text width=\wRA*1mm-0.8mm] (query)
    at (\RxA,\rTwo) {\textbf{New query}\\[-0.2mm]$\vq$};
\node[transform, minimum width=\wRB*1mm, minimum height=\bH mm, text width=\wRB*1mm-0.8mm] (qprep)
    at (\RxB,\rTwo) {\textbf{Query fold}\\[-0.2mm]{\fontsize{5.1}{5.7}\selectfont $\tilde{\vq}_j{=}\mP_j^\top(\mA_h^{\mathrm{final}})^\top\vq$}};
\node[codec, minimum width=\wRC*1mm, minimum height=\bH mm, text width=\wRC*1mm-0.9mm] (encode)
    at (\RxC,\rTwo) {\textbf{2-bit encode}\\[-0.2mm]{\fontsize{5.2}{5.8}\selectfont $\mM$-ref.\ + 16b gains}};

\node[score, minimum width=\wRAB*1mm, minimum height=\bH mm, align=center] (score)
    at (\RxAB,\rThree) {\textbf{Direct attention score}\\[-0.1mm]$\vq^\top\mR_t\vmu{+}\sum_j c_{t,j}\,\tilde{\vq}_j^\top\vs_{t,j}$};
\node[cache, minimum width=\wRC*1mm, minimum height=\bH mm, text width=\wRC*1mm-0.9mm] (stored)
    at (\RxC,\rThree) {\textbf{Stored / tok}\\[-0.2mm]{\fontsize{5.1}{5.7}\selectfont $J{=}2$ signs, $2.125$ \bpe}};

\draw[flow] (cal.east) -- (stats.west);
\draw[flow] (codec.east) -- (noise.west);
\draw[flow] (noise.east) -- (update.west);
\draw[flow] (cand.east) -- (select.west);
\draw[flow] (select.east) -- (fixed.west);

\draw[aux] (\LxB,\rOne-\bH/2) -- (\LxB,\chTop) -- (\LxA,\chTop) -- (codec.north);
\draw[aux] (\LxC,\rOne-\bH/2) -- (update.north);
\node[lbl, text=KTeal!75!black] at ({(\LxA+\LxB)/2},\chTop) {init $\mA_0$, $\mM$};
\node[lbl, text=KTeal!75!black] at (\LxC,\chTop) {$\mC,\mM$};

\draw[loop] (update.south) -- (\LxC,\chBot) -- (\LxA,\chBot) -- (codec.south);
\draw[flow] (\LxA,\chBot) -- (cand.north);
\node[lbl, text=KIndigo!85!black] at (\LxB,\chBot) {repeat $T$ times (save $\mA_m$)};

\draw[flow] (newkey.east) -- (center.west);
\draw[flow] (center.east) -- (map.west);
\draw[flow] (map.south) -- (encode.north);
\draw[flow] (encode.south) -- (stored.north);
\draw[flow] (query.east) -- (qprep.west);
\draw[flow] (qprep.south) -- (qprep.south |- score.north);
\draw[flow] (stored.west) -- (score.east);

\draw[reuse, -] (fixed.east) -- (\gutX,\rThree) -- (\gutX,\chBus) -- (\RxC,\chBus);
\draw[reuse] (\RxB,\chBus) -- (center.north);
\draw[reuse] (\RxC,\chBus) -- (map.north);
\draw[reuse] (\gutX,\chTop) -- (\RxB,\chTop) -- (qprep.north);
\node[lbl, fill=white, text=KRose!78!black, rotate=90, inner sep=0.65pt]
    at (\gutX,{(\rOne+\rThree)/2-1.4}) {reuse state};

\node[anchor=north east, font=\sffamily\fontsize{5.4}{6.0}\selectfont, text=KSlate, inner sep=0pt]
    at (\FW,\botY-0.95)
    {\textcolor{KTeal!75!black}{\rule[-0.2mm]{1.9mm}{1.2mm}}\,statistics
     \quad
     \textcolor{KIndigo!75!black}{\rule[-0.2mm]{1.9mm}{1.2mm}}\,transform
     \quad
     \textcolor{KOrange!80!black}{\rule[-0.2mm]{1.9mm}{1.2mm}}\,binary quantizer
     \quad
     \textcolor{KAmber!85!black}{\rule[-0.2mm]{1.9mm}{1.2mm}}\,residual
     \quad
     \textcolor{KRose!80!black}{\rule[-0.2mm]{1.9mm}{1.2mm}}\,stored
     \quad
     \textcolor{KBlue!80!black}{\rule[-0.2mm]{1.9mm}{1.2mm}}\,selection / score};
\end{tikzpicture}%
\vspace{-0.8mm}
\caption{Full \method{} calibration and serving pipeline.
Offline, our $\mM$-weighted ($\mM$: query sensitivity) binary quantizer encodes centered calibration keys to measure error covariance $\mN_m$, updating $\mA_m$ in closed form from $(\mC,\mM,\mN_m)$ before held-out per-head selection.
Online, each key (minus pre-RoPE mean $\vmu$) is stored as $J{=}2$ sign vectors $\vs_{t,j}$ in fixed DCT bases $\mP_j$ plus 16-bit gains $c_{t,j}$ ($2.125$~\bpe\ at $d{=}128$); one query fold $\tilde{\vq}_j$ scores all cached keys directly without reconstruction. Precomputed state also holds whitening/Gram matrices $\mR,\mH_{jk}$ (\secref{sec:sys_whitening}).}
\label{fig:overview}
\vspace{-3.8mm}
\end{figure*}

\method{} leaves model weights frozen and replaces only key storage, pairing with any value quantizer (\secref{sec:exp_setup}).
We keep values outside our method because key errors pass through softmax, while value errors enter linearly (\propref{prop:attention_stability}), where rotated scalar INT2 already incurs minimal loss (\appref{app:qwen3_extended}).
\Figref{fig:overview} outlines the pipeline: query-weighted objective (\secref{sec:attention_metric}), binary quantizer and direct scoring (\secref{sec:codec}), and error-aware transform updates with pre-RoPE centering (\secref{sec:closed_form}).

\subsection{Query-Weighted Quantization Objective}
\label{sec:attention_metric}

Replacing a stored key $\vk\in\R^d$ by its quantized approximation $\widehat{\vk}$ (error $\ve(\vk):=\vk-\widehat{\vk}$) perturbs the scaled logit $z(\vq,\vk)=\frac{1}{\sqrt{d}}\vq^\top\vk$ by $\delta z=\frac{1}{\sqrt{d}}\vq^\top\ve(\vk)$, so errors along frequent query directions distort logits most.

Under grouped-query attention (GQA)~\citep{ainslie2023gqa}, uniformly pooling a KV head's query heads into $P_Q$ (keys: $P_K$) defines the \newterm{query sensitivity matrix} $\mM := \frac{1}{d}\E_{\vq\sim P_Q}[\vq\vq^\top]$ and expected squared logit error
\begin{equation}
L_M := \E_{\vk\sim P_K}\!\left[\ve(\vk)^\top \mM \ve(\vk)\right]
= \E_{\vq\sim P_Q,\,\vk\sim P_K}\!\left[(\delta z)^2\right],
\label{eq:M_loss_v2}
\end{equation}
treating $\vq$ and $\vk$ as independent during calibration.
In \propref{prop:attention_stability} (\appref{app:attention_stability}), $L_M$ still bounds correlated logit error under bounded conditional correlation ($\mM(\vk)\preceq C_{\mathrm{corr}}\mM$), while worst-case logit-error spread $\Delta_\infty$ bounds softmax and output distortion with length-independent constants (bridging $L_M$ to $\Delta_\infty$ depends on tail behavior and length).
Because real queries and keys correlate (especially on needle-in-a-haystack retrieval, \citealp{hsieh2024ruler}), we also measure causal logit error and attention KL directly in \secref{sec:exp_ablations}.

\subsection{Randomized-DCT Sign Quantization}
\label{sec:codec}

Given an invertible per-head transform $\mA \in \mathrm{GL}_d(\R)$ (fit in \secref{sec:closed_form}), we map keys into quantizer coordinates $\vy = \mA^{-1}\vk$ and expand $\vy$ over $J$ fixed orthogonal \newterm{basis patterns} $\mP_1,\ldots,\mP_J \in \R^{d\times d}$ as
\begin{equation}
\codec(\vy) = \sum_{j=1}^{J} c_j \mP_j \vs_j,
\quad
\vs_j \in \{-1,+1\}^d,\; c_j \ge 0,
\label{eq:codec_v2}
\end{equation}
with reconstructed key $\widehat{\vk} = \mA\codec(\vy)$.
Following \citet{kashin2025accelerated}, each pattern ($j=1,\ldots,J$) applies random sign flips in the orthonormal DCT-II basis $\mD$:
\begin{equation}
\mP_j = \mD^\top \diag(\veps_j) \mD,
\quad
\veps_j \stackrel{\mathrm{i.i.d.}}{\sim} \mathrm{Unif}(\{-1,+1\}^d).
\label{eq:dct_v2}
\end{equation}
The masks $\veps_j$ are sampled once per KV head and kept fixed; each symmetric orthogonal $\mP_j$ spreads coordinate energy evenly so that, unlike scalar INT2's 4 independent levels per coordinate, each binary plane $\mP_j\vs_j$ acts as a codebook-free directional code across all $d$ coordinates jointly, and the second plane encodes the residual.
We use $J{=}2$ by default ($J{\in}\{3,4\}$ in \appref{app:qwen3_extended}), storing only $(\vs_j, c_j)$ for each key.

\paragraph{Greedy initialization and sign refinement.}
Starting from $\vr_0=\vy$, a greedy pass selects for each $j=1,\ldots,J$ the sign vector and gain minimizing squared Euclidean distance to the residual $\vr_{j-1}$:
\begin{equation}
\begin{aligned}
\vs_j &= \sign(\mP_j^\top \vr_{j-1}), \qquad c_j = \frac{\|\mP_j^\top \vr_{j-1}\|_1}{d}, \\
\vr_j &= \vr_{j-1} - c_j \mP_j \vs_j.
\end{aligned}
\label{eq:greedy_v2}
\end{equation}
Since $\mP_j$ is orthogonal, \eqref{eq:greedy_v2} (with $\sign(0){:=}{+}1$) is the exact $\ell_2$ optimum over $(\vs_j,c_j)$, matching biased DRIVE~\citep{drive2021} at $J{=}1$.
\begin{proposition}[Expected error decay of greedy initialization]
\label{prop:codec_contraction}
Let $\mP_j=\mU^\top\diag(\veps_j)\mU$ for any $d{\times}d$ orthogonal matrix $\mU$ and independent uniform sign masks $\veps_1,\ldots,\veps_J\in\{-1,+1\}^d$.
Define the row spread
\begin{equation*}
\beta(\mU):=\min_{1\le k\le d}\frac{\|\mU_{k,:}\|_1}{\sqrt{d}}\in\left[\frac{1}{\sqrt{d}},\,1\right],
\end{equation*}
which measures how evenly $\mU$ spreads energy across coordinates ($1/\sqrt{d}$ for the identity, $1$ for flat matrices such as Hadamard).
Then $J$ greedy steps~\eqref{eq:greedy_v2} achieve geometric expected squared-error decay:
\begin{equation}
\boxed{
\E_{\veps}\!\left[\|\vr_J\|_2^2\right] \le \left(1-\frac{\beta(\mU)^2}{2}\right)^{\!J}\|\vy\|_2^2.
}
\label{eq:geometric_contraction_v2}
\end{equation}
In particular, the decay factor $\rho:=1-\beta(\mU)^2/2$ satisfies: (i)~$\rho<1-4/\pi^2\approx 0.595$ for DCT-II at $d=2^m$ ($\rho\le 3/4$ for any $d$); and (ii)~$\rho\le 1/2$ (sharp) for Walsh--Hadamard at $d=2^m$, where $\beta(\mH)=1$.
\end{proposition}
Thus every pattern cuts expected squared error by over $40.5\%$ for power-of-two DCT-II ($\ge 50\%$ for Hadamard) even before fitting $\mA$ (proof in \appref{app:codec_contraction}); we default to DCT-II as it supports any $d$ and matches Hadamard (\tabref{tab:w4_encoder_ablation_app}, \appref{app:ablation_details}).
Because greedy initialization minimizes unweighted $\ell_2$ error, we follow it with query-weighted sweeps and single-sign flips (\secref{sec:sys_whitening}; \algref{alg:rank1_polish_app}, \appref{app:calib_alg}) to directly reduce the $\mM$-weighted objective.

\paragraph{Bit rate and direct decode scoring.}
Per token and KV head, we store $Jd$ sign bits plus at most $16$ packed gain bits using calibrated per-head ratios (\appref{app:rate_accounting}): at $d{=}128$, $J{=}2$ costs $2.125$~\bpe\ ($256$ sign + $16$ gain bits; $J{=}3,4$ at $3.117$/$4.125$~\bpe\ in \appref{app:qwen3_extended}).
During decode, the server never reconstructs $\widehat{\vk}_t$.
Substituting~\eqref{eq:codec_v2} into $\vq^\top\mA\codec(\vy_t)$ transforms the incoming query once per step, $\tilde{\vq}_j := \mP_j^\top \mA^\top \vq$ (\appref{app:direct_complexity}), reducing every key score to gain-weighted signed additions:
\begin{equation}
\boxed{
\vq^\top\widehat{\vk}_t = \sum_{j=1}^{J} c_{t,j}\,\tilde{\vq}_j^\top\vs_{t,j}.
}
\label{eq:direct_score_v2}
\end{equation}

\subsection{Choosing the Transform}
\label{sec:closed_form}

We want to choose $\mA$ to minimize the query-weighted error $L_M(\mA) = \E[\|\vk - \mA\codec(\mA^{-1}\vk)\|_{\mM}^2]$ ($\|\vx\|_{\mM}^2 := \vx^\top\mM\vx$).
Because our quantizer scales linearly with its input ($\codec(a\vy) = a\codec(\vy)$ for $a>0$; \appref{app:scale_equiv}), a key with larger norm produces a proportionally larger residual $\vr_{\mA}(\vk) := \vy - \codec(\vy)$ in quantizer coordinates $\vy = \mA^{-1}\vk$.
To separate key magnitude from directional quantization error, we divide $\vr_{\mA}(\vk)$ by the key's RMS norm $\sqrt{a_{\mA}(\vk)}$, where $a_{\mA}(\vk) := \|\vy\|_2^2/d$, and measure the covariance of this scale-free error:
\begin{equation}
\veta_{\mA}(\vk) = \frac{\vr_{\mA}(\vk)}{\sqrt{a_{\mA}(\vk)}},
\;\;
\mN(\mA) = \E\!\left[\veta_{\mA}(\vk)\veta_{\mA}(\vk)^\top\right],
\label{eq:N_v2}
\end{equation}
with $\veta_{\mA}(\mathbf{0}):=\mathbf{0}$.
Prior transform methods assume $\mN(\mA)$ is isotropic ($\mN \propto \mI$), whereas in our two-bit quantizer some directions have much larger error variance than others (\figref{fig:theory_speed}(a), \appref{app:ablation_details}).
Rewriting the key-space error as $\mA\vr_{\mA}(\vk) = \sqrt{a_{\mA}(\vk)}\,\mA\veta_{\mA}(\vk)$ gives $L_M(\mA) = \E_{\vk}[a_{\mA}(\vk)\,\veta_{\mA}(\vk)^\top (\mA^\top\mM\mA)\,\veta_{\mA}(\vk)]$, where $\E[a_{\mA}(\vk)] = \frac{1}{d}\tr(\mA^{-1}\mC\mA^{-\top})$ for key covariance $\mC:=\E[\vk\vk^\top]$.
To update $\mA_m$, we freeze its measured error $\mN_m := \mN(\mA_m)$ and treat scale $a_{\mA}(\vk)$ and direction $\veta_{\mA}(\vk)$ as uncorrelated, giving a scale-invariant surrogate balancing input key energy against query-weighted output error:
\begin{equation}
\surr_m(\mA) = \frac{1}{d}\tr\!\left(\mA^{-1}\mC\mA^{-\top}\right)\tr\!\left(\mA^\top\mM\mA\mN_m\right).
\label{eq:surrogate_v2}
\end{equation}
\begin{proposition}[Global optimum over $\mathrm{GL}_d(\R)$]
\label{prop:closed_form}
Let $\mC,\mM,\mN_m\in\R^{d\times d}$ be symmetric positive definite.
Let $\gamma_1\ge\cdots\ge\gamma_d>0$ be the eigenvalues of $\mM^{1/2}\mC\mM^{1/2}$ in non-increasing order, and let $0<\nu_1\le\cdots\le\nu_d$ be the eigenvalues of $\mN_m$ in non-decreasing order.
Then
\begin{equation*}
\min_{\mA\in\mathrm{GL}_d(\R)}\surr_m(\mA)=\frac{1}{d}\!\left(\sum_{i=1}^{d}\sqrt{\gamma_i\nu_i}\right)^{\!2},
\end{equation*}
and a matrix $\mA\in\mathrm{GL}_d(\R)$ attains this minimum if and only if there exist orthogonal matrices $\mU,\mQ_N\in\R^{d\times d}$ satisfying $\mM^{1/2}\mC\mM^{1/2}=\mU\diag(\gamma_i)_{i=1}^d\mU^\top$ and $\mN_m=\mQ_N\diag(\nu_i)_{i=1}^d\mQ_N^\top$ such that
\begin{equation}
\boxed{
\mA \propto \mM^{-1/2}\mU\diag\!\big((\gamma_i/\nu_i)^{1/4}\big)_{i=1}^{d}\mQ_N^\top.
}
\label{eq:A_update_v2}
\end{equation}
\end{proposition}
Intuitively,~\eqref{eq:A_update_v2} pairs the most important key--query directions (largest eigenvalues $\gamma_i$ of $\mM^{1/2}\mC\mM^{1/2}$) with the lowest-noise quantizer directions (smallest eigenvalues $\nu_i$ of $\mN_m$), and rescales each coordinate by $(\gamma_i/\nu_i)^{1/4}$.
Let $\mA_0$ be the white-noise baseline ($\mN{=}\mI$, recovering WUSH-KV; \citealp{wushkv2026}), and let $\mA_1$ minimize $\surr_0$ under its measured error $\mN(\mA_0)$. By \thmref{thm:hierarchy_app} (\appref{app:closed_form_proof}), $\surr_0(\mA_0)-\surr_0(\mA_1)$ splits into two nonnegative gains, direction alignment and $\nu_i^{-1/4}$ rescaling, whose sum vanishes if and only if $\mN(\mA_0)$ is isotropic and grows with anisotropy. Because $\mN(\mA)$ shifts with $\mA$, held-out per-head selection (below) guards near-isotropic heads where one step can regress (\tabref{tab:generality_eq14_app}, \appref{app:ablation_details}).

Because any positive scalar factor cancels in both $\surr_m(\mA)$ and the scale-equivariant encoder (Appendices~\ref{app:closed_form_proof} and~\ref{app:scale_equiv}), we fix the scale by normalizing $\|\mA\|_F=\sqrt{d}$ and write the closed-form update as $\mA_{m+1}=\mA_{\mathrm{opt}}(\mC,\mM,\mN_m)$ (\appref{app:calib_alg}).

\paragraph{Calibration and per-head selection.}
\label{sec:calibration_loop}
Starting from $\mA_0$, we iterate $\mA_{m+1}{=}\mA_{\mathrm{opt}}(\mC,\mM,\mN_m)$ on a $75\%$ split $\gD_{\mathrm{fit}}$ for $T$ rounds ($T{=}10$ on main \texttt{Qwen3-8B} runs; \algref{alg:calibration_app}, \appref{app:calib_alg}).
Each KV head $h$ then selects the candidate in $\{\mI,\mA_0,\ldots,\mA_T\}$ minimizing loss on a sequence-disjoint held-out split $\gD_{\mathrm{sel}}$ ($25\%$):
\begin{equation}
\mA_h^{\mathrm{final}} = \!\!\argmin_{\mA\in\{\mI,\mA_0,\ldots,\mA_T\}}\!
\frac{\sum_{\vk\in\gD_{\mathrm{sel}}}\|\vk - \mA\codec(\mA^{-1}\vk)\|_{\mM}^2}{\sum_{\vk\in\gD_{\mathrm{sel}}}\|\vk\|_{\mM}^2}.
\label{eq:selection_v2}
\end{equation}
Since $93\%$ of \texttt{Qwen3-8B} heads pick $\mA_1$, this acts as a one-step correction with a per-head safety check ($T{\in}\{1,3\}$ in \appref{app:ablation_details}).
Updating $\mA$ shifts the encoder's input distribution, weighted metric $\mA^\top\mM\mA$, and $\mN(\mA)$, so one step is not a fixed point; later iterates ($m{\ge}2$) over-amplify low-noise modes and oscillate (\secref{sec:exp_ablations}, \appref{app:ablation_details}).
In practice, one step lowers true loss whenever the surrogate gain exceeds how much $\mN(\mA)$ shifts (and couples with key energy) after the update, a post-hoc check (\thmref{thm:descent_app}, \appref{app:descent_proof}) satisfied by $92\%$ of \texttt{Qwen3-8B} heads on $\gD_{\mathrm{fit}}$ at $m{=}0{\to}1$.

\paragraph{Pre-RoPE centering.}
Following \citet{kvquant2024}, we subtract each head's large pre-RoPE mean $\vmu = \E[\widetilde{\vk}_t]$ from raw keys $\widetilde{\vk}_t$ so two bits encode token variation, not a shared offset. With RoPE~\citep{su2024roformer} matrix $\mR_t$ at position $t$ (on rotary channels for partial RoPE), we quantize only the rotated residual:
\begin{equation}
\vk_t = \mR_t(\widetilde{\vk}_t - \vmu),
\qquad
\vk_t^{\mathrm{full}} = \mR_t\vmu + \vk_t,
\label{eq:center_key_v2}
\end{equation}
so the objective, quantizer, and transform above operate on centered $\vk_t$ (not $\vk_t^{\mathrm{full}}$), and we add $\vq^\top\mR_t\vmu$ to the direct decode score $\vq^\top\widehat{\vk}_t$ in~\eqref{eq:direct_score_v2}.

\section{Fast Encoders and Packed Serving in SGLang}
\label{sec:systems}

\Secref{sec:sys_whitening} speeds up the encoder without changing its objective; \secref{sec:sys_sglang} puts the packed pool in SGLang~\citep{zheng2024sglang} with the same transforms.

\subsection{Fast Key Encoding}
\label{sec:sys_whitening}

Greedy init~\eqref{eq:greedy_v2} ignores the query metric $\mM$, while flipping all $d$ signs simultaneously overshoots because coordinates interact under $\mM$.
Instead, we polish signs one coordinate at a time using precomputed Gram inner products, updating every flip score by subtracting one matrix column with zero GEMMs.

Concretely, we fold $\mA$ into RMS-normalized patterns $\mB_j := \mA\mP_j / \mathrm{rms}(\mA\mP_j)$ ($\ve := \vk - \sum_{j=1}^J c_j\mB_j\vs_j$; duals $\mW_j := \mP_j^\top\mA^{-1}\mathrm{rms}(\mA\mP_j)$ satisfy $\mW_j\mB_j=\mI_d$, \appref{app:scale_equiv}) and precompute Gram blocks $\mH_{jk} := \mB_j^\top\mM\mB_k$.
Since $s_{j,i}^2\equiv 1$, the diagonal of $\mH_{jj}$ adds only a constant $c_j^2\tr(\mH_{jj})$ to $\|\ve\|_{\mM}^2$, leaving the zero-diagonal (``hollow'') coupling $\mH_{jj}^\circ := \mH_{jj} - \diag(\mH_{jj})$.
Each sign's flip cost is governed by its self-term-free \newterm{local field} $\vh_j := \mB_j^\top\mM\ve + c_j\diag(\mH_{jj})\vs_j$: flipping $s_{j,i}\!\to\!-s_{j,i}$ changes $\|\ve\|_{\mM}^2$ by $+4c_j s_{j,i}(\vh_j)_i$ (\appref{app:calib_alg}).

\paragraph{Five-stage sign refinement.}
Our encoder (\algref{alg:rank1_polish_app}, \appref{app:calib_alg}) runs cheap global passes then exact single-sign flips:
(1)~dual greedy init, (2)~dual-$L_2$ sweeps via $\mW_j$, (3)~damped parallel ``Hollow-Q'' sweeps via $\mH_{jj}^\circ$ (kept if $\|\ve\|_{\mM}^2$ drops), (4)~two 8-step blocks of alternating single-sign flips per pattern (``Rank-1''), and (5)~16-bit gain packing with a conditional $J{\times}J$ least-squares refit (\appref{app:rate_accounting}).
In Stage~4 ($c_j>0$), picking $i^\star = \argmin_i s_{j,i}(\vh_j)_i$ and applying $\Delta s = \mathbb{I}\{s_{j,i^\star}(\vh_j)_{i^\star}<0\}\cdot(-2s_{j,i^\star})$ never increases $\|\ve\|_{\mM}^2$ and stays branchless (CUDA-graph safe).
Because $\Delta\ve = -c_j\Delta s\,(\mB_j)_{:,i^\star}$, local fields update with one column subtraction (zero GEMMs): $\vh_j \gets \vh_j - c_j\Delta s\,(\mH_{jj}^\circ)_{:,i^\star}$ and $\vh_k \gets \vh_k - c_j\Delta s\,(\mH_{kj})_{:,i^\star}$ ($k\ne j$).
All five stages cut 2K logit NMSE by $55\%$ over greedy and $28\%$ over Hollow-Q sweeps (\tabref{tab:w4_encoder_ablation_app}, \secref{sec:exp_ablations}).

\paragraph{Two exact algebraic simplifications.}
First, in dual-$L_2$, using the pattern-$j$-excluded residual $\vr:=\ve+c_j\mB_j\vs_j$ and $\vu_r=\mW_j\vr$, the identity $\mW_j\mB_j=\mI_d$ turns $\|\mW_j(\vr-c_j\mB_j\vs_j)\|_2^2$ into $\|\vu_r-c_j\vs_j\|_2^2$, so $\vs_j=\sign(\vu_r)$ and $c_j=\|\vu_r\|_1/d$ skip $\mW_j(\mB_j\vs_j)$.
Second, factoring $\mM{=}\mR^\top\mR$ at load time (FP64, stored BF16) moves parallel sweeps into whitened coordinates (\propref{prop:whitening}, proof in \appref{app:sys_proofs}), avoiding per-sweep $\mM\ve$ products.
\begin{proposition}[Exact metric whitening]
\label{prop:whitening}
Let $\mM=\mR^\top\mR$ be any real factorization ($\mR\in\R^{r\times d}$, e.g., $\mM^{1/2}$ or Cholesky), with $\vy_w=\mR\vk$, $\mE_j=\mR\mB_j$, and $\ve_w=\mR\ve=\vy_w-\sum_j c_j\mE_j\vs_j$.
Then: (i)~$\|\ve\|_{\mM}^2=\|\ve_w\|_2^2$ identically; (ii)~$\mB_j^\top\mM\ve=\mE_j^\top\ve_w$ and $\mH_{jk}=\mB_j^\top\mM\mB_k=\mE_j^\top\mE_k$ (in particular $\diag(\mH_{jj})=\diag(\mE_j^\top\mE_j)$); and (iii)~nonzero singular values satisfy $\sigma_i(\mR)=\sqrt{\lambda_i(\mM)}$, lowering the condition number from $\kappa(\mM)$ to $\kappa(\mR)=\sqrt{\kappa(\mM)}$ (for $\mM\succ 0$, or pseudoinverse condition number for $\mM\succeq 0$, $\mM{\ne}\mathbf{0}$).
\end{proposition}

\paragraph{Fused kernels.}
At $J{=}2$, after subtracting $\mR_t\vmu$ (RoPE $\mR_t{\neq}\mR$; \eqref{eq:center_key_v2}), all five stages run in three GPU kernels: (1)~register-resident dual init/$L_2$ and whitening ($\vy_w{=}\mR\vk$), (2)~conditional parallel sweeps, and (3)~a shared-memory ($128$~KB at $d{=}128$) Rank-1 refinement, refit, and packing kernel holding $\mH_{jj}^\circ, \mH_{jk}$ ($k{\ne}j$).
Precomputed encoder tables take $416$~KiB/head ($117$~MiB on \texttt{Qwen3-8B}, $<0.1\%$ of an H200); Triton covers $d{\in}\{64,128\}$ and Hopper \texttt{sm\_90a} WGMMA accelerates $d{=}128$ ($d{>}128$ can stream columns from L2; \appref{app:serving_details}).
Over eager PyTorch, WGMMA speeds up 36-layer \texttt{Qwen3-8B} encoding by $26.4\times$ on prefill ($60.7$~ms for $8\mathrm{K}$ tokens) and $18.2\times$ on batched flush ($2.50$~ms for $256$ tokens; \secref{sec:sys_sglang}, \tabref{tab:acc_gqa_app}), matching key-space NMSE ($0.07187$ vs.\ $0.07186$); on the 12 full-attention layers of \texttt{GPT-OSS-20B} ($d{=}64$), Triton accelerates flush by $37.3\times$ to $0.46$~ms (orthogonal variant: \appref{sec:sys_morth}).

\subsection{Packed KV-Cache Serving in SGLang}
\label{sec:sys_sglang}

\paragraph{Two-tier KV pool.}
We integrate \method{} into SGLang's paged allocator by replacing the quantized key tier of NOVA-KV's~\citep{novakv2026} BF16+INT2 pool for GQA and hybrid sliding-window models (\texttt{Qwen3-8B}, \texttt{GPT-OSS-20B}).
A BF16 tier keeps attention sinks ($W_{\mathrm{sink}}{=}64$) and recent tokens ($W_{\mathrm{recent}}{=}256$).
Older tokens flush to \method{} keys ($J$ sign planes + 16-bit gain) and packed INT2 values (OSCAR value rotation; \tabref{tab:serving_main}, \appref{app:serving_details}), expanding single-H200 \texttt{Qwen3-8B} capacity by $6.91\times$ (\secref{sec:exp_serving}).

\paragraph{Direct decode.}
A GQA-grouped split-$K$ FlashDecoding~\citep{dao2023flashdecoding} Triton kernel transforms each query once into $\mB_j^\top\vq$ (the RMS-scaled $\tilde{\vq}_j$ in~\eqref{eq:direct_score_v2}), then unpacks strided sign planes and INT2 values into FP16 tensor-core operands shared across query heads per HBM load, never reconstructing keys.
The pre-RoPE mean term $\vq^\top\mR_t\vmu$ is added on the fly per tile from static start-angle and offset ($t{=}t_0{+}\delta$) tables, staying CUDA-graph safe.

\section{Experiments}
\label{sec:experiments}

\begin{table*}[t]
\centering
\caption{\textbf{Controlled two-bit \texttt{Qwen3-8B} quality:} \method{} leads all transform baselines on 32K RULER-13 and matches codebook-based NOVA-KV with lower 32K PPL.
All runs keep BF16 sink-16 / recent-128 tokens (flush 128; $+0.061$ amortized \bpe\ at 32K excluded); \method{} uses sequence-disjoint calibration.
NOVA-KV's rate counts VQ-2 + one BF16 scale (simulator NOVA-KV and clipped INT2 keep FP32 metadata; \appref{app:repro_metrics}); Clipped INT2 ($T_V$) uses WUSH's per-head value transform ($0.92$ clip), distinct from OSCAR's per-layer $R_v$.
Breakdowns/$J{\in}\{3,4\}$: \appref{app:qwen3_extended}. \textbf{Bold}: best $\sim 2$-bit; \underline{underline}: $95\%$ CI tie ($10{,}000$ resamples).}
\label{tab:qwen3_controlled}
\vspace{-2.5mm}
\resizebox{\textwidth}{!}{%
\renewcommand{\arraystretch}{0.82}%
\begin{tabular}{lllcccccccccc}
\toprule
& & & \multicolumn{5}{c}{WikiText-2 Perplexity ($\downarrow$)} & \multicolumn{4}{c}{RULER NIAH-8 ($\uparrow$, \%)} & 13-Task ($\uparrow$) \\
\cmidrule(lr){4-8}\cmidrule(lr){9-12}\cmidrule(lr){13-13}
Key method & Value quantizer & K / V \bpe & 2K & 4K & 8K & 16K & 32K & 4K & 8K & 16K & 32K & 32K \\
\midrule
BF16 & BF16 & 16.0 / 16.0 & 9.7263 & 8.9993 & 8.5644 & 8.2575 & 8.0494 & 99.88 & 100.00 & 99.88 & 99.09 & 92.12 \\
FP8 (E4M3) & FP8 & 8.0 / 8.0 & 9.7313 & 9.0074 & 8.5721 & 8.2644 & 8.0593 & 100.00 & 100.00 & 99.88 & 99.03 & 92.04 \\
\midrule
KIVI-2 & Per-tok INT2 & 2.250 / 2.250 & 10.0112 & 9.2866 & 8.8362 & 8.5263 & 8.3017 & 94.53 & 91.00 & 84.13 & 75.59 & 72.06 \\
WUSH-KV & QuEST-2 & 2.125 / 2.125 & 10.4841 & 9.8060 & 9.4184 & 9.2125 & 9.0863 & 94.81 & 80.12 & 73.53 & 64.56 & 60.94 \\
WUSH-KV (clipped) & Clipped INT2 ($T_V$) & 2.250 / 2.250 & 9.8339 & \underline{9.0828} & 8.6536 & \underline{8.3459} & 8.2030 & 99.31 & 98.44 & 95.81 & 87.66 & 81.91 \\
TurboQuant 2.5 & QuEST-2 & 2.750 / 2.125 & 10.3483 & 9.5437 & 9.0600 & 8.7112 & 8.5217 & \underline{99.75} & 97.66 & 93.62 & 84.91 & 80.52 \\
OSCAR-K & QuEST-2 & 2.250 / 2.125 & 10.2540 & 9.4978 & 9.0068 & 8.6848 & 8.4366 & 98.88 & 96.38 & 91.47 & 83.00 & 79.23 \\
OSCAR & OSCAR INT2 ($R_v$) & 2.250 / 2.250 & 9.9126 & 9.1653 & 8.7289 & 8.4655 & 8.6163 & 99.25 & 97.94 & 95.59 & 86.97 & 80.27 \\
OptR & OptR INT2 & 2.250 / 2.250 & 9.8890 & 9.1588 & 8.7061 & 8.4282 & 8.3869 & 99.09 & 99.06 & 95.94 & 87.59 & 83.01 \\
NOVA-KV (VQ-2) & QuEST-2 & 2.125 / 2.125 & 9.8581 & 9.1265 & 8.6981 & 8.4345 & 8.2707 & \underline{99.84} & \textbf{100.00} & \underline{99.38} & 96.59 & 89.04 \\
NOVA-KV (VQ-2) & NOVA INT2 & 2.125 / 2.250 & 9.8317 & 9.0942 & 8.6632 & 8.3975 & 8.2204 & \textbf{99.97} & \textbf{100.00} & \underline{99.38} & \underline{98.22} & \underline{90.06} \\
\method{} (ours) & QuEST-2 & 2.125 / 2.125 & 9.8442 & 9.1159 & 8.6755 & 8.3699 & 8.1773 & \underline{99.84} & \underline{99.88} & 98.66 & 95.84 & 88.83 \\
\method{} (ours) & NOVA INT2 & 2.125 / 2.250 & 9.8268 & 9.0954 & \underline{8.6430} & \underline{8.3351} & \underline{8.1189} & \underline{99.84} & \textbf{100.00} & \textbf{99.50} & \textbf{98.38} & \textbf{90.79} \\
\method{} (ours) & Clipped INT2 ($T_V$) & 2.125 / 2.250 & \textbf{9.8130} & \textbf{9.0793} & \textbf{8.6293} & \textbf{8.3263} & \textbf{8.1111} & \textbf{99.97} & \textbf{100.00} & \underline{99.19} & \underline{97.88} & \underline{90.46} \\
\bottomrule
\end{tabular}%
}
\vspace{-3.5mm}
\end{table*}

\subsection{Experimental Setup}
\label{sec:exp_setup}

\paragraph{Models and evaluation paths.}
We evaluate five open-weight models across two protocols.
A HuggingFace-hook simulator evaluates \texttt{Qwen3-8B} and \texttt{Qwen3-32B}~\citep{qwen3_2025}, \texttt{DeepSeek-R1-Distill-Llama-8B}~\citep{grattafiori2024llama3,deepseekr1_2025}, and MLA-based \texttt{DeepSeek-V2-Lite-Chat}~\citep{deepseekv2_2024}; packed SGLang serving~\citep{zheng2024sglang} evaluates \texttt{Qwen3-8B} and hybrid \texttt{GPT-OSS-20B}~\citep{openai2025gptoss} (architecture details and per-model tables: \appref{app:qwen3_extended}, \appref{app:serving_details}, and \appref{app:cross_arch_details}).

\paragraph{Metrics and protocol.}
We report WikiText-2~\citep{merity2017wikitext} PPL on non-overlapping 2K--32K windows and 13-task RULER~\citep{hsieh2024ruler} ($100$ items/task; \appref{app:qwen3_extended}), split into \textbf{NIAH-8} (8 needle tasks) and the full \textbf{13-task} average.
The simulator keeps 16 BF16 sink~\citep{xiao2024streamingllm} and 128 recent tokens (flushing every 128 tokens) and decodes greedily via reconstructed keys; SGLang keeps $64/256$ sink/recent tokens (flush 8) and scores stored signs $\vs_{t,j}$ directly via~\eqref{eq:direct_score_v2}.
All intervals are uncorrected paired $95\%$ bootstrap CIs ($10{,}000$ resamples).

\paragraph{Baselines and calibration.}
We compare against WUSH-KV~\citep{wushkv2026}, OSCAR-K/OSCAR~\citep{oscar2026}, OptR~\citep{optr2026}, TurboQuant 2.5~\citep{turboquant2026} (without QJL residual), NOVA-KV~\citep{novakv2026}, FP8 (E4M3), and data-free KIVI-2~\citep{kivi2024} ($G{=}128$).
Because \method{} compresses keys only, \tabref{tab:qwen3_controlled} pairs it with each major baseline's own value quantizer for matched key-only comparison: QuEST-2~\citep{quest2025} (WUSH-KV/OSCAR-K/TurboQuant/NOVA-KV), NOVA INT2 (NOVA-KV), and Clipped INT2 ($T_V$, $0.92$ clip; clipped WUSH-KV).
Calibrated baselines are fit on FineWeb-Edu~\citep{penedo2024fineweb} (OSCAR uses public rotations; TurboQuant 2.5 keys and KIVI-2 are data-free).
For \tabref{tab:qwen3_controlled}, \method{} calibrates on sequence-disjoint 32K FineWeb-Edu ($96$ fit / $32$ selection sequences, $\sim 4$~min fit excluding capture; $4$K reservoirs match within $0.016$ PPL, \tabref{tab:calib_morth_app}; protocol: \appref{app:algorithms}, \appref{app:repro_metrics}).

\subsection{Key-Path Quality on \texttt{Qwen3-8B}}
\label{sec:exp_qwen3}

\begin{figure*}[t]
\centering
\includegraphics[width=0.75\textwidth]{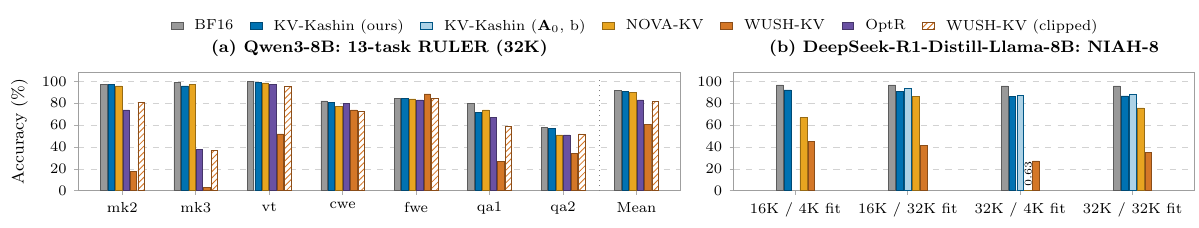}
\vspace{-3.2mm}
\caption{\textbf{(a)} 13-task RULER on \texttt{Qwen3-8B} at 32K ($n{=}1{,}300$), showing the two hardest needle tasks (\texttt{mk2}, \texttt{mk3}), the five non-NIAH tasks, and the overall mean.
With NOVA INT2 values, \method{} matches NOVA-KV within noise ($90.79\%$ vs.\ $90.06\%$; $\Delta{=}+0.74$, $95\%$ CI $[-0.13,+1.60]$), beats OptR by $7.78$ points, and beats clipped WUSH-KV by $8.89$ points.
\textbf{(b)} NIAH-8 on \texttt{DeepSeek-R1-Distill-Llama-8B} by eval / fit length ($48{\times}4$K vs.\ $6{\times}32$K): \method{} stays above $86\%$ while NOVA-KV collapses to $0.63\%$ at 32K/4K ($\mA_0$ not run at 16K/4K; \tabref{tab:llama_calib_length}).}
\label{fig:ruler13_llama}
\vspace{-4.5mm}
\end{figure*}

\Tabref{tab:qwen3_controlled} compares key quantizers at matched value quantizer (key-vs.-value isolation against BF16 values: \appref{app:qwen3_extended}); rate--distortion and logit-error plots appear in \figref{fig:rd_logit} (\appref{app:qwen3_extended}).

\paragraph{Perplexity.}
With Clipped INT2 ($T_V$) values, \method{} has the lowest $\sim 2$-bit WikiText-2 PPL at every context length.
At 32K it reaches $8.1111$, beating clipped WUSH-KV ($8.2030$, $\Delta{=}-0.092$) and NOVA-KV with \texttt{NOVA INT2} ($8.2204$, $\Delta{=}-0.109$); CIs vs.\ clipped WUSH-KV cross zero at 4K and 16K (\tabref{tab:bootstrap_app}).

\paragraph{Retrieval.}
With NOVA INT2 values, \method{} matches NOVA-KV without a codebook ($98.38\%$ vs.\ $98.22\%$ NIAH-8; $90.79\%$ vs.\ $90.06\%$ RULER-13) and beats OptR and clipped WUSH-KV by $7.8$--$10.8$ pts at 32K ($\ge 5.8$ on QuEST-2; \tabref{tab:qwen3_controlled}, \figref{fig:ruler13_llama}(a)).
On QuEST-2, it ties NOVA-KV on RULER-13 ($88.83\%$ vs.\ $89.04\%$, \tabref{tab:bootstrap_app}) and trails by $0.75$ pts on NIAH-8 ($95.84\%$ vs.\ $96.59\%$).
At $3.8\times$ lower key rate than FP8, 2-bit \method{} (\texttt{NOVA INT2}) is within $+0.060$ PPL / $-1.25$ RULER-13 of FP8 (Clipped INT2 ($T_V$): $+0.052$/$-1.58$); $J{\in}\{3,4\}$ stays within $0.3$ pts of BF16 (\tabref{tab:higher_bit_app}).
On QuEST-2 (\tabref{tab:tq_qjl_rabitq_app}), 2.125-\bpe\ \method{} beats 2-bit RaBitQ ($66.40\%$) and edges 3.875-\bpe\ TurboQuant 3.5+QJL on RULER-13/PPL ($88.12\%$, $8.42$; trailing on NIAH-8 $95.84\%$ vs.\ $96.91\%$); 2.5+QJL and 1-bit RaBitQ collapse.

\subsection{Other Architectures and Packed Serving}
\label{sec:exp_sglang_suite}

\paragraph{Larger and Llama GQA models.}
On \texttt{Qwen3-32B}, \method{} (NOVA INT2) reaches $6.36$ PPL / $99.56\%$ 32K NIAH-8 (vs.\ $6.45$ / $99.53\%$ NOVA-KV; \tabref{tab:qwen3_32b_app}), while one-shot white-noise $\mA_0$ reaches $6.33$ / $99.72\%$ (BF16: $99.84\%$).
On \texttt{DeepSeek-R1-Distill-Llama-8B} under $48{\times}4$K calibration, \method{} scores $86.03\%$ 32K NIAH-8 ($\mA_0$: $87.28\%$; BF16: $95.88\%$), whereas NOVA-KV's post-RoPE VQ codebooks collapse to $0.63\%$ under $8\times$ length extrapolation.
Under $6{\times}32$K calibration, \method{} still leads NOVA-KV by $11.1$ points ($86.81\%$, $\mA_0$: $87.84\%$, vs.\ $75.72\%$; \figref{fig:ruler13_llama}(b)).
Thus one-shot $\mA_0$ is safer than per-head $\mN(\mA)$ selection when retrieval nears ceiling (\texttt{Qwen3-32B}) or calibration splits are tiny ($4/2$ docs on \texttt{Llama-8B}; \tabref{tab:llama_calib_length}, \appref{app:cross_arch_details}).

\begin{table*}[t]
\centering
\caption{\textbf{Packed SGLang serving on \texttt{Qwen3-8B}:} \method{} delivers $6.91\times$ KV capacity, $2.26\times$ BF16 steady decode, and the best live 32K RULER-13 among $\sim 2$-bit caches (solo H200, $68\%$ mem, no radix cache, WGMMA; $B$: batch size; 32K/1024, 32K/512: prompt/output tokens).
Live 32K RULER-13 ($64/256$ sink/recent, flush 8; \tabref{tab:sglang_ruler13_app}) and max-$B$ ($1{,}024$ tok; \tabref{tab:sglang_5method_app}) share one server; matched-load averages 3 runs (\tabref{tab:w6_matched_serving_app}).
NOVA-KV ($6.39\times$) allocates 8-B FP32 key metadata (80 vs.\ 74~B/tok-head with 40-B packed INT2 V); packed \method{} uses OSCAR value rotation; live FP8 uses static scale $1.0$, no window (\appref{app:serving_details}).
\textbf{Bold}: best $\sim 2$-bit (time-to-first-token \texttt{TTFT}: best overall, incl.\ FP8; \texttt{TPOT}: time/output token; \underline{underline}: $95\%$ CI tie).}
\label{tab:serving_main}
\vspace{-2.8mm}
\resizebox{0.92\textwidth}{!}{%
\renewcommand{\arraystretch}{0.80}%
\begin{tabular}{@{}lcccccccc@{}}
\toprule
& & \multicolumn{4}{c}{Capacity \& Cold Max-$B$ 32K/1024} & \multicolumn{3}{c}{Matched-Load Cold Prefill (32K/512, $B{=}16$)} \\
\cmidrule(lr){3-6}\cmidrule(lr){7-9}
Method & Live 32K RULER-13 ($\uparrow$) & Pool Tokens (Ratio $\uparrow$) & Max $B$ ($\uparrow$) & Wall tok/s ($\uparrow$) & Steady Dec.\ ($\uparrow$) & TTFT (s $\downarrow$) & TPOT (ms $\downarrow$) & Gen.\ (tok/s $\uparrow$) \\
\midrule
BF16 & 91.84 & 577,125 ($1.00\times$) & 17 & 275.0 & 436.8 & 11.89 & 58.14 & 196.8 \\
FP8 (E4M3) & 90.61 & 1,154,250 ($2.00\times$) & 34 & 313.1 & 505.4 & \textbf{10.83} & 49.16 & 227.7 \\
\midrule
OSCAR (packed) & 81.86 & 3,688,776 ($6.39\times$) & \textbf{64} & \textbf{387.9} & 807.9 & 11.75 & \textbf{43.17} & \textbf{242.1} \\
NOVA-KV (packed) & \underline{90.05} & 3,688,776 ($6.39\times$) & \textbf{64} & 320.4 & 640.0 & 13.74 & 60.41 & 183.5 \\
\method{} (ours) & \textbf{90.39} & \textbf{3,987,864} ($\mathbf{6.91\times}$) & \textbf{64} & 366.6 & \textbf{985.5} & 15.02 & 47.02 & 209.7 \\
\bottomrule
\end{tabular}%
}
\vspace{-5.8mm}
\end{table*}

\paragraph{Packed \texttt{GPT-OSS-20B} in SGLang.}
On hybrid sliding-window \texttt{GPT-OSS-20B} (strict sequence-disjoint $24/8$ calibration, \tabref{tab:multi_arch}), packed \method{} beats NOVA-KV on all 8K--64K normalized-digit RULER NIAH lengths ($86.7\%$ vs.\ $76.0\%$ at 32K, $69.7\%$ vs.\ $69.5\%$ at 64K; sim.\ WUSH-KV $64/256$: $27.0\%$).
Across five reasoning and coding tasks (\tabref{tab:multi_arch}), it beats NOVA-KV on four (incl.\ $63.8\%$ GPQA and $66.4\%$ LiveCodeBench, above BF16) and ties BF16 within $95\%$ CIs on all five.
At 64K, both two-bit caches drop to $\sim 70\%$ (BF16: $93.3\%$), as $d{=}64$ heads hold half the bits per head of $d{=}128$ across twice the distractors.
On raw exact match (Tables~\ref{tab:multi_arch}--\ref{tab:gptoss_raw_app}), \method{} reaches $69.5\%$ at 32K (within noise of $\mA_0$'s $68.6\%$), while MATH-500 stays flat ($88.9\%$ vs.\ $90.3\%$).
Even with pre-RoPE centering~\eqref{eq:center_key_v2}, sim.\ OSCAR ($64/256$) hits only $41.3\%$ (8K) and $26.0\%$ (32K).

\paragraph{MLA (\texttt{DeepSeek-V2-Lite-Chat}).}
On the $27$-layer MLA model (\tabref{tab:deepseek_v2_lite_app}), compressing the shared $d{=}576$ KV latent from $1{,}152$ to $146$~B/tok-layer ($7.89\times$, $J{=}2$ sign planes) cuts query-weighted key error ($\mM$-NMSE, \appref{app:repro_metrics}) nearly $5\times$, from $0.1146$ to $0.0235$ vs.\ rotated INT2.
At 8K WikiText-2, \method{} lowers PPL to $7.739$ (vs.\ $7.805$ rotated INT2 and $7.800$ one-shot $\mA_0$; BF16: $7.214$), while $J{=}3$ reaches $7.297$.
These $d{=}576$ runs use eager PyTorch, as fused kernels currently target $d\in\{64,128\}$.

\subsection{Serving: Memory and Throughput}
\label{sec:exp_serving}

\paragraph{Capacity and peak throughput.}
On one H200 ($68\%$ GPU memory), packed \method{} holds $6.91\times$ BF16 capacity (\tabref{tab:serving_main}), raising max 32K batch size nearly $4\times$.
At cold max-batch ($1{,}024$ output tokens, no radix cache), wall-clock throughput reaches $1.14$--$1.33\times$ BF16, FP8, and NOVA-KV (below OSCAR), and steady decode reaches $2.26\times$ BF16, $1.54\times$ NOVA-KV, and $1.22\times$ OSCAR (\tabref{tab:sglang_5method_app}).

\paragraph{Matched-load trade-off.}
At equal batch size without prefix caching (Tables~\ref{tab:serving_main}, \ref{tab:w6_matched_serving_app}), key encoding adds $23$--$30\%$ cold time-to-first-token (TTFT) vs.\ BF16, so FP8 and OSCAR lead overall and BF16 beats \method{} on short outputs ($64$--$128$ tokens).
At $512$ output tokens, \method{} beats BF16 and NOVA-KV in time-per-output-token (TPOT) and throughput, with lower TPOT than FP8 at 32K.

\paragraph{Prefix caching and live accuracy.}
Because our current two-tier pools bypass BF16 radix sharing (an engineering limit, as page-aligned flushes support reuse), BF16 and FP8 stay much faster on warm prefixes (sub-second TTFT vs.\ full re-prefill; \tabref{tab:sglang_5method_app}).
On live 32K RULER-13 (Tables~\ref{tab:serving_main}, \ref{tab:sglang_ruler13_app}), \method{} (OSCAR value rotation) hits $90.39\%$, matching our same-protocol simulator ($89.77\%$) and live FP8 (static scale $1.0$, no window), tying NOVA-KV ($+0.34$), beating OSCAR by $+8.53$, and trailing BF16 by $1.46$.

\subsection{Ablations: Sign Refinement and Transform Calibration}
\label{sec:exp_ablations}

\begin{table}[t]
\centering
\caption{\textbf{Transform ablations on \texttt{Qwen3-8B} ($2.125$ key \bpe):} one error-aware step ($\mA_1$) cuts 32K KL by $45\%$, and per-head selection reaches $90.79\%$ RULER-13.
Top: PPL uses QuEST-2 V; RULER-13 uses NOVA INT2. Bottom: 36-layer causal logit error (5-decimal diagnostics \& NOVA-V 32K PPL in \tabref{tab:w2_w3_app}, except WUSH-KV/NOVA-KV; $\mN^{\mathrm{tok}}$:~\eqref{eq:N_v2}; $\mN^{\mathrm{pop}}$: \appref{app:ext_remarks}). \textbf{Bold}: best per column.}
\label{tab:ablation_logits}
\vspace{-2.8mm}
\footnotesize
\setlength{\tabcolsep}{4pt}
\renewcommand{\arraystretch}{0.76}
\resizebox{\columnwidth}{!}{%
\begin{tabular}{@{}lccc@{}}
\toprule
Transform variant (ours unless noted) & 2K PPL ($\downarrow$) & 32K PPL ($\downarrow$) & RULER-13 ($\uparrow$) \\
\midrule
WUSH-KV (scalar ref.) & 10.48 & 9.09 & 60.94 \\
\midrule
$\mA = \mI$ (no transform) & 9.99 & 8.33 & 82.84 \\
$\mA_0$ (one-shot) & 9.85 & \textbf{8.11} & 89.63 \\
$\mA_1$ (one step, $\mN^{\mathrm{tok}}$) & \textbf{9.84} & 8.17 & 90.18 \\
Forced $\mA_{10}$ ($\mN^{\mathrm{tok}}$) & 9.89 & 8.24 & -- \\
Per-head $\mN^{\mathrm{tok}}$ (\tabref{tab:qwen3_controlled}) & \textbf{9.84} & 8.18 & \textbf{90.79} \\
Per-head $\mN^{\mathrm{pop}}$ (energy-wt.) & 9.85 & 8.18 & 90.27 \\
\bottomrule
\end{tabular}%
}

\vspace{0.5pt}
\setlength{\tabcolsep}{3.5pt}
\resizebox{\columnwidth}{!}{%
\begin{tabular}{@{}lcccc@{}}
\toprule
Causal logit diagnostics & 2K NMSE & 2K KL & 32K NMSE & 32K KL \\
\midrule
WUSH-KV & 0.172 & 0.208 & -- & -- \\
NOVA-KV (VQ-2) & 0.046 & 0.068 & -- & -- \\
\method{} ($\mA = \mI$) & 0.051 & 0.108 & 0.020 & 0.170 \\
\method{} ($\mA_0$, one-shot) & 0.030 & 0.096 & 0.011 & 0.189 \\
\method{} ($\mA_1$, $\mN^{\mathrm{tok}}$) & \textbf{0.027} & \textbf{0.057} & \textbf{0.010} & \textbf{0.104} \\
\method{} (calibrated $\mN^{\mathrm{tok}}$) & \textbf{0.027} & 0.060 & \textbf{0.010} & 0.107 \\
\bottomrule
\end{tabular}%
}
\vspace{-4.8mm}
\end{table}

\paragraph{Effect of each transform step.}
\Tabref{tab:ablation_logits} isolates each component: at $\mA{=}\mI$, our quantizer lowers 32K PPL from $9.09$ (WUSH-KV) to $8.33$; $\mA_0$ hits $8.11$ but raises 32K KL by $11\%$.
One step ($\mA_1$, $277/288$ heads) cuts 32K KL by $45\%$ ($90.18\%$ RULER-13), while $T{=}10$ reaches $90.79\%$ ($+1.17$ vs.\ $\mA_0$, CI $[+0.36,+2.00]$, closing $47\%$ of the $\mA_0$--BF16 gap; \tabref{tab:bootstrap_app}).
At 2K, $\mA_1$/$T{=}10$ lower PPL ($0.014$--$0.023$) and cut output $L_2$ error $14$--$17\%$ on WikiText-2/FineWeb-Edu (incl.\ BF16 V), while a $+0.04$--$0.05$ 32K PPL rise persists across domains and values (\appref{app:ablation_details}), reflecting a context-length trade-off.
Tuning $(\mC,\mM)$ without $\mN_0$ matches $\mA_1$'s 32K KL yet stalls at $\mA_0$'s RULER-13 ($\le 89.68\%$); sweeping $\mN_0$'s exponent minimizes 32K KL at $-1/4$ (\tabref{tab:lvl1_controls_app}, \propref{prop:closed_form}).
On \texttt{LongBench-v2} (\tabref{tab:cold_rps_lbv2_app}), $\mA_1$/$T{=}10$ hit $44.74\%$ vs.\ $43.86\%$ (BF16, $\mA_0$) and $37.72\%$ (WUSH-KV).

\paragraph{Why one step works and when it helps.}
Refinement makes residuals anisotropic: greedy error is near-isotropic ($\kappa_{\mathrm{med}}(\mN_0){=}1.72$), whereas Rank-1 shifts error off high-weight $\mA_0^\top\mM\mA_0$ modes ($\kappa_{\mathrm{med}}{=}65.10$; \tabref{tab:generality_eq14_app}).
By \thmref{thm:hierarchy_app}, $\nu_i^{-1/4}$ rescaling drives $94\%$ of held-out gain and $95\%$ of 2K KL drop ($5$--$6\%$ alignment; \tabref{tab:thm_a1_damping_app}).
Because~\eqref{eq:A_update_v2} freezes $\mN_m$, one step exploits this anisotropy (\thmref{thm:descent_app}), while $m{\ge}2$ over-amplifies modes even when damped (\tabref{tab:thm_a1_damping_app}).
Across six quantizers (Tables~\ref{tab:generality_eq14_app}--\ref{tab:scalar_int2_ruler_app}), near-isotropic error ($\kappa_{\mathrm{med}}{\le}2.35$) leaves $\mA_0$ near-optimal; Rank-1 and unmixed INT2 ($\kappa_{\mathrm{med}}{\ge}6.17$) cut 2K KL up to $43\%$ and lift 32K NIAH-8 $+7.94$ pts.

\paragraph{Encoder refinement, basis, and calibration robustness.}
Greedy error decays $0.361\times$/pattern, below the $1{-}4/\pi^2{\approx}0.595$ DCT-II bound ($d{=}2^m$; \propref{prop:codec_contraction}, \figref{fig:theory_speed}(a)); Rank-1 cuts 2K NMSE $55\%$ vs.\ greedy and $28\%$ vs.\ Hollow-Q (\tabref{tab:w4_encoder_ablation_app}).
Hadamard matches DCT-II ($\le 0.003$ PPL), $\mU{=}\mI$ degrades 32K PPL to $10.03$, and three seeds vary $\pm 0.012$.
On $4$K--$64$K reservoirs, 32K PPL varies $\le 0.016$; PG19 matches FineWeb-Edu and keeps our $\sim 1$-PPL lead over WUSH-KV (\tabref{tab:calib_morth_app}).

\section{Related Work}
\label{sec:related}

\paragraph{Scalar and rotated KV.}
Scalar, coupled, or low-rank caches~\citep{kivi2024,kvquant2024,gear2024,coupled2024} and rotations ignoring error anisotropy~\citep{quarot2024,rotatekv2025,polarquant2025,qjl2025,turboquant2026} degrade at 2 bits.

\paragraph{Attention-aware transforms and VQ.}
Query-aware WUSH-KV~\citep{wushkv2026} recovers white-noise $\mA_0$ (up to scale and right-orthogonal basis), while OSCAR, OptR, and AATC~\citep{oscar2026,optr2026,aatc2026} fit rotations or allocate bits, and NOVA-KV~\citep{novakv2026} pairs transforms with VQ-2.
Unlike separate noise-aware coding~\citep{diamantaras1999}, key--query scaling, or randomized-DCT frames~\citep{kashin2025accelerated}, \method{} unifies error-aware transforms, query-weighted signs, and direct scoring.

\paragraph{Frames and Kashin coding.}
ITQ, FrameQuant, and RaBitQCache~\citep{itq2013,framequant2024,rabitqcache2026} also avoid codebooks (unlike CommVQ, AQLM, and AQ;~\citealp{commvq2025,aqlm2024,aq2014}).
Data-agnostic RaBitQCache uses 1-bit sketches for top-$p$ sparse selection over full-precision KV, whereas we replace keys in-place at 2 bits via error-aware $\mA$ and $\mM$-weighted refinement.
Classical/DCT Kashin~\citep{kashin1977,lyubarskii2010,kashin2025accelerated} seek low-$\ell_\infty$ fixed-frame codes and QuIP\#/weight Kashin~\citep{quipsharp2024,merkulov2024,structuredkashin2026} compress weights; we sum $J$ binary key terms in learned $\mA$ ($J{=}1$ greedy matches biased DRIVE;~\citealp{drive2021}).

\section{Limitations and Conclusion}
\label{sec:conclusion}

\paragraph{Limitations.}
\textit{Scope:} fixed DCTs, $\ge 2$~\bpe, and offline clipped INT2 values on \texttt{Qwen3-8B} only; fused $J{=}2$ kernels cover $d{\in}\{64,128\}$ ($d{=}576$ MLA: PyTorch); CommVQ remains future work (TurboQuant+QJL/RaBitQ: \appref{app:qwen3_extended}).
\textit{Quality:} $\mA_0$ edges $\mA_1$ on 32K PPL ($8.07$ vs.\ $8.12$, \texttt{Qwen3-8B} NOVA INT2) and is safer on small \texttt{Llama-8B} splits or near-ceiling \texttt{Qwen3-32B}; NIAH trails BF16 by $0.7$~pts (32K \texttt{Qwen3-8B}, NOVA INT2) and $23.6$~pts (64K \texttt{GPT-OSS-20B}).
\textit{Serving:} two-tier pools skip warm radix caching and add $23$--$30\%$ cold TTFT ($-19\%$ 32K/512 TPOT vs.\ BF16, $B{=}16$; \appref{app:serving_details}).

\paragraph{Conclusion.}
\method{} pairs codebook-free binary coding with a closed-form error-aware transform.
Because query-weighted refinement makes residuals anisotropic, one update ($\mA_1$) and held-out selection ($T{=}10$) cut 32K KL by $45\%$ and $44\%$ over white-noise $\mA_0$, closing $47\%$ of its RULER-13 gap to BF16.
Matching NOVA-KV at lower 32K PPL, it delivers $6.91\times$ capacity, $1.33\times$ cold max-batch throughput, and $2.26\times$ steady decode vs.\ BF16.

\ificmlshowauthors
\section*{Acknowledgements}
We thank Alexander Rudikov for helpful discussions on Kashin representations.
\fi

\section*{Impact Statement}
This work investigates post-training KV-cache compression for large language model inference.
Holding $6.91\times$ more tokens in the same GPU memory lowers the hardware memory footprint per served long-context token.
We do not anticipate societal risks specific to this compression scheme beyond those of deploying the underlying language models.

\section*{AI Disclosure Statement}
AI coding and writing tools were used for boilerplate experiment scripts, diagnostic refactoring, formatting checks, and prose editing.
All theoretical derivations, algorithmic designs, kernel implementations, bootstrap checks, and experimental claims were authored, run, and verified by the human researchers.

\bibliographystyle{icml2027}
\bibliography{references}

\appendix
\clearpage
\onecolumn
\section*{Supplementary Material}
\begin{itemize}[leftmargin=1.4em,itemsep=2pt,parsep=0pt,topsep=4pt]
\item \textbf{\appref{app:proofs}: Proofs and Theoretical Guarantees.}
Complete proofs of attention stability, the closed-form $\mathrm{GL}_d(\R)$ surrogate minimizer and three-level transform hierarchy, the local transfer diagnostic, greedy error contraction and Parseval gain bounds, and systems propositions.
\item \textbf{\appref{app:algorithms}: Algorithms, Scale Equivariance, and Rate Accounting.}
Pseudocode for sequence-disjoint calibration (\algref{alg:calibration_app}), sequential Hollow-Q (\algref{alg:encoder_app}), and our five-stage general-$J$ Rank-1 quantizer construction (\algref{alg:rank1_polish_app}), together with scale equivariance, 16-bit ratio-ladder gain packing, and direct-scoring complexity.
\item \textbf{\appref{app:extensions}: Fast-Frame Extension and Theoretical Remarks.}
Single-pass $\mM_\lambda$-orthogonal fast frames, the evaluated energy-weighted residual covariance $\mN^{\mathrm{pop}}$, and untested directions left for future work.
\item \textbf{\appref{app:extended_exp}: Extended Experimental Results and Reproducibility.}
Grouped into five parts: \texttt{Qwen3-8B} per-task RULER and paired bootstrap intervals (\appref{app:qwen3_extended}), calibration dynamics and encoder ablations (\appref{app:ablation_details}), encoder microbenchmarks and H200 SGLang serving (\appref{app:serving_details}), cross-architecture validation (\appref{app:cross_arch_details}), and metric definitions, baseline protocols, and reproducibility (\appref{app:repro_metrics}).
\end{itemize}
\section{Proofs and Theoretical Guarantees}
\label{app:proofs}

This appendix proves attention stability (\appref{app:attention_stability}), the closed-form $\mathrm{GL}_d(\R)$ surrogate minimizer and three-level transform hierarchy (\appref{app:closed_form_proof}), the local transfer diagnostic (\appref{app:descent_proof}), expected contraction, Parseval gain bounds, and population rate--distortion for the binary quantizer (\appref{app:codec_contraction}), and the systems propositions (\appref{app:sys_proofs}).
All core algebraic, softmax-stability, contraction, and rate--distortion inequalities in this appendix and Appendices~\ref{app:algorithms}--\ref{app:extensions} ($66$ theorems across four modules: \texttt{SpectralTransform}, \texttt{LocalTransfer}, \texttt{CodecRateDistortion}, and \texttt{SoftmaxStability}) have been formally verified in Lean~4 (\texttt{v4.38.0-rc2} with Mathlib).
Every formalized theorem builds with zero \texttt{sorry}/\texttt{admit} placeholders and depends exclusively on the standard axioms \texttt{[propext, Classical.choice, Quot.sound]}.

\subsection{Attention Stability and GQA Pooling}
\label{app:attention_stability}

\begin{proposition}[General attention stability]
\label{prop:attention_stability}
Let $(\vq,\vk)$ follow any joint distribution with finite second moments, let $\mM(\vk):=\frac{1}{d}\E[\vq\vq^\top\mid\vk]$ (averaged over query heads in a GQA group), and let $\ve(\vk):=\vk-\widehat{\vk}$ be any measurable key error (including centered keys~\eqref{eq:center_key_v2}, where $\vq^\top\mR_t\vmu$ cancels).
\textbf{(1)~Correlated logit error.} The logit error $\delta z=\frac{1}{\sqrt{d}}\vq^\top\ve(\vk)$ satisfies the exact identity
\begin{equation}
\E\!\left[(\delta z)^2\right]
= \E_{\vk}\!\left[\ve(\vk)^\top\mM(\vk)\ve(\vk)\right].
\label{eq:corr_logit_bound}
\end{equation}
In particular, if $\mM(\vk)\preceq C_{\mathrm{corr}}\mM$ a.s.\ for some $C_{\mathrm{corr}}\ge 1$ (with $C_{\mathrm{corr}}=1$ whenever $\mM(\vk)=\mM$, e.g., independent $\vq,\vk$), then $\E[(\delta z)^2]\le C_{\mathrm{corr}}L_M$, where $\mM:=\E_{\vk}[\mM(\vk)]$ and $L_M:=\E_{\vk}[\ve(\vk)^\top\mM\ve(\vk)]$.
\textbf{(2)~Softmax and output stability.} For any context length $N_{\mathrm{ctx}}\ge 1$ and any logits $\vz,\widehat{\vz}\in\R^{N_{\mathrm{ctx}}}$ with $\vect{\delta}:=\vz-\widehat{\vz}$, define the shift-invariant error $\Delta_\infty:=\min_{c\in\R}\|\vect{\delta}-c\mathbf{1}\|_\infty=\frac{1}{2}(\max_t\delta_t-\min_t\delta_t)\le\|\vect{\delta}\|_\infty$.
Then $\vp=\softmax(\vz)$ and $\widehat{\vp}=\softmax(\widehat{\vz})$ satisfy the sharp, $N_{\mathrm{ctx}}$-independent bounds
\begin{equation}
\KL(\vp\|\widehat{\vp}),\,\KL(\widehat{\vp}\|\vp)\le \tfrac{1}{2}\Delta_\infty^2,
\qquad
\|\vp-\widehat{\vp}\|_1 \le \Delta_\infty.
\label{eq:softmax_stability}
\end{equation}
Moreover, for any norm $\|\cdot\|$ on $\R^{d_v}$ (e.g., $\ell_2$) and any exact/quantized values $\mV,\widehat{\mV}$ with rows $\vv_t^\top,\widehat{\vv}_t^\top$,
\begin{equation}
\|\mV^\top\vp-\widehat{\mV}^\top\widehat{\vp}\|
\le \max_t\|\vv_t\|\,\|\vp-\widehat{\vp}\|_1 + \max_t\|\vv_t-\widehat{\vv}_t\|.
\label{eq:attn_output_bound}
\end{equation}
\end{proposition}

\emph{Proof idea.}
This proposition links key-space error to attention-logit, softmax, and output error in two steps.
For any joint distribution with finite second moments, conditioning on $\vk$ gives the exact logit-error identity and replaces independence with the PSD dominance $\mM(\vk)\preceq C_{\mathrm{corr}}\mM$. Integrating the softmax Hessian $\Var_{\vp(s)}(\vect{\delta})$ along the logit segment and applying Popoviciu's inequality yields sharp, $N_{\mathrm{ctx}}$-independent bounds in terms of the shift-invariant error $\Delta_\infty = \frac{1}{2}\operatorname{osc}(\vect{\delta})$.

\begin{proof}[Proof of \propref{prop:attention_stability}]
\emph{Part~1.} For any joint distribution of $(\vq,\vk)$ with finite second moments and any measurable key error $\ve(\vk)$ (note that under exact pre-RoPE mean reconstruction~\eqref{eq:center_key_v2}, the mean term $\vq^\top\mR_t\vmu$ cancels), $\ve(\vk)$ depends only on $\vk$, so the tower property directly proves~\eqref{eq:corr_logit_bound}:
\begin{equation*}
\E\!\left[(\delta z)^2\right]
= \E_{\vk}\!\left[\ve(\vk)^\top \Big(\tfrac{1}{d}\E[\vq\vq^\top\mid\vk]\Big)\ve(\vk)\right]
= \E_{\vk}\!\left[\ve(\vk)^\top\mM(\vk)\ve(\vk)\right].
\end{equation*}
If $\mM(\vk)\preceq C_{\mathrm{corr}}\mM$ a.s., then $\ve(\vk)^\top\mM(\vk)\ve(\vk)\le C_{\mathrm{corr}}\ve(\vk)^\top\mM\ve(\vk)$ pointwise, yielding $\E[(\delta z)^2]\le C_{\mathrm{corr}}L_M$ for $\mM:=\E_{\vk}[\mM(\vk)]$ and $L_M:=\E_{\vk}[\ve(\vk)^\top\mM\ve(\vk)]$ (taking $\E_{\vk}$ of $\mM(\vk)\preceq C_{\mathrm{corr}}\mM$ forces $C_{\mathrm{corr}}\ge 1$ when $\mM\neq\mathbf{0}$, with $C_{\mathrm{corr}}=1$ attained when $\mM(\vk)=\mM$ a.s.).
Under GQA pooling over a group $\gG_h$ of $g$ query heads, averaging gives the same identity and bound with $\mM_h(\vk)=\frac{1}{gd}\sum_{q\in\gG_h}\E[\vq_q\vq_q^\top\mid\vk]$ and $\mM_h=\E_{\vk}[\mM_h(\vk)]$.

\emph{Part~2.} Let $\psi(\vu):=\log\sum_{t=1}^{N_{\mathrm{ctx}}} e^{u_t}$, so $\nabla\psi(\vu)=\softmax(\vu)$ and $\nabla^2\psi(\vu)=\diag(\widetilde{\vp})-\widetilde{\vp}\widetilde{\vp}^\top$ for $\widetilde{\vp}=\softmax(\vu)$.
Along $\vz(s):=\vz-s\vect{\delta}$ ($s\in[0,1]$) with $\vp(s):=\softmax(\vz(s))$, define $f(s):=\psi(\vz(s))$; then $f'(s)=-\vp(s)^\top\vect{\delta}$ and $f''(s)=\vect{\delta}^\top\nabla^2\psi(\vz(s))\vect{\delta}=\Var_{\vp(s)}(\vect{\delta})$.
By direct expansion and integration by parts,
\begin{align*}
\KL(\vp\|\widehat{\vp}) &= \psi(\widehat{\vz})-\psi(\vz)-\vp^\top(\widehat{\vz}-\vz)
= f(1)-f(0)-f'(0) = \int_0^1 (1-s)\Var_{\vp(s)}(\vect{\delta})\,ds,\\
\KL(\widehat{\vp}\|\vp) &= \psi(\vz)-\psi(\widehat{\vz})-\widehat{\vp}^\top(\vz-\widehat{\vz})
= f(0)-f(1)+f'(1) = \int_0^1 s\,\Var_{\vp(s)}(\vect{\delta})\,ds.
\end{align*}
Adding the two gives $\KL(\vp\|\widehat{\vp})+\KL(\widehat{\vp}\|\vp)=\int_0^1 \Var_{\vp(s)}(\vect{\delta})\,ds$.
Let $\operatorname{osc}(\vect{\delta}):=\max_t\delta_t-\min_t\delta_t$.
For every $c\in\R$, the triangle inequality gives $\operatorname{osc}(\vect{\delta})\le |\max_t\delta_t-c|+|c-\min_t\delta_t|\le 2\|\vect{\delta}-c\mathbf{1}\|_\infty$, with equality attained at $c^*=\frac{1}{2}(\max_t\delta_t+\min_t\delta_t)$; hence $\Delta_\infty = \min_{c\in\R}\|\vect{\delta}-c\mathbf{1}\|_\infty = \frac{1}{2}\operatorname{osc}(\vect{\delta})\le \|\vect{\delta}\|_\infty$ (taking $c=0$).
For any distribution $\widetilde{\vp}$ on $\{1,\ldots,N_{\mathrm{ctx}}\}$, $|\delta_t-c^*|\le \Delta_\infty$ for every $t$, so Popoviciu's inequality yields
\begin{equation*}
\Var_{\widetilde{\vp}}(\vect{\delta})=\Var_{\widetilde{\vp}}(\vect{\delta}-c^*\mathbf{1})\le\E_{\widetilde{\vp}}\big[(\delta_t-c^*)^2\big]\le\Delta_\infty^2=\tfrac{1}{4}\operatorname{osc}(\vect{\delta})^2\le\|\vect{\delta}\|_\infty^2.
\end{equation*}
Integrating against $(1-s)$, $s$, and $1$ on $[0,1]$ proves the KL bounds in~\eqref{eq:softmax_stability} together with the sharper path-variance refinements
\begin{equation*}
\KL(\vp\|\widehat{\vp}),\,\KL(\widehat{\vp}\|\vp)
\le \tfrac{1}{2}\!\sup_{s\in[0,1]}\Var_{\vp(s)}(\vect{\delta})
\le \tfrac{1}{2}\Delta_\infty^2,
\qquad
\KL(\vp\|\widehat{\vp})+\KL(\widehat{\vp}\|\vp)
= \int_0^1 \Var_{\vp(s)}(\vect{\delta})\,ds
\le \Delta_\infty^2.
\end{equation*}
For the $\ell_1$ bound in~\eqref{eq:softmax_stability}, the fundamental theorem of calculus gives $\vp-\widehat{\vp}=-\int_0^1\vp'(s)\,ds=\int_0^1(\diag(\vp(s))-\vp(s)\vp(s)^\top)\vect{\delta}\,ds$, so by the triangle inequality and Cauchy--Schwarz,
\begin{equation*}
\|\vp-\widehat{\vp}\|_1
\le \int_0^1 \sum_t p_t(s)\big|\delta_t-\E_{\vp(s)}[\delta]\big|\,ds
\le \int_0^1 \sqrt{\Var_{\vp(s)}(\vect{\delta})}\,ds
\le \Delta_\infty
= \tfrac{1}{2}\operatorname{osc}(\vect{\delta})
\le \|\vect{\delta}\|_\infty.
\end{equation*}
Writing $u_t=(p_t-\widehat{p}_t)_+$ and $w_t=(\widehat{p}_t-p_t)_+$ gives $\sum_t u_t=\sum_t w_t=\frac{1}{2}\|\vp-\widehat{\vp}\|_1$, whence $\|\vp-\widehat{\vp}\|_2^2=\sum_t u_t^2+\sum_t w_t^2\le (\sum_t u_t)^2+(\sum_t w_t)^2=\frac{1}{2}\|\vp-\widehat{\vp}\|_1^2$, so $\|\vp-\widehat{\vp}\|_2\le \frac{1}{\sqrt{2}}\|\vp-\widehat{\vp}\|_1\le \frac{1}{\sqrt{2}}\Delta_\infty=\frac{1}{2\sqrt{2}}\operatorname{osc}(\vect{\delta})$.
Finally, for any norm $\|\cdot\|$ on $\R^{d_v}$ (in particular $\ell_2$), $\mV^\top\vp-\widehat{\mV}^\top\widehat{\vp}=\mV^\top(\vp-\widehat{\vp})+(\mV-\widehat{\mV})^\top\widehat{\vp}$ together with $\|\sum_t(p_t-\widehat{p}_t)\vv_t\|\le(\max_t\|\vv_t\|)\|\vp-\widehat{\vp}\|_1$ and $\sum_t\widehat{p}_t=1$ proves~\eqref{eq:attn_output_bound}.

\emph{Sharpness and tail remark.}
All five constants ($\frac{1}{2},\frac{1}{2},1,1,\frac{1}{\sqrt{2}}$ in terms of $\Delta_\infty$, i.e., $\frac{1}{8},\frac{1}{8},\frac{1}{4},\frac{1}{2},\frac{1}{2\sqrt{2}}$ in terms of $\operatorname{osc}(\vect{\delta})$, for $\KL(\vp\|\widehat{\vp})$, $\KL(\widehat{\vp}\|\vp)$, their sum, $\ell_1$, and $\ell_2$, respectively) are asymptotically sharp at $N_{\mathrm{ctx}}=2$ with $\vz=(\frac{a}{2},0),\widehat{\vz}=(-\frac{a}{2},0)$ as $a\to 0$.

Moreover, when per-token errors $\delta_t$ are $\sigma^2$-sub-Gaussian ($\E[e^{\lambda\delta_t}]\le e^{\lambda^2\sigma^2/2}$ for all $\lambda\in\R$, with $\sigma>0$), Gaussian randomization with $G\sim\mathcal{N}(0,1)$ gives $\E[e^{\delta_t^2/(4\sigma^2)}]\le\sqrt{2}$.
Applying Jensen's inequality and bounding the maximum by the sum then yields
$e^{\E[\|\vect{\delta}\|_\infty^2]/(4\sigma^2)}\le\E[\max_t e^{\delta_t^2/(4\sigma^2)}]\le\sum_t\E[e^{\delta_t^2/(4\sigma^2)}]\le\sqrt{2}\,N_{\mathrm{ctx}}$,
so $\E[\|\vect{\delta}\|_\infty^2]\le 4\sigma^2\log(\sqrt{2}\,N_{\mathrm{ctx}})$, replacing the naive linear sum bound $\sum_t\E[\delta_t^2]$ with logarithmic $N_{\mathrm{ctx}}$ scaling.
For bilinear logit errors $\delta_t=\frac{1}{\sqrt{d}}\vq^\top\ve(\vk_t)$, $\sigma^2$-sub-Gaussianity is an idealized tail model (unconditional products of Gaussian vectors are sub-exponential rather than sub-Gaussian) and still scales logarithmically with $N_{\mathrm{ctx}}$ rather than removing context-length dependence altogether.
\end{proof}

\subsection{Proof of Proposition~\ref{prop:closed_form}, Sharpness, Fixed Points, and Three-Level Hierarchy}
\label{app:closed_form_proof}

\emph{Proof idea.}
Applying von Neumann--Ruhe to each trace factor of $\surr_m(\mA)$ reduces the $\mathrm{GL}_d(\R)$ problem to a scalar Cauchy--Schwarz bound over singular values $\sigma_i$; opposing monotonicity of $(\gamma_i)$ and $(\nu_i)$ makes equality characterization exact even under degenerate spectra, and the same inequality unifies the fixed-point condition and \thmref{thm:hierarchy_app}.

\begin{proof}[Proof of \propref{prop:closed_form}]
Recall that $\mC,\mM,\mN_m\succ 0$, $\surr_m(\mA)=\frac{1}{d}\tr(\mA^{-1}\mC\mA^{-\top})\tr(\mA^\top\mM\mA\mN_m)$, $\gamma_1\ge\cdots\ge\gamma_d>0$ are the eigenvalues of $\mM^{1/2}\mC\mM^{1/2}$, $0<\nu_1\le\cdots\le\nu_d$ are the eigenvalues of $\mN_m$ (with ordered orthonormal eigenbasis $\mQ_N$), and~\eqref{eq:A_update_v2} sets $\mA=\alpha\mM^{-1/2}\mU\diag((\gamma_i/\nu_i)^{1/4})\mQ_N^\top$ ($\alpha>0$) for an ordered orthonormal eigenbasis $\mU$ of $\mM^{1/2}\mC\mM^{1/2}$.
Set $\mF=\mM^{1/2}\mA\in\mathrm{GL}_d(\R)$ with SVD $\mF=\mV_L\diag(\sigma_i)\mV_R^\top$ ($\sigma_1\ge\cdots\ge\sigma_d>0$).
Then $(\mF\mF^\top)^{-1}$ has ascending eigenvalues $\sigma_1^{-2}\le\cdots\le\sigma_d^{-2}$ and $\mF^\top\mF$ has descending eigenvalues $\sigma_1^2\ge\cdots\ge\sigma_d^2$.
By the von Neumann--Ruhe trace inequality~\citep{ruhe1970} ($\tr(\mX\mY)\ge\sum_{i=1}^d\lambda_i^\downarrow(\mX)\lambda_i^\uparrow(\mY)$ for $\mX,\mY\succeq 0$),
\begin{align}
\tr(\mA^{-1}\mC\mA^{-\top})
&=\tr\!\left(\mM^{1/2}\mC\mM^{1/2}(\mF\mF^\top)^{-1}\right)
\ge\sum_{i=1}^{d}\frac{\gamma_i}{\sigma_i^2},\label{eq:ruhe_1_app}\\
\tr(\mA^\top\mM\mA\mN_m)
&=\tr(\mF^\top\mF\mN_m)
\ge\sum_{i=1}^{d}\sigma_i^2\nu_i.\label{eq:ruhe_2_app}
\end{align}
Multiplying~\eqref{eq:ruhe_1_app}--\eqref{eq:ruhe_2_app} and applying Cauchy--Schwarz yields, for every $\mA\in\mathrm{GL}_d(\R)$,
\begin{equation}
\surr_m(\mA)
\ge\frac{1}{d}\left(\sum_{i=1}^{d}\frac{\gamma_i}{\sigma_i^2}\right)\left(\sum_{i=1}^{d}\sigma_i^2\nu_i\right)
\ge\frac{1}{d}\left(\sum_{i=1}^{d}\sqrt{\gamma_i\nu_i}\right)^2.
\label{eq:scalar_surrogate_app}
\end{equation}
Substituting~\eqref{eq:A_update_v2} gives $\sigma_i=\alpha(\gamma_i/\nu_i)^{1/4}$ (automatically non-increasing since $\gamma_i$ is non-increasing and $\nu_i$ is non-decreasing) and achieves equality throughout~\eqref{eq:ruhe_1_app}--\eqref{eq:scalar_surrogate_app}, with $\alpha>0$ cancelling between the two traces.

Conversely, equality in~\eqref{eq:scalar_surrogate_app} requires equality in Cauchy--Schwarz (forcing $\sigma_i=\alpha(\gamma_i/\nu_i)^{1/4}$ for a common $\alpha>0$) and equality in both~\eqref{eq:ruhe_1_app} and~\eqref{eq:ruhe_2_app}.
Writing $\bar{\gamma}_i:=(\mV_L^\top\mM^{1/2}\mC\mM^{1/2}\mV_L)_{ii}$ (with $\sum_i\bar{\gamma}_i=\sum_i\gamma_i$), Abel summation gives
\begin{equation*}
\tr\!\big(\mM^{1/2}\mC\mM^{1/2}(\mF\mF^\top)^{-1}\big)-\sum_{i=1}^d\gamma_i\sigma_i^{-2}
=\sum_{k=1}^{d-1}\big(\sigma_{k+1}^{-2}-\sigma_k^{-2}\big)\sum_{i=1}^k(\gamma_i-\bar{\gamma}_i)=0.
\end{equation*}
Every term is non-negative because $\sigma_{k+1}^{-2}-\sigma_k^{-2}\ge 0$ and $\sum_{i=1}^k(\gamma_i-\bar{\gamma}_i)\ge 0$ (by Schur--Horn majorization / Ky Fan's maximum principle).
Because $\nu_k\le\nu_{k+1}$, every strict spectral jump $\gamma_k>\gamma_{k+1}$ forces $\sigma_k>\sigma_{k+1}$, hence $\sigma_{k+1}^{-2}-\sigma_k^{-2}>0$ and $\sum_{i=1}^k\bar{\gamma}_i=\sum_{i=1}^k\gamma_i$.
Equality in Ky Fan's maximum principle forces the first $k$ columns of $\mV_L$ to span the top-$k$ invariant subspace of $\mM^{1/2}\mC\mM^{1/2}$.
Inducting across the distinct eigenspaces of $\mM^{1/2}\mC\mM^{1/2}$ from top to bottom kills off-diagonal blocks between distinct eigenspaces (with each degenerate block equal to $\gamma\mI$ for its eigenvalue $\gamma$), forcing $\mV_L^\top\mM^{1/2}\mC\mM^{1/2}\mV_L=\diag(\gamma_1,\ldots,\gamma_d)$; symmetrically, every jump $\nu_k<\nu_{k+1}$ forces $\sigma_k>\sigma_{k+1}$, yielding $\mV_R^\top\mN_m\mV_R=\diag(\nu_1,\ldots,\nu_d)$.
Thus $\mV_L$ and $\mV_R$ are ordered orthonormal eigenbases of $\mM^{1/2}\mC\mM^{1/2}$ and $\mN_m$, proving~\eqref{eq:A_update_v2}.
\end{proof}

\paragraph{Semidefinite extension and sharpness of $\mC,\mM,\mN_m\succ 0$.}
For any positive semidefinite $\mC,\mM,\mN_m\succeq 0$, let $(\mC_\epsilon,\mM_\epsilon,\mN_\epsilon)=(\mC+\epsilon\mI,\mM+\epsilon\mI,\mN_m+\epsilon\mI)\succ 0$ ($\epsilon>0$).
Monotonicity of $\tr(\mP\mQ)$ on PSD cones gives $\surr(\mA;\mC,\mM,\mN_m)\le\surr(\mA;\mC_\epsilon,\mM_\epsilon,\mN_\epsilon)$ for all $\mA\in\mathrm{GL}_d(\R)$.
Evaluating at $\mA=\mA_{\mathrm{opt}}(\mC_\epsilon,\mM_\epsilon,\mN_\epsilon)$ yields $\inf_{\mA\in\mathrm{GL}_d(\R)}\surr_m(\mA)\le\frac{1}{d}(\sum_i\sqrt{\gamma_i(\epsilon)\nu_i(\epsilon)})^2$; conversely, for any fixed $\mA\in\mathrm{GL}_d(\R)$, $\surr(\mA;\mC_\epsilon,\mM_\epsilon,\mN_\epsilon)\ge\frac{1}{d}(\sum_i\sqrt{\gamma_i(\epsilon)\nu_i(\epsilon)})^2$.
Letting $\epsilon\downarrow 0$ (using continuity of eigenvalues of $\mM_\epsilon^{1/2}\mC_\epsilon\mM_\epsilon^{1/2}$ and $\mN_\epsilon$) proves $\inf_{\mA\in\mathrm{GL}_d(\R)}\surr_m(\mA)=\frac{1}{d}(\sum_{i=1}^d\sqrt{\gamma_i\nu_i})^2$ for all $\mC,\mM,\mN_m\succeq 0$.
However, $\mC,\mM,\mN_m\succ 0$ is sharp for attainment in $\mathrm{GL}_d(\R)$: if any single matrix among $\{\mC,\mM,\mN_m\}$ is singular and nonzero while the other two are positive definite, every $\mA\in\mathrm{GL}_d(\R)$ gives strict inequality $\surr_m(\mA)>\frac{1}{d}(\sum_i\sqrt{\gamma_i\nu_i})^2$, so every minimizing sequence degenerates ($\sigma_{\max}(\mA)/\sigma_{\min}(\mA)\to\infty$; any sequence with bounded condition number has a scale-normalized convergent subsequence in $\mathrm{GL}_d(\R)$). Indeed, depending on which matrix is singular:
\begin{itemize}
\item $\mN_m$ singular ($\nu_1=0<\nu_d$): dropping the strictly positive $\gamma_1/\sigma_1^2$ term in~\eqref{eq:ruhe_1_app} and multiplying with~\eqref{eq:ruhe_2_app} ($>0$ since $\nu_d>0$) yields strict inequality by Cauchy--Schwarz.
\item $\mC$ singular ($\gamma_d=0<\gamma_1$): dropping the strictly positive $\sigma_d^2\nu_d$ term in~\eqref{eq:ruhe_2_app} and multiplying with~\eqref{eq:ruhe_1_app} ($>0$ since $\gamma_1>0$) yields strict inequality by Cauchy--Schwarz.
\item $\mM$ singular: setting $\mG:=\mA^\top\mM\mA\succeq 0$ (rank $r\in\{1,\ldots,d-1\}$), $\mX:=\mA^{-1}\mC\mA^{-\top}\succ 0$, and $\mP_{\mG}$ the orthogonal projector onto $\operatorname{im}(\mG)$, the projection $\widetilde{\mX}:=\mP_{\mG}\mX\mP_{\mG}$ gives $\tr(\mX)-\tr(\widetilde{\mX})=\tr((\mI-\mP_{\mG})\mX(\mI-\mP_{\mG}))>0$ while preserving $\tr(\mG\mN_m)>0$ and the spectrum $\{\gamma_i\}$ (since $\widetilde{\mX}\mG=\mP_{\mG}\mX\mG$ shares the nonzero eigenvalues of $\mG\mX$, which is similar to $\mC\mM$). Restricting $(\widetilde{\mX},\mG)$ to $\operatorname{im}(\mG)$ gives $r\times r$ SPD blocks $\widetilde{\mX}_1,\mG_1$ with nonzero eigenvalues $\sigma_1^2\ge\cdots\ge\sigma_r^2>0$ of $\mG$ and $\lambda(\mG_1^{1/2}\widetilde{\mX}_1\mG_1^{1/2})=(\gamma_1,\ldots,\gamma_r)$.
Applying von Neumann--Ruhe and Cauchy--Schwarz (with $\sigma_{r+1}=\cdots=\sigma_d=0$ and $\gamma_{r+1}=\cdots=\gamma_d=0$) then yields $\frac{1}{d}\tr(\widetilde{\mX})\tr(\mG\mN_m)\ge\frac{1}{d}(\sum_{i=1}^r\gamma_i/\sigma_i^2)(\sum_{i=1}^r\sigma_i^2\nu_i)\ge\frac{1}{d}(\sum_{i=1}^d\sqrt{\gamma_i\nu_i})^2$; combining with $\tr(\mX)>\tr(\widetilde{\mX})$ gives $\surr_m(\mA)>\frac{1}{d}(\sum_{i=1}^d\sqrt{\gamma_i\nu_i})^2$.
\end{itemize}
This justifies the $10^{-12}\lambda_{\max}$ spectral flooring in \appref{app:calib_alg}.

\paragraph{Contrast with classical noise-aware transform coding~\citep{diamantaras1999}.}
In brief, classical additive-noise transform coding solves a power-constrained Wiener problem with water-filling truncation, whereas our scale-equivariant KV quantizer produces multiplicative noise and yields an unconstrained, scale-invariant fourth-root spectrum $(\gamma_i/\nu_i)^{1/4}$ across all $d$ modes.
Classical noise-aware transform coding minimizes $\E\|\vk-\mB(\mA\vk+\mathbf{n})\|_2^2$ under \emph{additive}, signal-independent zero-mean noise $\mathbf{n}$ with fixed covariance $\mN$ (eigenvalues $\nu_i$) and signal covariance $\mC$ (eigenvalues $\lambda_i$), using separate encoder/decoder maps $\mB\neq\mA^{-1}$ and an explicit transmit-power constraint $\tr(\mA\mC\mA^\top)\le P$. Its KKT optimum pairs a Wiener decoder $\mB=\mC\mA^\top(\mA\mC\mA^\top+\mN)^{-1}$ with water-filling mode powers $a_i^2\lambda_i=(\mu^{-1/2}\sqrt{\lambda_i\nu_i}-\nu_i)_+$ for Lagrange multiplier $\mu>0$, yielding active-mode $1+a_i^2\lambda_i/\nu_i=\mu^{-1/2}(\lambda_i/\nu_i)^{1/2}$ and truncating weak modes with $\lambda_i/\nu_i\le\mu$.
By contrast, a scale-equivariant KV quantizer induces \emph{multiplicative} noise $\ve_{\mA}(\vk)=\sqrt{a_{\mA}(\vk)}\,\mA\veta_{\mA}(\vk)$ whose amplitude scales with $\sqrt{a_{\mA}(\vk)}$ (energy $a_{\mA}(\vk)=\|\mA^{-1}\vk\|_2^2/d$), requires an exact inverse pair $(\mA^{-1},\mA)$ over the non-compact group $\mathrm{GL}_d(\R)$ without a power constraint, and weights distortion by an anisotropic downstream query metric $\mM$.
Because global rescaling $\mA\mapsto c\mA$ cancels between $\mA^{-1}$ and $\mA$, the objective becomes the scale-invariant bilinear trace product~\eqref{eq:surrogate_v2} rather than a constrained sum, yielding the fourth-root spectrum $(\gamma_i/\nu_i)^{1/4}$ across all $d$ modes (without water-filling truncation) via von Neumann--Ruhe and Cauchy--Schwarz.

\paragraph{Mode-wise equipartition and fixed points.}
Define the transformed-key covariance $\mSigma_{\vy}(\mA_{m+1}):=\mA_{m+1}^{-1}\mC\mA_{m+1}^{-\top}$ and the query-pullback metric $\mG(\mA_{m+1}):=\mA_{m+1}^\top\mM\mA_{m+1}$. Substituting~\eqref{eq:A_update_v2} shows that both matrices align and balance mode-by-mode in $\mQ_N$:
\begin{equation}
\mSigma_{\vy}(\mA_{m+1})=\alpha^{-2}\mQ_N\diag\!\big(\sqrt{\gamma_i\nu_i}\big)\mQ_N^\top,
\qquad
\mN_m^{1/2}\mG(\mA_{m+1})\mN_m^{1/2}=\alpha^2\mQ_N\diag\!\big(\sqrt{\gamma_i\nu_i}\big)\mQ_N^\top.
\label{eq:equipartition_app}
\end{equation}
Consequently, for $\mN_\star:=\mN(\mA_\star)\succ 0$, $\mA_\star\in\argmin_{\mA\in\mathrm{GL}_d(\R)}\surr_{\mN_\star}(\mA)$ holds \emph{if and only if}:
(i)~$\mG(\mA_\star)$ and $\mN_\star$ commute and satisfy $\mSigma_{\vy}(\mA_\star)=c\,\mN_\star^{1/2}\mG(\mA_\star)\mN_\star^{1/2}=c\,\mG(\mA_\star)\mN_\star$ for some $c>0$; and
(ii)~the jointly diagonalizable matrices $\mG(\mA_\star)\mSigma_{\vy}(\mA_\star)$ (isospectral to $\mM^{1/2}\mC\mM^{1/2}$) and $\mN_\star$ have opposing spectral orderings.
Necessity is~\eqref{eq:equipartition_app} with $c=\alpha^{-4}$. For sufficiency, let $s_i$, $g_i$, and $\nu_i$ be the matched eigenvalues of $\mSigma_{\vy}(\mA_\star)$, $\mG(\mA_\star)$, and $\mN_\star$ in a joint eigenbasis, ordered via~(ii) so that $g_is_i=\gamma_i$ is non-increasing and $\nu_i$ is non-decreasing. Then $s_i=cg_i\nu_i$ and $g_is_i=\gamma_i$ yield $s_i=\sqrt{c\gamma_i\nu_i}$ and $g_i\nu_i=\sqrt{\gamma_i\nu_i/c}$, so $\surr_{\mN_\star}(\mA_\star)=\frac{1}{d}(\sum_i s_i)(\sum_i g_i\nu_i)=\frac{1}{d}(\sum_i\sqrt{\gamma_i\nu_i})^2$.
Note that a fixed point $\mA_\star\in\argmin_{\mA\in\mathrm{GL}_d(\R)}\surr_{\mN_\star}(\mA)$ of the frozen-$\mN$ update is generally not a stationary point of the true objective $L_M(\mA)$, because the frozen surrogate omits the implicit response of the error covariance (and scale--shape covariance $\tau(\mA)$, or $s(\mA)\tr(\mG(\mA)\,\mathrm{D}\mN^{\mathrm{pop}}(\mA))$ under the energy-weighted $\mN^{\mathrm{pop}}$ of \corref{cor:descent_pop_app}, where differentiable).

\emph{Intuition.} \thmref{thm:hierarchy_app} formalizes a three-level transform hierarchy in the frozen-$\mN_0$ and Haar-averaged surrogates ($\surr_0,\surr_{\bar{\nu}\mI}$): error-aware $\mA_1$ beats white-noise $\mA_0$ in $\surr_0$ whenever error covariance $\mN_0$ is anisotropic, and $\mA_0$ (in $\surr_{\bar{\nu}\mI}$) beats purely $\mM$-orthogonal transforms whenever the key--query spectrum $(\gamma_i)$ is non-uniform.

\begin{theorem}[Spectral gain decomposition and three-level transform hierarchy]
\label{thm:hierarchy_app}
Under the assumptions of \propref{prop:closed_form}, let $\mA_0=\mM^{-1/2}\mU\diag(\gamma_i^{1/4})\mU_{\mathrm{r}}^\top$ be any isotropic-noise minimizer (unit scale WLOG, as positive scalars cancel in $\surr_0$, $\surr_{\bar{\nu}\mI}$, and $\mN(\cdot)$; $\mU_{\mathrm{r}}\in O(d)$; $\mU$ an ordered orthonormal eigenbasis of $\mM^{1/2}\mC\mM^{1/2}$), let $\mN_0=\mN(\mA_0)\succ 0$ have eigendecomposition $\mN_0=\mQ_N\diag(\nu_i)\mQ_N^\top$ with eigenvalues $0<\nu_1\le\cdots\le\nu_d$ and mean $\bar{\nu}=\frac{1}{d}\tr(\mN_0)$, let $\mA_1:=\mA_{\mathrm{opt}}(\mC,\mM,\mN_0)$, and let $\tilde{\nu}_i:=(\mU_{\mathrm{r}}^\top\mN_0\mU_{\mathrm{r}})_{ii}$ (diagonal entries in the $\mU_{\mathrm{r}}$ basis).
Define:
\begin{itemize}[leftmargin=1.4em,itemsep=1pt,parsep=0pt,topsep=2pt]
\item spectral weights $Z=\sum_{i=1}^{d}\sqrt{\gamma_i}$ and $p_i=\sqrt{\gamma_i}/Z>0$;
\item the frozen-noise surrogate $\surr_0(\mA):=\frac{1}{d}\tr(\mA^{-1}\mC\mA^{-\top})\tr(\mA^\top\mM\mA\,\mN_0)$ and the Haar-averaged (isotropized) surrogate $\surr_{\bar{\nu}\mI}(\mA):=\frac{1}{d}\tr(\mA^{-1}\mC\mA^{-\top})\tr(\mA^\top\mM\mA\,\bar{\nu}\mI)=\E_{\mQ\sim\mathrm{Haar}(O(d))}[\surr_0(\mA\mQ)]$.
\end{itemize}
Then:
\begin{enumerate}
\item The frozen-model improvement $\Delta_0=\surr_0(\mA_0)-\surr_0(\mA_1)$ decomposes into two nonnegative terms:
\begin{equation}
\Delta_0=\frac{Z^2}{d}\Big(\underbrace{\E_{i\sim p}[\tilde{\nu}_i-\nu_i]}_{\text{eigenbasis alignment }\ge 0}
+\underbrace{\Var_{i\sim p}\!\big(\sqrt{\nu_i}\big)}_{\text{anisotropy scaling }\ge 0}\Big)\ge 0,
\end{equation}
with $\Delta_0=0$ if and only if $\mN_0=\bar{\nu}\mI$.
\item Across transform families, $\mA_1=\mA_{\mathrm{opt}}(\mC,\mM,\mN_0)$ satisfies $\surr_0(\mA_1)\le\surr_0(\mA_0)$ by Claim~1, while the isotropized objectives obey the three-level hierarchy
\begin{equation}
\underbrace{\frac{1}{d}\left(\sum_{i=1}^{d}\sqrt{\gamma_i\nu_i}\right)^2}_{\surr_0(\mA_1),\ \mA_1=\mA_{\mathrm{opt}}(\mC,\mM,\mN_0)}
\le
\underbrace{\frac{1}{d}\left(\sum_{i=1}^{d}\sqrt{\gamma_i}\right)^2\bar{\nu}}_{\surr_{\bar{\nu}\mI}(\mA_0),\ \mA_0=\mA_{\mathrm{opt}}(\mC,\mM,\mI)}
\le
\underbrace{\left(\sum_{i=1}^{d}\gamma_i\right)\bar{\nu}}_{\surr_0(\mA_{\mathrm{orth}})=\surr_{\bar{\nu}\mI}(\mA_{\mathrm{orth}}),\ \mA_{\mathrm{orth}}=\mM^{-1/2}\mQ,\ \mQ\in O(d)},
\label{eq:three_level_hierarchy_app}
\end{equation}
with:
\begin{itemize}[leftmargin=1.4em,itemsep=1pt,parsep=0pt,topsep=2pt]
\item \emph{First gap:} $\surr_{\bar{\nu}\mI}(\mA_0)-\surr_0(\mA_1)=\frac{Z^2}{d}\big((\bar{\nu}-\E_p[\nu_i])+\Var_p(\sqrt{\nu_i})\big)\ge 0$ ($\bar{\nu}$ replaces Claim~1's $\tilde{\nu}_i$ under Haar averaging; equality iff $\mN_0=\bar{\nu}\mI$).
\item \emph{Second-to-third ratio:} with effective rank $r_{1/2}(\mM^{1/2}\mC\mM^{1/2}):=(\sum_i\sqrt{\gamma_i})^2/\sum_i\gamma_i$, the ratio equals $r_{1/2}(\mM^{1/2}\mC\mM^{1/2})/d\in[1/d,1]$ (equal to $1$ iff $\gamma_1=\cdots=\gamma_d$).
\end{itemize}
For a fixed orientation $\mU_{\mathrm{r}}$, the realized value $\surr_0(\mA_0)=\frac{Z^2}{d}\E_p[\tilde{\nu}_i]$ can lie either above or below $\surr_{\bar{\nu}\mI}(\mA_0)=\frac{Z^2}{d}\bar{\nu}$.
\end{enumerate}
\end{theorem}

\begin{proof}
For $\mA_0$, $s(\mA_0):=\frac{1}{d}\tr(\mA_0^{-1}\mC\mA_0^{-\top})=Z/d$ and $\mG(\mA_0)=\mU_{\mathrm{r}}\diag(\sqrt{\gamma_i})\mU_{\mathrm{r}}^\top$, so $\surr_0(\mA_0)=\frac{Z^2}{d}\E_p[\tilde{\nu}_i]$, while \propref{prop:closed_form} gives $\surr_0(\mA_1)=\frac{Z^2}{d}(\E_p[\sqrt{\nu_i}])^2=\frac{Z^2}{d}(\E_p[\nu_i]-\Var_p(\sqrt{\nu_i}))$.
Subtracting proves the identity in Claim~1.
Since $p_1\ge\cdots\ge p_d>0$ and $\nu_1\le\cdots\le\nu_d$, von Neumann--Ruhe gives $\E_p[\tilde{\nu}_i]=\tr(\diag(\vp)\,\mU_{\mathrm{r}}^\top\mN_0\mU_{\mathrm{r}})\ge\sum_i p_i\nu_i=\E_p[\nu_i]$ (equivalently, $\E_p[\tilde{\nu}_i-\nu_i]=\sum_{k=1}^{d-1}(p_k-p_{k+1})\sum_{i=1}^k(\tilde{\nu}_i-\nu_i)\ge 0$ via the doubly-stochastic matrix $W_{ij}=(\mU_{\mathrm{r}}^\top\mQ_N)_{ij}^2$).
Because every $p_i>0$, $\Delta_0=0$ implies $\Var_p(\sqrt{\nu_i})=0$, i.e., $\nu_1=\cdots=\nu_d=\bar{\nu}$, so $\mN_0=\bar{\nu}\mI$ (and conversely).
For Claim~2, $\surr_{\bar{\nu}\mI}(\mA_0)=\frac{Z^2}{d}\bar{\nu}$; subtracting $\surr_0(\mA_1)$ gives the stated gap, where $\bar{\nu}-\E_p[\nu_i]\ge 0$ by Chebyshev's sum inequality for oppositely ordered $(p_i)$ and $(\nu_i)$, with total gap $0$ iff $\Var_p(\sqrt{\nu_i})=0\iff\mN_0=\bar{\nu}\mI$.
Finally, for any $\mQ\in O(d)$, $s(\mA_{\mathrm{orth}})=\frac{1}{d}\sum_i\gamma_i$ and $\mG(\mA_{\mathrm{orth}})=\mI_d$ give $\surr_0(\mA_{\mathrm{orth}})=\surr_{\bar{\nu}\mI}(\mA_{\mathrm{orth}})=(\sum_i\gamma_i)\bar{\nu}$, and $\sum_i\gamma_i\le Z^2\le d\sum_i\gamma_i$ (positivity of $\gamma_i$ and Cauchy--Schwarz) yields $r_{1/2}/d\in[1/d,1]$ and the second inequality (with equality, i.e., ratio $1$, iff $\gamma_1=\cdots=\gamma_d$).
\end{proof}

\subsection{Optional Local Transfer Diagnostic}
\label{app:descent_proof}

\emph{Proof idea.}
This subsection bounds when a frozen-geometry update $\mA_{m+1}$ reduces the true loss $L_M$, not just the surrogate $\surr_m$. Using the diagonalization of $\mG(\mA_{m+1})$ from~\eqref{eq:A_update_v2}, off-diagonal noise-drift terms cancel identically in the trace, leaving a one-sided diagonal drift certificate (weighted by $\pi_i$, defined in \thmref{thm:descent_app}) no looser than uniform spectral bounds.

Define $a_{\mA}(\vk)=\|\mA^{-1}\vk\|_2^2/d$ (for key vector $\vk$) and $s(\mA)=\E[a_{\mA}]=\frac{1}{d}\tr(\mA^{-1}\mC\mA^{-\top})$.
The true quantizer loss satisfies $L_M(\mA)=\widetilde{L}(\mA)+\tau(\mA)$, where $\widetilde{L}(\mA)=s(\mA)\tr(\mG(\mA)\mN(\mA))$ (with pullback metric $\mG(\mA):=\mA^\top\mM\mA$) and $\tau(\mA)=\Cov(a_{\mA},\veta_{\mA}^\top\mG(\mA)\veta_{\mA})$ (for normalized quantization error $\veta_{\mA}$), so $\surr_m(\mA_m)=\widetilde{L}(\mA_m)$ because $\surr_m(\mA):=s(\mA)\tr(\mG(\mA)\mN_m)$ freezes $\mN(\mA)$ at $\mN_m=\mN(\mA_m)$.

\begin{theorem}[Local transfer of a frozen-geometry improvement]
\label{thm:descent_app}
Let $\mA_{m+1}=\alpha\mM^{-1/2}\mU\diag[(\gamma_i/\nu_i)^{1/4}]\mQ_N^\top$ ($\alpha>0$) be a \propref{prop:closed_form} update for $\mN_m=\mQ_N\diag(\nu_i)\mQ_N^\top\succ 0$, with $\Delta_m=\surr_m(\mA_m)-\surr_m(\mA_{m+1})\ge 0$ and $\mN_{m+1}=\mN(\mA_{m+1})\succeq 0$.
Set $\mE_{\mathrm{rel}}:=\mN_m^{-1/2}\mN_{m+1}\mN_m^{-1/2}-\mI$, and define the $\mQ_N$-diagonal relative drift $r_i$ (measuring how much noise variance grew along the $i$-th eigenmode of $\mN_m$) and normalized surrogate weights $\pi_i$ (that mode's share of $\surr_m(\mA_{m+1})$):
\begin{equation}
r_i := \frac{(\mQ_N^\top\mN_{m+1}\mQ_N)_{ii}-\nu_i}{\nu_i}
= (\mQ_N^\top\mE_{\mathrm{rel}}\mQ_N)_{ii},
\qquad
\pi_i := \frac{\sqrt{\gamma_i\nu_i}}{\sum_{j=1}^d\sqrt{\gamma_j\nu_j}},
\end{equation}
with $(r_i)_+:=\max(r_i,0)$ and $\vr_+:=((r_1)_+,\ldots,(r_d)_+)^\top$.
Then:
\begin{enumerate}
\item \textbf{Exact $\mQ_N$-diagonal transfer identity:}
\begin{equation}
\widetilde{L}(\mA_{m+1})-\widetilde{L}(\mA_m)
= -\Delta_m + \surr_m(\mA_{m+1})\sum_{i=1}^d \pi_i r_i.
\label{eq:thm_a2_exact_app}
\end{equation}
\item \textbf{One-sided $\boldsymbol{\pi}$-weighted certificate and coarser norm bounds:}
\begin{equation}
L_M(\mA_{m+1})-L_M(\mA_m)
\le -\Delta_m + D_m^{(\pi)} + |\tau(\mA_{m+1})-\tau(\mA_m)|,
\label{eq:thm_a2_cert_app}
\end{equation}
where $D_m^{(\pi)}:=\surr_m(\mA_{m+1})\,\E_{i\sim\boldsymbol{\pi}}[(r_i)_+]$ obeys the chain
\begin{equation}
D_m^{(\pi)}
\le \surr_m(\mA_{m+1})\min\!\Big(\|\boldsymbol{\pi}\|_2\|\vr_+\|_2,\;\max_i (r_i)_+\Big)
\le \surr_m(\mA_{m+1})\,\lambda_{\max}(\mE_{\mathrm{rel}})_+
\le D_m^{\mathrm{rel}},
\label{eq:thm_a2_chain_app}
\end{equation}
with $D_m^{\mathrm{rel}}:=\surr_m(\mA_{m+1})\|\mE_{\mathrm{rel}}\|_{\mathrm{op}}$.
Moreover, for any invertible $\mA_{m+1}\in\mathrm{GL}_d(\R)$ and with $D_m:=s(\mA_{m+1})\tr(\mG(\mA_{m+1}))\|\mN_{m+1}-\mN_m\|_{\mathrm{op}}$, the frozen-to-true surrogate part $\widetilde{L}$ (without $\tau$) satisfies the basis-free one-sided bound:
\begin{equation*}
\begin{aligned}
\widetilde{L}(\mA_{m+1})-\widetilde{L}(\mA_m)
&\le -\Delta_m+\min\!\big(s(\mA_{m+1})\tr(\mG(\mA_{m+1}))\lambda_{\max}(\mN_{m+1}-\mN_m)_+,\;\surr_m(\mA_{m+1})\lambda_{\max}(\mE_{\mathrm{rel}})_+\big)\\
&\le -\Delta_m+\min(D_m,D_m^{\mathrm{rel}}).
\end{aligned}
\end{equation*}
\end{enumerate}
\end{theorem}

\begin{proof}
Write $\widetilde{L}(\mA_{m+1})-\widetilde{L}(\mA_m)=-\Delta_m+s(\mA_{m+1})\tr[\mG(\mA_{m+1})(\mN_{m+1}-\mN_m)]$.
By~\eqref{eq:equipartition_app}, the scale-invariant product is
$s(\mA_{m+1})\mG(\mA_{m+1})=\frac{1}{d}\big(\sum_j\sqrt{\gamma_j\nu_j}\big)\mQ_N\diag(\sqrt{\gamma_i/\nu_i})\mQ_N^\top$,
while $\surr_m(\mA_{m+1})=\frac{1}{d}(\sum_j\sqrt{\gamma_j\nu_j})^2$.
Evaluating the trace in the eigenbasis $\mQ_N$ eliminates all off-diagonal entries of $\mQ_N^\top(\mN_{m+1}-\mN_m)\mQ_N$ and yields
\begin{equation*}
\frac{1}{d}\!\left(\sum_{j=1}^d\sqrt{\gamma_j\nu_j}\right)\sum_{i=1}^d\sqrt{\frac{\gamma_i}{\nu_i}}\big((\mQ_N^\top\mN_{m+1}\mQ_N)_{ii}-\nu_i\big)
= \surr_m(\mA_{m+1})\sum_{i=1}^d\pi_i r_i,
\end{equation*}
proving~\eqref{eq:thm_a2_exact_app}.
Since $\pi_i\ge 0$, $\sum_i\pi_i=1$, and $r_i\le(r_i)_+$, we get $\sum_i\pi_i r_i\le\E_{i\sim\boldsymbol{\pi}}[(r_i)_+]$; Cauchy--Schwarz and $\ell_1$--$\ell_\infty$ H\"older yield the first inequality of~\eqref{eq:thm_a2_chain_app}.
Since $\mN_m^{-1/2}\vq_{N,i}=\nu_i^{-1/2}\vq_{N,i}$ for each column $\vq_{N,i}$ of $\mQ_N$, the Rayleigh quotient gives $r_i=\vq_{N,i}^\top\mE_{\mathrm{rel}}\vq_{N,i}\le\lambda_{\max}(\mE_{\mathrm{rel}})$, and taking $(\cdot)_+$ completes~\eqref{eq:thm_a2_chain_app}.
Adding $\tau(\mA_{m+1})-\tau(\mA_m)\le|\tau(\mA_{m+1})-\tau(\mA_m)|$ gives~\eqref{eq:thm_a2_cert_app}.
Finally, the opening identity $\widetilde{L}(\mA_{m+1})-\widetilde{L}(\mA_m)=-\Delta_m+s(\mA_{m+1})\tr[\mG(\mA_{m+1})(\mN_{m+1}-\mN_m)]$ holds for any $\mA_{m+1}\in\mathrm{GL}_d(\R)$. Combining $\mG(\mA_{m+1})\succeq 0$ (and $s(\mA_{m+1})\ge 0$) with $\mN_{m+1}-\mN_m\preceq\lambda_{\max}(\mN_{m+1}-\mN_m)_+\mI$ and $\mN_{m+1}-\mN_m=\mN_m^{1/2}\mE_{\mathrm{rel}}\mN_m^{1/2}\preceq\lambda_{\max}(\mE_{\mathrm{rel}})_+\mN_m$ (using $s(\mA_{m+1})\tr(\mG(\mA_{m+1})\mN_m)=\surr_m(\mA_{m+1})$ and $\lambda_{\max}(\cdot)_+\le\|\cdot\|_{\mathrm{op}}$) yields the basis-free bound.
\end{proof}

\begin{corollary}[Covariance-free transfer under energy-weighted $\mN^{\mathrm{pop}}$]
\label{cor:descent_pop_app}
Under the energy-weighted residual covariance $\mN^{\mathrm{pop}}(\mA):=\E[\vr_{\mA}\vr_{\mA}^\top]/s(\mA)=\E\!\left[\frac{a_{\mA}}{s(\mA)}\veta_{\mA}\veta_{\mA}^\top\right]$ (\appref{app:ext_remarks}), $L_M(\mA)=s(\mA)\tr(\mG(\mA)\mN^{\mathrm{pop}}(\mA))$ holds identically ($\tau^{\mathrm{pop}}\equiv 0$).
Hence for $\mN_m^{\mathrm{pop}}\succ 0$, \thmref{thm:descent_app} eliminates $|\tau(\mA_{m+1})-\tau(\mA_m)|$ completely:
\begin{equation}
L_M(\mA_{m+1})-L_M(\mA_m)
= -\Delta_m^{\mathrm{pop}} + \surr_m^{\mathrm{pop}}(\mA_{m+1})\sum_{i=1}^d\pi_i^{\mathrm{pop}} r_i^{\mathrm{pop}}
\le -\Delta_m^{\mathrm{pop}} + D_m^{(\pi),\mathrm{pop}},
\end{equation}
so $D_m^{(\pi),\mathrm{pop}}<\Delta_m^{\mathrm{pop}}$ directly certifies strict true-loss descent $L_M(\mA_{m+1})<L_M(\mA_m)$.
\end{corollary}

\paragraph{Empirical certification on \texttt{Qwen3-8B}.}
The main algorithm does not require this certificate because Eq.~\eqref{eq:selection_v2} selects directly on $\gD_{\mathrm{sel}}$.
On \texttt{Qwen3-8B} ($m{=}0{\to}1$, all $36$ layers / $288$ heads, $49{,}152$ fit keys/head), the certificate shows why mode weighting is essential.
The exact identity~\eqref{eq:thm_a2_exact_app} holds to $3.92{\times}10^{-7}$ and median $|\tau(\mA_1)-\tau(\mA_0)|$ is $0.83\%$ of $\Delta_0$.
Uniform spectral bounds are too loose, certifying $0/288$ heads: median drift drops from $3.68\times\Delta_0$ (two-sided $D_0^{\mathrm{rel}}$) to $2.14\times$ (one-sided $\lambda_{\max}$) and $1.45\times$ ($\max_i(r_i)_+$).
Weighting by $\boldsymbol{\pi}$ collapses the gap: Cauchy--Schwarz certifies $174/288$ heads ($60.4\%$, median $0.96\times\Delta_0$; $182/288$ drift-only, omitting $|\tau(\mA_1)-\tau(\mA_0)|$), and the one-sided bound $D_0^{(\pi)}$ certifies $265/288$ heads ($92.0\%$, median $0.75\times\Delta_0$; $267/288$ drift-only), matching the $277/288$ ($96.2\%$) fit and held-out descent ($278/288$ surrogate). Thus drift in low-weight modes does not impede descent.

\subsection{Proof of Proposition~\ref{prop:codec_contraction} and Parseval Identity}
\label{app:codec_contraction}

\emph{Proof idea.}
Orthogonality of $\mP_j$ turns each greedy step into an exact norm drop $\|\vz\|_1^2/d$; Szarek's $p=1$ Khintchine inequality and concavity of $\sqrt{\cdot}$ lower bound $\E\|\vz\|_1$ by the minimum row $\ell_1$ norm of $\mU$.

\begin{proof}[Proof of \propref{prop:codec_contraction}]
For one greedy step~\eqref{eq:greedy_v2}, set $\vz=\mP_j^\top\vr_{j-1}$, $\vs_j=\sign(\vz)$, and $c_j=\|\vz\|_1/d$.
Because $\mP_j$ is orthogonal, $\|\mP_j\vs_j\|_2^2=d$, $\vr_{j-1}^\top\mP_j\vs_j=\|\vz\|_1$, and $\|\vz\|_1\ge\|\vz\|_2=\|\vr_{j-1}\|_2$, giving $\|\vr_j\|_2^2=\|\vr_{j-1}\|_2^2-\|\vz\|_1^2/d\le(1-1/d)\|\vr_{j-1}\|_2^2$.
Telescoping over $j=1,\ldots,J$ and applying Cauchy--Schwarz yields the deterministic Parseval identity and gain bounds:
\begin{equation}
d\sum_{j=1}^{J}c_j^2=\|\vy\|_2^2-\|\vr_J\|_2^2,
\qquad
\sum_{j=1}^{J}|c_j|\le\sqrt{\frac{J}{d}}\,\|\vy\|_2,
\qquad
|c_j|\le\frac{\|\vr_{j-1}\|_2}{\sqrt{d}}.
\label{eq:parseval_app}
\end{equation}

Recall that $\mP_j^\top=\mU^\top\diag(\veps_j)\mU$. Condition on $\vr_{j-1}$ (if $\vr_{j-1}=\mathbf{0}$, the bound is trivial) and set $\va=\mU\vr_{j-1}$ ($\|\va\|_2=\|\vr_{j-1}\|_2$), $p_k:=a_k^2/\|\va\|_2^2$ ($\sum_k p_k=1$), and $v_i:=\sum_{k=1}^d U_{ki}^2 a_k^2=\|\va\|_2^2\sum_k p_k U_{ki}^2$.
Since $z_i=\sum_{k=1}^d U_{ki}\varepsilon_{j,k}a_k$, Szarek's sharp $p=1$ Khintchine inequality~\citep{szarek1976} gives $\E_{\veps_j}|z_i|\ge\frac{1}{\sqrt{2}}\sqrt{v_i}$.
Summing over $i$ and applying concavity of $t\mapsto\sqrt{t}$ to $\sum_k p_k U_{ki}^2$,
\begin{equation*}
\E_{\veps_j}\|\vz\|_1
\ge \frac{1}{\sqrt{2}}\sum_{i=1}^d\sqrt{v_i}
\ge \frac{\|\va\|_2}{\sqrt{2}}\sum_{k=1}^d p_k\sum_{i=1}^d |U_{ki}|
\ge \frac{\beta(\mU)\sqrt{d}}{\sqrt{2}}\|\vr_{j-1}\|_2,
\end{equation*}
where $\beta(\mU):=d^{-1/2}\min_k\|\mU_{k,:}\|_1$.
With coherence $\mu(\mU):=\sqrt{d}\max_{a,b}|U_{ab}|$, we have $\beta(\mU)\ge 1/\mu(\mU)$ because $\|\mU_{k,:}\|_1\ge(\sum_i U_{ki}^2)/\max_i|U_{ki}|=1/\max_i|U_{ki}|\ge\sqrt{d}/\mu(\mU)$ for every row $k$.
By Jensen's inequality, $\E_{\veps_j}[\|\vz\|_1^2]\ge(\E_{\veps_j}\|\vz\|_1)^2\ge\frac{1}{2}\beta(\mU)^2 d\|\vr_{j-1}\|_2^2$, so $\E[\|\vr_j\|_2^2\mid\vr_{j-1}]\le(1-\frac{1}{2}\beta(\mU)^2)\|\vr_{j-1}\|_2^2$.
Iterating expectations over independent masks proves~\eqref{eq:geometric_contraction_v2}.

For Walsh--Hadamard $\mH$ ($|H_{ki}|=1/\sqrt{d}$), $\mu(\mH)=\beta(\mH)=1$ gives $\rho\le 1/2$; any $2$-sparse spectrum $\va=\frac{1}{\sqrt{2}}(\ve_{k_1}+\ve_{k_2})$ ($d\ge 2$, $k_1\ne k_2$) has $d/2$ zeros and $d/2$ entries of magnitude $\sqrt{2/d}$ in $\vz$ for every $\veps$, achieving $\|\vr_1\|_2^2=\frac{1}{2}\|\vr_0\|_2^2$ deterministically (proving sharpness).
For DCT-II $\mD$, $|D_{ki}|\le\sqrt{2/d}$ gives $\mu(\mD)\le\sqrt{2}$ and $\rho\le 3/4$ for all $d$.
To sharpen this bound at power-of-two dimensions $d=2^m$, we evaluate each row's $\ell_1$ norm explicitly.
When $d=2^m$, row $k=0$ has $\|\mD_{0,:}\|_1/\sqrt{d}=1$; for $1\le k<d$, let $g=\gcd(k,d)$, $d'=d/g\ge 2$ (even), and $k'=k/g$ (odd).
Then $i\mapsto k'(2i+1)\bmod 2d'$ visits each odd residue in $\{1,3,\ldots,2d'-1\}$ exactly $g$ times; pairing $r$ with $2d'-r$ and telescoping $2\sin(\frac{\pi}{2d'})\cos(\frac{\pi(2j+1)}{2d'})=\sin(\frac{\pi(j+1)}{d'})-\sin(\frac{\pi j}{d'})$ gives
\begin{equation*}
\frac{\|\mD_{k,:}\|_1}{\sqrt{d}}
= \frac{2\sqrt{2}}{d'}\sum_{j=0}^{d'/2-1}\cos\!\left(\frac{\pi(2j+1)}{2d'}\right)
= \frac{\sqrt{2}}{d'\sin\!\big(\frac{\pi}{2d'}\big)}
> \frac{2\sqrt{2}}{\pi},
\end{equation*}
using $\sin x<x$ for $x=\frac{\pi}{2d'}>0$, whence $\rho\le 1-\frac{1}{2}\beta(\mD)^2<1-4/\pi^2$.
Finally, $1$-sparse spectra $\va=\|\vr_{j-1}\|_2\ve_{k^\star}$ achieve $\|\vz\|_1=\|\mU_{k^\star,:}\|_1\|\vr_{j-1}\|_2\ge\beta(\mU)\sqrt{d}\|\vr_{j-1}\|_2$ deterministically with zero variance.
\end{proof}

\emph{Intuition.} This corollary lifts greedy Euclidean contraction (\propref{prop:codec_contraction}) to attention-weighted rate--distortion: normalized surrogate error decays geometrically in $J$ as $(r_{1/2}/d)\rho^J$, with an extra discount $\eta_{\mathrm{aniso}}\in[0,1]$ when residuals are anisotropic.

\begin{corollary}[Attention-metric and unconditional population rate--distortion]
\label{cor:attention_contraction}
Under the assumptions of \propref{prop:codec_contraction} with contraction factor $\rho$, let $\vr_J$ denote the greedy residual~\eqref{eq:greedy_v2} for $\vy=\mA^{-1}\vk$.
\begin{enumerate}[leftmargin=1.4em,itemsep=2pt,parsep=0pt,topsep=2pt]
\item \textbf{Pointwise $\mG$-metric contraction.} For any fixed $\mA\in\mathrm{GL}_d(\R)$ independent of $\veps$, pullback metric $\mG=\mA^\top\mM\mA\succ 0$, and encoder output $\widehat{\vy}_J$ satisfying $\|\vy-\widehat{\vy}_J\|_{\mG}^2\le\|\vr_J\|_{\mG}^2$,
\begin{equation}
\E_{\veps}\!\left[\|\vy-\widehat{\vy}_J\|_{\mG}^2\right]\le\lambda_{\max}(\mG)\,\rho^J\,\|\vy\|_2^2.
\end{equation}
This hypothesis holds for greedy initialization~\eqref{eq:greedy_v2}, continuous-gain \algref{alg:encoder_app}, and $\mG$-monotone refinements from $\vr_J$ (such as the guarded Hollow-Q and Rank-1 sign-flip stages of \algref{alg:rank1_polish_app}); it excludes unguarded Stage-2 dual-$L_2$ sweeps and regularized, clamped, or 16-bit-rounded gain updates. Normalizing Claim~1 by $\|\vy\|_{\mG}^2$ incurs the condition-number factor $\kappa(\mG)\rho^J$, which exceeds $1$ at $J{=}2$ whenever $\kappa(\mG)>1/\rho^2$; thus Claim~1 provides an asymptotic geometric rate in $J$ rather than a tight $J{=}2$ constant bound.
\item \textbf{Unconditional population rate--distortion.} Fix $\mA_0$ independently of $\veps$ (as holds for $\mA_0=\mA_{\mathrm{opt}}(\mC,\mM,\mI)$) with $\mC,\mM\succ 0$, and let $\widehat{\vy}_J$ satisfy $\|\vy-\widehat{\vy}_J\|_2\le\|\vr_J\|_2$ (e.g., greedy initialization~\eqref{eq:greedy_v2} or any unweighted Euclidean-nonincreasing refinement such as continuous-gain Stage-2 dual-$L_2$ sweeps, though not $\mM$-weighted sign refinement).

Let $\mN_0=\mN(\mA_0)\succeq 0$ have eigenvalues $0\le\nu_1\le\cdots\le\nu_d$ with mean $\bar{\nu}=\frac{1}{d}\tr(\mN_0)$. Recalling from \thmref{thm:hierarchy_app} the eigenvalues $\gamma_1\ge\cdots\ge\gamma_d>0$ of $\mM^{1/2}\mC\mM^{1/2}$, normalizer $Z:=\sum_{i=1}^d\sqrt{\gamma_i}$, and weights $p_i:=\sqrt{\gamma_i}/Z$ (distinct from $p_k$ above), define $\surr_0(\mA_1):=\inf_{\mA\in\mathrm{GL}_d(\R)}\surr_0(\mA)=\frac{1}{d}(\sum_{i=1}^d\sqrt{\gamma_i\nu_i})^2$ (attained by $\mA_1=\mA_{\mathrm{opt}}(\mC,\mM,\mN_0)$ whenever $\mN_0\succ 0$), and set $\eta_{\mathrm{aniso}}(\mN_0):=1-\Var_{p}(\sqrt{\nu})/\E_{p}[\nu]\in[0,1]$ (with $\eta_{\mathrm{aniso}}(\mN_0):=0$ if $\E_p[\nu]=0$).
Then, with $r_{1/2}(\mM^{1/2}\mC\mM^{1/2}):=Z^2/\sum_{i=1}^d\gamma_i$, unconditionally over the random masks $\veps$,
\begin{align}
\frac{\E_{\veps}[\surr_0(\mA_1)]}{\tr(\mM\mC)}
&\le \frac{r_{1/2}(\mM^{1/2}\mC\mM^{1/2})}{d}\,\rho^J, \label{eq:cor_rd_uncond_a}\\
\frac{\big(\E_{\veps}\!\big[\sqrt{\surr_0(\mA_1)}\big]\big)^2}{\tr(\mM\mC)}
&\le \frac{r_{1/2}(\mM^{1/2}\mC\mM^{1/2})}{d}\,\E_{\veps}\!\left[\eta_{\mathrm{aniso}}(\mN_0)\right]\rho^J. \label{eq:cor_rd_uncond_b}
\end{align}
\end{enumerate}
\end{corollary}
\begin{proof}
For Claim~1, $\|\vy-\widehat{\vy}_J\|_{\mG}^2\le\|\vr_J\|_{\mG}^2\le\lambda_{\max}(\mG)\|\vr_J\|_2^2$, and taking $\E_{\veps}$ invokes \propref{prop:codec_contraction}.
For Claim~2, \thmref{thm:hierarchy_app} gives the pointwise identity $\surr_0(\mA_1)=\frac{Z^2}{d}(\E_p[\sqrt{\nu}])^2=\frac{Z^2}{d}\E_p[\nu]\,\eta_{\mathrm{aniso}}(\mN_0)$ with $\eta_{\mathrm{aniso}}(\mN_0)\in[0,1]$.
Because $p_i=\sqrt{\gamma_i}/Z$ is non-increasing and $\nu_i$ is non-decreasing, Chebyshev's sum inequality yields $\E_p[\nu]\le\bar{\nu}$, whence pointwise
\begin{equation*}
\surr_0(\mA_1)\le\frac{Z^2}{d}\,\eta_{\mathrm{aniso}}(\mN_0)\,\bar{\nu}\le\frac{Z^2}{d}\,\bar{\nu}.
\end{equation*}
Since $\mN_0=\E_{\vk}[\veta_{\mA_0}\veta_{\mA_0}^\top]$ with $\veta_{\mA_0}=(\vy-\widehat{\vy}_J)/\sqrt{\|\vy\|_2^2/d}$~\eqref{eq:N_v2}, the factor $1/d$ in $\bar{\nu}=\frac{1}{d}\tr(\mN_0)$ cancels $d$, giving $\bar{\nu}=\E_{\vk}[\|\vy-\widehat{\vy}_J\|_2^2/\|\vy\|_2^2\,\mathbb{I}\{\vy\ne\mathbf{0}\}]$.
By Tonelli's theorem, $\|\vy-\widehat{\vy}_J\|_2\le\|\vr_J\|_2$, and \propref{prop:codec_contraction},
\begin{equation*}
\E_{\veps}[\bar{\nu}]
= \E_{\vk}\!\left[\frac{\E_{\veps}[\|\vy-\widehat{\vy}_J\|_2^2]}{\|\vy\|_2^2}\,\mathbb{I}\{\vy\ne\mathbf{0}\}\right]
\le \E_{\vk}\!\left[\frac{\E_{\veps}[\|\vr_J\|_2^2]}{\|\vy\|_2^2}\,\mathbb{I}\{\vy\ne\mathbf{0}\}\right]
\le \rho^J.
\end{equation*}
Taking $\E_{\veps}$ in $\surr_0(\mA_1)\le\frac{Z^2}{d}\bar{\nu}$ and dividing by $\tr(\mM\mC)=\sum_i\gamma_i$ (using $Z^2/\sum_i\gamma_i=r_{1/2}(\mM^{1/2}\mC\mM^{1/2})$) proves~\eqref{eq:cor_rd_uncond_a}.
Taking square roots in $\surr_0(\mA_1)\le\frac{Z^2}{d}\eta_{\mathrm{aniso}}(\mN_0)\bar{\nu}$ and applying Cauchy--Schwarz yields $\E_{\veps}[\sqrt{\surr_0(\mA_1)}]\le\frac{Z}{\sqrt{d}}\sqrt{\E_{\veps}[\eta_{\mathrm{aniso}}(\mN_0)]\,\E_{\veps}[\bar{\nu}]}$; squaring, applying $\E_{\veps}[\bar{\nu}]\le\rho^J$, and dividing by $\tr(\mM\mC)$ proves~\eqref{eq:cor_rd_uncond_b}.
\emph{Remark.} Whenever $\Cov_{\veps}(\eta_{\mathrm{aniso}}(\mN_0),\bar{\nu})\le 0$ additionally holds (verified empirically on $32/32$ \texttt{Qwen3-8B} KV heads across layers $0,12,24,35$ over $8$ mask seeds under greedy initialization, mean correlation $-0.600$, median $-0.680$; \appref{app:ablation_details}), the anisotropy discount $\E_{\veps}[\eta_{\mathrm{aniso}}(\mN_0)]$ also enters~\eqref{eq:cor_rd_uncond_a} directly.
\end{proof}

\subsection{Proofs of Proposition~\ref{prop:whitening} and Proposition~\ref{prop:morth}}
\label{app:sys_proofs}

\paragraph{Proof of \propref{prop:whitening}.}
Recall from \secref{sec:sys_whitening} that $\mR$ is a Cholesky/whitening factor with $\mM=\mR^\top\mR$, $\mB_j=\mA\mP_j/\mathrm{rms}(\mA\mP_j)$ are the RMS-scaled frame dictionaries (the identities below hold for any $\mB_j\in\R^{d\times d}$), $\mE_j=\mR\mB_j$, and $\ve_w=\mR\ve$ is the whitened error.
Substituting $\mM=\mR^\top\mR$ yields $\|\ve\|_{\mM}^2=\ve^\top\mR^\top\mR\ve=\|\ve_w\|_2^2$, $\mB_j^\top\mM\ve=(\mR\mB_j)^\top(\mR\ve)=\mE_j^\top\ve_w$, and $\mB_j^\top\mM\mB_k=(\mR\mB_j)^\top(\mR\mB_k)=\mE_j^\top\mE_k$, giving~(i)--(ii).
Since the nonzero singular values of $\mR$ are the square roots of the nonzero eigenvalues of $\mR^\top\mR=\mM$, $\sigma_i(\mR)=\sqrt{\lambda_i(\mM)}$ and hence $\kappa(\mR)=\sqrt{\kappa(\mM)}$ (for $\mM\succeq 0$, $\mM\ne\mathbf{0}$), giving~(iii).

\paragraph{Proof of \propref{prop:morth}.}
The $\mM_\lambda$-orthogonal fast frame chooses $\mB_j$ so that each single-plane update reduces to an exact Euclidean projection in the $\mM_\lambda$-whitened space.
Recall from \appref{sec:sys_morth} that $\mM_\lambda:=\mM+\lambda\mI_d\succ 0$, $\mB_j=\mM_\lambda^{-1/2}\mQ_j$ with $\mQ_j\in O(d)$, $\vr_{-j}:=\vk-\sum_{\ell\ne j}c_\ell\mB_\ell\vs_\ell$, $\tilde{\vr}_j:=\mM_\lambda^{1/2}\vr_{-j}$, and $\vu_j:=\mQ_j^\top\tilde{\vr}_j$.
Because $\mM_\lambda^{1/2}\mB_j=\mQ_j\in O(d)$ and $\|\vs_j\|_2^2=d$,
$\|\vr_{-j}-c_j\mB_j\vs_j\|_{\mM_\lambda}^2=\|\tilde{\vr}_j-c_j\mQ_j\vs_j\|_2^2=\|\tilde{\vr}_j\|_2^2-2c_j\vs_j^\top\vu_j+dc_j^2$.
For any $c_j\ge 0$, $\vs_j^\top\vu_j\le\|\vu_j\|_1$ with equality at $\vs_j^\star=\sign(\vu_j)$, and completing the square gives
$\|\tilde{\vr}_j\|_2^2-2c_j\|\vu_j\|_1+dc_j^2=\|\tilde{\vr}_j\|_2^2-\|\vu_j\|_1^2/d+d(c_j-\|\vu_j\|_1/d)^2$,
uniquely minimized at $c_j^\star=\|\vu_j\|_1/d$ with residual norm $\|\vr_{-j}\|_{\mM_\lambda}^2-\|\vu_j\|_1^2/d$.
Since $(\vs_j^\star,c_j^\star)$ is globally optimal over $\{\pm 1\}^d\times\R_{\ge 0}$ (and over $\{\pm 1\}^d\times\R$ by sign symmetry), every block update is non-increasing.
Finally, under $\tilde{\vy}=\mM_\lambda^{1/2}\vk$ and $\mQ_j=\mU^\top\diag(\veps_j)\mU$ with independent Rademacher masks (including DCT-II and Hadamard), one greedy pass matches~\eqref{eq:greedy_v2} (and any subsequent block sweeps can only reduce $\|\vk-\widehat{\vk}_J\|_{\mM_\lambda}^2$), so \propref{prop:codec_contraction} and $\mM\preceq\mM_\lambda$ yield $\E_{\veps}\|\vk-\widehat{\vk}_J\|_{\mM}^2\le\E_{\veps}\|\vk-\widehat{\vk}_J\|_{\mM_\lambda}^2\le\rho^J\|\vk\|_{\mM_\lambda}^2$.

\section{Algorithms, Scale Equivariance, and Rate Accounting}
\label{app:algorithms}

This appendix specifies calibration and encoder schedules (\appref{app:calib_alg}), scale equivariance and 16-bit ratio-ladder packing (\appref{app:rate_accounting}), and direct compressed-domain scoring complexity (\appref{app:direct_complexity}).

\subsection{Disjoint Calibration, Canonical \texorpdfstring{$\mA_0$}{A0}, and Coordinate-Refinement Schedules}
\label{app:calib_alg}

\paragraph{Calibration splits.}
\Algref{alg:calibration_app} details our sequence-disjoint calibration and per-head selection procedure.
Every sequence-disjoint run fits $(\vmu,\mM,\mC)$ and freezes the gain ratio ladder $\valpha$ solely on $\gD_{\mathrm{fit}}$ before selecting per head on $\gD_{\mathrm{sel}}$.
This applies to \texttt{Qwen3-8B} ($T{=}10$ rounds), \texttt{DeepSeek-R1-Distill-Llama-8B} ($T{=}3$), \texttt{DeepSeek-V2-Lite-Chat} ($24{\times}2\mathrm{K}$ fit / $8{\times}2\mathrm{K}$ selection sequences), and the PG19 check (\tabref{tab:calib_morth_app}), where $\alpha_j{=}\E[c_j/c_1]$ (\appref{app:rate_accounting}).
Strict sequence-disjoint $24/8$ runs with $\valpha$ frozen on $\gD_{\mathrm{fit}}$ are used for the primary \texttt{GPT-OSS-20B} (all 9 columns of Tables~\ref{tab:multi_arch}--\ref{tab:gptoss_raw_app}) and \texttt{Qwen3-32B} NOVA INT2 rows (\tabref{tab:qwen3_32b_app}); pooled $75\%/25\%$ token-split controls (refitting $\valpha$) agree within noise.
Main-table \texttt{Qwen3-8B} runs use $T{=}10$ rounds, with $T{=}3$ replays in \tabref{tab:head_hist_app} and \tabref{tab:calib_morth_app}.

\paragraph{Normalization and RMS-balanced frames.}
For numerical conditioning, we scale the round-$m$ noise covariance $\mN_m$ and query metric $\mM$ to unit mean diagonal ($\frac{1}{d}\tr(\mN_m)=1$, $\frac{1}{d}\tr(\mM)=1$).
Both positive scalars cancel in the objective and closed-form update, whereas unnormalized $\mN(\mA_m)$ is used for theoretical diagnostics.
For each fixed orthogonal basis pattern $\mP_j$ ($\mP_j^\top\mP_j=\mI_d$), synthesis and dual frames are stored with balanced per-pattern RMS scaling, $\mB_j := \mA\mP_j / \mathrm{rms}(\mA\mP_j) \in \R^{d\times d}$ and $\mW_j := \mP_j^\top\mA^{-1}\,\mathrm{rms}(\mA\mP_j)$ with $\mathrm{rms}(\mA\mP_j):=\|\mA\mP_j\|_F/\sqrt{d}$, preserving $\mW_j\mB_j=\mI_d$ identically.

\paragraph{Canonical isotropic initializer $\mA_0$ and matrix conditioning.}
The isotropic-noise surrogate $\surr_{\bar{\nu}\mI}(\mA_0)$ is invariant under right orthogonal transformations $\mU_{\mathrm{r}}\in O(d)$, so the code selects the canonical symmetric positive-definite (SPD) geometric-mean square root (a deterministic, basis-free choice):
\begin{equation*}
\mA_0 = \bigl(\mM^{-1/2}(\mM^{1/2}\mC\mM^{1/2})^{1/2}\mM^{-1/2}\bigr)^{1/2}.
\end{equation*}
In FP64, we symmetrize the inner geometric mean $\mX_0 := \mM^{-1/2}(\mM^{1/2}\mC\mM^{1/2})^{1/2}\mM^{-1/2}$ as $\frac{1}{2}(\mX_0+\mX_0^\top)$ before taking its SPD square root $\mA_0=\mX_0^{1/2}$, and normalize final transforms to $\|\mA\|_F=\sqrt{d}$.
For stability across calibration rounds, eigenvalues of $\mM^{1/2}\mC\mM^{1/2}$ and $\mN_m$ are floored at $10^{-12}\lambda_{\max}$ (clamped at $10^{-300}$), while $\mM$ and $\mX_0$ are floored at $10^{-12}$ during calibration (with the relative floor applied to $\mM$ as well in theoretical diagnostics).

\paragraph{Hollow-Q binary quadratic form and local fields.}
To optimize one sign vector $\vs_j$ while holding all other patterns fixed, we rewrite the $\mM$-weighted loss so constant self-terms drop out.
Using the RMS-normalized pattern $\mB_j$ defined above, let $\mH_{jk} := \mB_j^\top \mM \mB_k$ denote the $(j,k)$ metric Gram block, $\ve := \vk - \sum_{\ell=1}^J c_\ell \mB_\ell \vs_\ell$ the full reconstruction error, and $\vr_j := \vk - \sum_{\ell\ne j} c_\ell \mB_\ell \vs_\ell$ the residual excluding pattern $j$.
Expanding $\|\ve\|_{\mM}^2 = \|\vr_j - c_j \mB_j \vs_j\|_{\mM}^2$ as a function of the binary vector $\vs_j \in \{-1,+1\}^d$ gives
\begin{equation}
\|\ve\|_{\mM}^2
= \|\vr_j\|_{\mM}^2 + c_j^2 \tr(\mH_{jj})
  - 2 c_j \vs_j^\top \mB_j^\top \mM \vr_j
  + c_j^2 \vs_j^\top \mH_{jj}^\circ \vs_j,
\qquad
\mH_{jj}^\circ := \mH_{jj} - \operatorname{diagmat}(\mH_{jj}),
\label{eq:hollow_bqp_app}
\end{equation}
where $\operatorname{diagmat}(\mH_{jj})$ zeroes the off-diagonal entries of $\mH_{jj}$.
Because $s_{j,i}^2 \equiv 1$, the diagonal quadratic term $c_j^2\sum_{i=1}^d (\mH_{jj})_{ii} s_{j,i}^2 = c_j^2\tr(\mH_{jj})$ does not depend on the signs and becomes a constant.
Thus optimizing $\vs_j$ minimizes a quadratic objective whose quadratic matrix $\mH_{jj}^\circ$ has a zero diagonal (a \emph{hollow} matrix), which gives \newterm{Hollow-Q} its name.
Collecting all terms linear in $s_{j,i}$ yields the exact \newterm{hollow local field} on pattern $j$ (the negative half-gradient with respect to $c_j\vs_j$, excluding self-interaction):
\begin{equation}
\vh_j := \mB_j^\top \mM \vr_j - c_j \mH_{jj}^\circ \vs_j
= \mB_j^\top \mM \ve + c_j \vect{d}_j \odot \vs_j,
\label{eq:hollow_field_app}
\end{equation}
where $\odot$ is the Hadamard product and $\vect{d}_j$ is the vector of diagonal entries $(\mH_{jj})_{ii}$ (written $\vect{d}_j$ below to distinguish the diagonal vector from the diagonal matrix $\diag(\mH_{jj})=\operatorname{diagmat}(\mH_{jj})$ in \secref{sec:sys_whitening}).
Substituting $\vr_j = \ve + c_j \mB_j \vs_j$ and canceling the off-diagonal part of $c_j \mH_{jj} \vs_j$ against $c_j \mH_{jj}^\circ \vs_j$ leaves $c_j \vect{d}_j \odot \vs_j$, yielding the second equality.
For $c_j > 0$, setting $s_{j,i} = \sign\big((\vh_j)_i\big)$ minimizes~\eqref{eq:hollow_bqp_app} over $s_{j,i}\in\{-1,+1\}$ with all other signs fixed, uniquely whenever $(\vh_j)_i\ne 0$ (line~11 of \algref{alg:encoder_app} enforces $c_j \ge 0$, and at $c_j = 0$ the objective~\eqref{eq:hollow_bqp_app} is constant in $\vs_j$). This update is exact sequential coordinate descent (\algref{alg:encoder_app}, lines~7--10, written in transform coordinates $\vy$ with pullback metric $\mG$).

\paragraph{General-$J$ binary quantizer construction schedule.}
To construct binary sign codes for any $J\in\{2,3,4\}$ while keeping GPU operations parallel across all $d$ coordinates, \algref{alg:rank1_polish_app} runs five stages:
\begin{enumerate}[leftmargin=1.4em,itemsep=2pt,parsep=0pt,topsep=3pt]
\item \textbf{Dual greedy initialization:} $J$ greedy residual steps using the dual frames $\mW_j$.
\item \textbf{Dual-$L_2$ sweeps:} $S_{\mathrm{L2}}{=}6$ block coordinate-descent sweeps exploiting $\mW_j\mB_j=\mI_d$ with no extra GEMMs.
\item \textbf{Damped parallel Hollow-Q (\texttt{h3}/\texttt{h6}):} $n_{\mathrm{sw}}{=}3$ parallel sweeps at each annealing temperature $\tau\in(2.8, 1.9, 1.3)$ (denoted \texttt{h3}, or \texttt{h6} for $n_{\mathrm{sw}}{=}6$).
At temperature $\tau$, we evaluate the damped field $\vh_j^{\mathrm{damp}} := \mB_j^\top\mM\ve + \tau c_j \vect{d}_j\mathbin{\odot}\vs_j$, which adds diagonal inertia $(\tau-1)c_j\vect{d}_j\mathbin{\odot}\vs_j$ toward the current signs to suppress oscillations.
Candidate updates $\vs_j^{\mathrm{cand}}=\sign(\vh_j^{\mathrm{damp}})$ and optimal gain $c_j^{\mathrm{cand}}$ are committed only if they strictly reduce $\|\ve\|_{\mM}^2$.
\item \textbf{Zero-GEMM Rank-1 margin flips:} $B{=}2$ outer blocks of $K{=}8$ alternating single-sign flips per pattern (\algref{alg:rank1_polish_app}, Stage~4).
\item \textbf{Ratio-ladder gain packing and conditional refit:} 16-bit gain quantization (the 11-bit unsigned float plus 5-bit ratio format \texttt{UFP11+5} for $J{=}2$, or \texttt{UFP8\_7+ratios} for $J\in\{3,4\}$) followed by a conditional $J\times J$ gain refit.
\end{enumerate}
\textit{Gain-quantization timing:} gains remain continuous throughout Stages~1--3 and the first block of Stage~4 for all $J\in\{2,3,4\}$ (for $J\ge 3$, Stage~4 quantizes the mid-block refit before the second block; for $J{=}2$, gains stay continuous until Stage~5).
\textit{Pre-Rank-1 baseline:} timings in \tabref{tab:acc_gqa_app} (\texttt{h6}/\texttt{h3}) omit Stage~4 and quantize gains after Stage~3 via \texttt{UFP11+5} at $\tau{=}1.3$.
At $J{=}2$ in SGLang serving, the full five-stage pipeline runs inside our fused $\mM$-whitened Triton ($d\in\{64,128\}$) and Hopper WGMMA ($d{=}128$) kernels (\secref{sec:sys_whitening}).

\paragraph{Exact Gram-column Rank-1 margin-flip refinement (\algref{alg:rank1_polish_app}).}
Simultaneous sign updates ignore pairwise coupling in $\mH_{jj}^\circ$; once most signs have settled, flipping a large subset together frequently raises $\|\ve\|_{\mM}^2$, so the accept-if-better guard rejects late damped sweeps.
Conversely, flipping a \emph{single} coordinate $s_{j,i} \mapsto -s_{j,i}$ ($\Delta s = -2 s_{j,i}$, shifting the residual to $\ve' = \ve - c_j \Delta s\, (\mB_j)_{:,i}$) gives the exact objective change
\begin{equation}
\begin{aligned}
\|\ve'\|_{\mM}^2 - \|\ve\|_{\mM}^2
&= -2 c_j \Delta s\, (\mB_j^\top \mM \ve)_i + c_j^2 (\Delta s)^2 (\mH_{jj})_{ii} \\
&= 4 c_j s_{j,i}\!\left[(\mB_j^\top \mM \ve)_i + c_j (\mH_{jj})_{ii} s_{j,i}\right]
= 4 c_j\, s_{j,i} (\vh_j)_i.
\end{aligned}
\label{eq:rank1_delta_app}
\end{equation}
Consequently, for $c_j>0$, choosing the coordinate of minimal \newterm{margin} $i^\star = \argmin_{i\in\{1,\ldots,d\}} s_{j,i}(\vh_j)_i$ and flipping iff $m_{j,i^\star} := s_{j,i^\star}(\vh_j)_{i^\star} < 0$ is \emph{strictly monotone} on every executed flip ($\|\ve'\|_{\mM}^2 < \|\ve\|_{\mM}^2$; non-increasing overall) and requires no candidate rollbacks.
After the single-coordinate flip $\Delta s = \mathbb{I}\{m_{j,i^\star}<0\}\cdot (-2 s_{j,i^\star})$, substituting $\ve' = \ve - c_j \Delta s\, (\mB_j)_{:,i^\star}$ into~\eqref{eq:hollow_field_app} updates every pattern's local field with \emph{zero GEMMs}:
\begin{equation}
\vh_j \gets \vh_j - (c_j \Delta s)\, (\mH_{jj}^\circ)_{:, i^\star},
\qquad
\vh_k \gets \vh_k - (c_j \Delta s)\, (\mH_{kj})_{:, i^\star} \quad (k \ne j),
\label{eq:rank1_field_update_app}
\end{equation}
because on pattern $j$ the rank-1 update $-c_j\Delta s\, (\mH_{jj})_{:,i^\star}$ to $\mB_j^\top\mM\ve$ cancels identically at coordinate $i^\star$ with the self-term update $+c_j (\mH_{jj})_{i^\star i^\star} \Delta s$, leaving the hollow column $(\mH_{jj}^\circ)_{:,i^\star}$.

The Gram blocks $\{\mH_{jj}^\circ, \mH_{jk}\}$ ($[H_{\mathrm{kv}},d,d]$ per layer) are precomputed once at model load time from $\mA$ and $\mM$; nothing changes in the stored $2.125$--$4.125$-\bpe\ formats or the SGLang decode kernels.
Using branchless masking $\Delta s = \mathbb{I}\{m_{j,i^\star}<0\}\cdot(-2 s_{j,i^\star})$ keeps all tensor shapes and control flow static for bit-exact CUDA-graph execution.

In \algref{alg:rank1_polish_app} ($B{=}2, K{=}8$), Stage~4 separates its two outer flip blocks with a continuous $J\times J$ $\mM$-weighted least-squares gain refit:
we use the closed-form $2\times 2$ inverse for $J{=}2$ and a pure-tensor Cholesky solver for $J\ge 3$ (avoiding cuSOLVER stream synchronization during CUDA-graph capture).
For $J\ge 3$, mid-block gains are quantized; for all $J\ge 2$, the local fields are refreshed before the second block.
Finally, Stage~5 quantizes all gains to at most 16 bits and runs one conditional $J\times J$ least-squares refit, keeping the quantized candidate only if it strictly lowers $\|\ve\|_{\mM}^2$ (a Hollow-free ablation skips Stage~3 and uses $B{=}2, K{=}12$).

Below, \algref{alg:calibration_app} and \algref{alg:encoder_app} collect the earlier calibration loop and base sequential encoder (with \algref{alg:encoder_app} written in transform coordinates $\vy,\mG,\mP_j$), while \algref{alg:rank1_polish_app} summarizes the five-stage schedule in key coordinates $(\vk,\mM,\mB_j)$.

\begin{algorithm}[H]
\caption{Strict sequence-disjoint error-aware calibration and per-head selection}
\label{alg:calibration_app}
\begin{algorithmic}[1]
\REQUIRE sequence-disjoint fit split $\gD_{\mathrm{fit}}$ and selection split $\gD_{\mathrm{sel}}$, fixed $\{\mP_j\}_{j=1}^J$, rounds $T$
\STATE Estimate $\vmu,\mC,\mM$ on $\gD_{\mathrm{fit}}$; set $\mA_0\gets\operatorname{ClosedForm}(\mC,\mM,\mI)$ and $\gC\gets\{\mI,\mA_0\}$
\FOR{$m=0,\ldots,T-1$}
  \STATE Encode $\gD_{\mathrm{fit}}$ with \algref{alg:rank1_polish_app} under $\mA_m$ (Stages~1--4 with continuous gains first to freeze ratio ladder $\valpha_m$ on $\gD_{\mathrm{fit}}$, then Stage~5 packed gains)
  \STATE $\vy\gets\mA_m^{-1}\vk$;\; $\veta\gets(\vy-\codec(\vy))/(\|\vy\|_2/\sqrt{d})$; $\mN_m\gets\E_{\gD_{\mathrm{fit}}}[\veta\veta^\top]$
  \STATE $\mA_{m+1}\gets\operatorname{ClosedForm}(\mC,\mM,\mN_m)$; $\gC\gets\gC\cup\{\mA_{m+1}\}$
\ENDFOR
\STATE Freeze $\valpha_{\mA}$ on $\gD_{\mathrm{fit}}$ for any remaining $\mA\in\gC$ (e.g., $\mI,\mA_T$); select $\mA_h^{\mathrm{final}}=\argmin_{\mA\in\gC}\sum_{\vk\in\gD_{\mathrm{sel}}}\|\vk-\mA\codec(\mA^{-1}\vk)\|_{\mM}^2/\sum_{\vk\in\gD_{\mathrm{sel}}}\|\vk\|_{\mM}^2$ per KV head $h$
\RETURN $\{\mA_h^{\mathrm{final}}, \valpha_h^{\mathrm{final}}\}$
\end{algorithmic}
\end{algorithm}

\begin{algorithm}[htbp]
\caption{Exact sequential Hollow-Q binary-frame encoder (base schedule)}
\label{alg:encoder_app}
\begin{algorithmic}[1]
\REQUIRE $\vy$, pullback metric $\mG=\mA^\top\mM\mA$, fixed transforms $\{\mP_j\}_{j=1}^J$, sweeps $S$
\STATE $\vr\gets\vy$
\FOR{$j=1,\ldots,J$}
  \STATE $\vs_j\gets\sign(\mP_j^\top\vr)$; $c_j\gets\|\mP_j^\top\vr\|_1/d$; $\vr\gets\vr-c_j\mP_j\vs_j$
\ENDFOR
\FOR{$s=1,\ldots,S$}
  \FOR{$j=1,\ldots,J$}
    \STATE $\vr_j\gets\vy-\sum_{\ell\ne j}c_\ell\mP_\ell\vs_\ell$; $\vg_j\gets\mP_j^\top\mG\vr_j$; $\mH_j\gets\mP_j^\top\mG\mP_j$; $\mH_j^\circ\gets\mH_j-\operatorname{diagmat}(\mH_j)$
    \FOR{$i=1,\ldots,d$}
      \STATE $(\vs_j)_i\gets\sign\big((\vg_j)_i-c_j(\mH_j^\circ\vs_j)_i\big)$
    \ENDFOR
    \STATE $c_j\gets(\vs_j^\top\vg_j)/(\vs_j^\top\mH_j\vs_j)$; if $c_j<0$, flip $(c_j,\vs_j)\gets(-c_j,-\vs_j)$
  \ENDFOR
\ENDFOR
\RETURN $\{\vs_j,c_j\}_{j=1}^J$
\end{algorithmic}
\end{algorithm}

\begin{algorithm}[htbp]
\caption{General-$J$ binary key quantizer construction with zero-GEMM Gram-column Rank-1 margin flips}
\label{alg:rank1_polish_app}
\begin{algorithmic}[1]
\REQUIRE centered key $\vk\in\R^d$, query metric $\mM\succ 0$, RMS-normalized patterns $\{\mB_j\}_{j=1}^J$ and duals $\{\mW_j\}_{j=1}^J$ ($\mW_j\mB_j=\mI_d$), precomputed Gram blocks $\mH_{jk}=\mB_j^\top\mM\mB_k$ with hollow diagonals $\mH_{jj}^\circ=\mH_{jj}-\operatorname{diagmat}(\mH_{jj})$ and diagonal vectors $\vect{d}_j$ of $\mH_{jj}$, calibrated ratio ladder $\valpha$, schedule $(S_{\mathrm{L2}}{=}6, \mathcal{T}{=}(2.8,1.9,1.3), n_{\mathrm{sw}}{=}3, B{=}2, K{=}8)$
\STATE \textbf{Stage 1 (Dual greedy initialization):} $\vr\gets\vk$
\FOR{$j=1,\ldots,J$}
  \STATE $\vu\gets\mW_j\vr$;\; $\vs_j\gets\sign(\vu)$;\; $\vw\gets\mW_j(\mB_j\vs_j)$;\; $c^{\mathrm{raw}}\gets(\vu^\top\vw)/\|\vw\|_2^2$ (equals $\|\vu\|_1/d$ under exact $\mW_j\mB_j=\mI_d$)
  \STATE \textbf{if} $c^{\mathrm{raw}}<0$ \textbf{then} $\vs_j\gets-\vs_j$ \textbf{end if};\; $c_j\gets\max(|c^{\mathrm{raw}}|,10^{-8})$;\; $\vr\gets\vr-c_j\mB_j\vs_j$
\ENDFOR
\STATE $\ve\gets\vk-\sum_{j=1}^J c_j\mB_j\vs_j$
\STATE \textbf{Stage 2 (Dual-$L_2$ sweeps):}
\FOR{$s=1,\ldots,S_{\mathrm{L2}}$}
  \FOR{$j=1,\ldots,J$}
    \STATE $\vr_j\gets\ve+c_j\mB_j\vs_j$;\; update $(\vs_j,c_j)$ via the dual step (lines 3--4) on $\vr_j$;\; $\ve\gets\vr_j-c_j\mB_j\vs_j$
  \ENDFOR
\ENDFOR
\STATE \textbf{Stage 3 (Damped parallel Hollow-Q sweeps with $\mM$-loss guard):}
\FOR{$\tau\in\mathcal{T}$ and $s=1,\ldots,n_{\mathrm{sw}}$}
  \FOR{$j=1,\ldots,J$}
    \STATE $\ve_{-j}\gets\ve+c_j\mB_j\vs_j$;\; $\vh_j^{\mathrm{damp}}\gets\mB_j^\top\mM\ve + \tau c_j\vect{d}_j\mathbin{\odot}\vs_j$;\; $\vs^{\mathrm{cand}}\gets\sign(\vh_j^{\mathrm{damp}})$
    \STATE $c^{\mathrm{raw}}\gets\frac{\ve_{-j}^\top\mM(\mB_j\vs^{\mathrm{cand}})}{\|\mB_j\vs^{\mathrm{cand}}\|_{\mM}^2}$; if $c^{\mathrm{raw}}<0$, flip $(\vs^{\mathrm{cand}},c^{\mathrm{raw}})\gets(-\vs^{\mathrm{cand}},-c^{\mathrm{raw}})$; $c^{\mathrm{cand}}\gets\max(c^{\mathrm{raw}},10^{-8})$
    \STATE $\ve^{\mathrm{cand}}\gets\ve_{-j}-c^{\mathrm{cand}}\mB_j\vs^{\mathrm{cand}}$;\; \textbf{if} $\|\ve^{\mathrm{cand}}\|_{\mM}^2 < \|\ve\|_{\mM}^2$ \textbf{then} $(\vs_j,c_j,\ve)\gets(\vs^{\mathrm{cand}},c^{\mathrm{cand}},\ve^{\mathrm{cand}})$ \textbf{end if}
  \ENDFOR
\ENDFOR
\STATE \textbf{Stage 4 (Zero-GEMM Gram-column Rank-1 margin-flip refinement):}
\STATE $\vh_j\gets\mB_j^\top\mM\ve + c_j\vect{d}_j\mathbin{\odot}\vs_j$ \quad ($j=1,\ldots,J$)
\FOR{$b=1,\ldots,B$}
  \FOR{$t=1,\ldots,K$ and $j=1,\ldots,J$}
    \STATE $i^\star\gets\argmin_{i\in\{1,\ldots,d\}} s_{j,i}(\vh_j)_i$;\; $m^\star\gets s_{j,i^\star}(\vh_j)_{i^\star}$
    \STATE $\Delta s \gets \mathbb{I}\{m^\star<0\}\cdot(-2\,s_{j,i^\star})$;\; $s_{j,i^\star}\gets s_{j,i^\star}+\Delta s$;\; $\delta\gets c_j\,\Delta s$
    \STATE $\vh_j\gets \vh_j - \delta\,(\mH_{jj}^\circ)_{:,i^\star}$;\; $\vh_k\gets \vh_k - \delta\,(\mH_{kj})_{:,i^\star}$ for all $k\ne j$ \quad (zero GEMMs)
  \ENDFOR
  \IF{$b < B$}
    \STATE Form $\Gamma_{ab}\gets(\mB_a\vs_a)^\top\mM(\mB_b\vs_b)+\epsilon\delta_{ab}$ and $\beta_a\gets\vk^\top\mM(\mB_a\vs_a)$ ($a,b\in\{1,\ldots,J\}$; $\delta_{ab}$: Kronecker delta)
    \STATE Solve $\bm{\Gamma}\vc=\bm{\beta}$ ($2\times 2$ closed form if $J{=}2$; Cholesky if $J\ge 3$), clamping any $c_j < 10^{-8}$ directly to $10^{-8}$ without sign flips (quantize $\vc\gets\operatorname{Quant}_{\valpha}(\vc)$ if $J\ge 3$)
    \STATE Refresh $\ve\gets\vk-\sum_{j=1}^J c_j\mB_j\vs_j$;\; $\vh_j\gets\mB_j^\top\mM\ve + c_j\vect{d}_j\mathbin{\odot}\vs_j$ \quad ($j=1,\ldots,J$)
  \ENDIF
\ENDFOR
\STATE \textbf{Stage 5 (16-bit ratio-ladder gain quantization and conditional $J\times J$ gain refinement):}
\STATE $\widehat{\vc}\gets\operatorname{Quant}_{\valpha}(\vc)$ (\texttt{UFP11+5} for $J{=}2$; \texttt{UFP8\_7+ratios} for $J\in\{3,4\}$)
\STATE Form $\bm{\Gamma},\bm{\beta}$ as above, solve $\bm{\Gamma}\vc^{\mathrm{ls}}=\bm{\beta}$ (clamping any $c_j^{\mathrm{ls}} < 10^{-8}$ directly to $10^{-8}$ without sign flips), and set $\widehat{\vc}^{\mathrm{cand}}\gets\operatorname{Quant}_{\valpha}(\vc^{\mathrm{ls}})$
\STATE Commit $\widehat{\vc}\gets\widehat{\vc}^{\mathrm{cand}}$ iff $\|\vk-\sum_{j=1}^J\widehat{c}_j^{\mathrm{cand}}\mB_j\vs_j\|_{\mM}^2 < \|\vk-\sum_{j=1}^J\widehat{c}_j\mB_j\vs_j\|_{\mM}^2$
\RETURN $\{\vs_j,\widehat{c}_j\}_{j=1}^J$ \quad ($Jd$ sign bits and $\le 16$ packed gain bits)
\end{algorithmic}
\end{algorithm}

\emph{Numerical guards in \algref{alg:rank1_polish_app}:} In Stage~1, the ratio $(\vu^\top\vw)/\|\vw\|_2^2$ and sign guard protect finite-precision duals in eager PyTorch, whereas the fused kernel (\secref{sec:sys_whitening}) skips $\vw$ and uses $\|\vu\|_1/d$ directly. In Stages~4--5, the Gram system uses $\epsilon{=}0$ (flooring $\Gamma_{aa}$ and $\det\bm{\Gamma}$ at $10^{-12}$) for $J{=}2$, and $\epsilon{=}10^{-10}$ (flooring Cholesky diagonal radicands at $10^{-12}$) for $J{\ge}3$.

\subsection{Scale Equivariance, 16-Bit Ratio-Ladder Packing, and Amortized Rate}
\label{app:scale_equiv}
\label{app:rate_accounting}

\emph{Intuition.} Rescaling keys, the query metric, or the transform $\mA$ cannot alter the ideal continuous-gain encoder's sign choices, keeping $\mN(\mA)$, $\mN^{\mathrm{pop}}(\mA)$, and $L_M(\mA)$ strictly scale-invariant.

\begin{proposition}[Scale equivariance and gauge invariance of the ideal continuous-gain quantizer]
\label{prop:scale_equiv_app}
Let $\codec_{\mG}$ denote the ideal continuous-gain encoder combining greedy initialization~\eqref{eq:greedy_v2} with any sequence of dual-$L_2$ sweeps, sequential or damped parallel Hollow-Q sweeps, Rank-1 margin flips, and $J\times J$ $\mG$-least-squares gain refits (\algref{alg:encoder_app} and Stages~1--4 of \algref{alg:rank1_polish_app} without the $10^{-8}$ clamp, $\epsilon$-ridge/$10^{-12}$ floors on unnormalized $\mG$, or 16-bit rounding, with scale-invariant tie-breaking).
Then for all $a,\beta,\alpha>0$:
\begin{enumerate}[leftmargin=1.4em,itemsep=1pt,topsep=2pt]
\item $\codec_{\beta\mG}(a\vy)=a\,\codec_{\mG}(\vy)$ (input degree-$1$ homogeneity and metric scale invariance);
\item for any gauge scalar $\alpha>0$ (distinct from the ratio ladder $\valpha$ below), $\widehat{\vk}(\alpha\mA)=\widehat{\vk}(\mA)$ and the normalized residual $\veta_{\alpha\mA}(\vk)=\veta_{\mA}(\vk)$ pointwise for every $\vk\in\R^d$, hence the unweighted covariance $\mN(\alpha\mA)=\mN(\mA)$, the energy-weighted covariance $\mN^{\mathrm{pop}}(\alpha\mA)=\mN^{\mathrm{pop}}(\mA)$ (\appref{app:ext_remarks}), and the query-weighted loss $L_M(\alpha\mA)=L_M(\mA)$.
\end{enumerate}
\end{proposition}
\begin{proof}
For~(1), induct over encoder steps: if $(\vr,\ve,\vc)$ scale by $a>0$ while $\vs$ is fixed and $\mG\mapsto\beta\mG$, then all dual projections $\mP_j^\top\vr$ scale by $a$, all local fields $\vh_j$ and margins $s_{j,i}(\vh_j)_i$ scale by $a\beta>0$, all optimal 1D/$J\times J$ gains scale by $a$, and all $\mG$-loss comparisons scale by $a^2\beta>0$; thus every sign update and guard decision is unchanged and $\codec_{\beta\mG}(a\vy)=a\,\codec_{\mG}(\vy)$.
For~(2), replacing $\mA\mapsto\alpha\mA$ maps $\vy=\mA^{-1}\vk\mapsto\alpha^{-1}\vy$ and $\mG(\mA)=\mA^\top\mM\mA\mapsto\alpha^2\mG(\mA)$.
By~(1), $\codec_{\mG(\alpha\mA)}(\alpha^{-1}\vy)=\alpha^{-1}\codec_{\mG(\mA)}(\vy)$, so $\widehat{\vk}(\alpha\mA)=\widehat{\vk}(\mA)$ and $\vr_{\alpha\mA}(\vk)=\alpha^{-1}\vr_{\mA}(\vk)$.
Hence $\veta_{\alpha\mA}(\vk)=\frac{\alpha^{-1}\vr_{\mA}(\vk)}{\sqrt{\|\alpha^{-1}\vy\|_2^2/d}}=\veta_{\mA}(\vk)$ pointwise for $\vk\ne\mathbf{0}$ (and $\mathbf{0}$ at $\vk=\mathbf{0}$), while the mean coordinate energy $s(\mA):=\E[\|\vy\|_2^2/d]$ (scalar, not signs $\vs_j$) scales as $s(\alpha\mA)=\alpha^{-2}s(\mA)$, canceling the $\alpha^{-2}$ factor in $\vr_{\alpha\mA}\vr_{\alpha\mA}^\top$ for $\mN^{\mathrm{pop}}$ and the $\alpha^2$ factor in $\mG(\alpha\mA)$ for $L_M$ (while $\veta$ invariance fixes $\mN$ directly), giving $\mN(\alpha\mA)=\mN(\mA)$, $\mN^{\mathrm{pop}}(\alpha\mA)=\mN^{\mathrm{pop}}(\mA)$, and $L_M(\alpha\mA)=L_M(\mA)$.
In the implemented packed encoder, clamping at $10^{-8}$ (and upper format limits) breaks exact input equivariance for extreme-norm keys, while floating-point gain rounding breaks it up to quantization precision for non-power-of-two $a>0$; per-pattern RMS normalization of $\mB_j$ and $\mW_j$ preserves $\mA\mapsto\alpha\mA$ invariance identically (including Stage~4's $\epsilon$-ridge, floors, clamps, and gain rounding).
\end{proof}

\paragraph{16-bit ratio-ladder gain packing ($\bpe \le J + 16/d$).}
For example, at $J{=}2$ and $d{=}128$, storing $2$ sign bits plus $16/128{=}0.125$ gain bits yields $2.125$~\bpe.
Motivated by the expected geometric decay from \propref{prop:codec_contraction} and the gain bound $|c_j|\le\|\vr_{j-1}\|_2/\sqrt{d}$ in Eq.~\eqref{eq:parseval_app}, we calibrate a static per-head ratio ladder $\alpha_j=\E[c_j/c_1]$ ($j=2,\ldots,J$, $\alpha_1=1$) and pack all $J$ positive gains into at most $B_c=16$ bits per token-head across two exact packed formats (verified deterministically with $0.0$ reconstruction discrepancy against explicit unpacked sums):
\begin{itemize}[leftmargin=1.25em,itemsep=1pt,topsep=1pt]
\item \textbf{Default $J=2$ (\texttt{UFP11+5}, $16$ bits):} $\widehat{c}_1=\mathrm{UFP11}(c_1)$ is an unsigned 11-bit float ($5$ exponent and $6$ mantissa bits) formed by clamping $c_1$ to $[10^{-8}, 65504]$, casting to FP16, and rounding off the lowest $4$ mantissa bits.
It is paired with a $5$-bit uniform quantization index ($32$ levels) of $c_2/(\widehat{c}_1\alpha_2)$ clipped to $[0.35, 1.75]$, computed after Rank-1 refinement and updated by the conditional $2\times 2$ least-squares step ($11+5=16$ bits; $2.125$~\bpe\ at $d=128$).
\item \textbf{Default $J=3,4$ and legacy FP8 $J=2$ (\texttt{UFP8\_7+ratios}):} $\widehat{c}_1$ uses positive 7-bit \texttt{float8\_e4m3fn} (sign bit $0$), and higher-order ratios $c_j/(\widehat{c}_1\alpha_j)$ are clipped to $[0.25, 1.85]$.
These ratios are uniformly quantized between Rank-1 blocks (for $J\ge 3$) and in Stage~5 using $(8,)$ bits for legacy $J=2$ ($15$ bits total), $(4,4)$ bits for $J=3$ ($15\le 16$ bits), and $(4,3,2)$ bits for $J=4$ ($16$ bits), yielding $3.117$ ($\le 3.125$) and $4.125$~\bpe\ at $d=128$.
\end{itemize}

\paragraph{Window-amortized rate.}
With a bounded BF16 sink window $W_{\mathrm{sink}}$, minimum recent window $W_{\mathrm{recent}}$, and periodic flush stride $F$, keys between the sink and recent window are flushed in batches of $F$. At sequence length $L>W_{\mathrm{sink}}+W_{\mathrm{recent}}$, the retained BF16 token count follows $W(L) = L - \max\big(0,\, F\lfloor(L - W_{\mathrm{recent}})/F\rfloor - W_{\mathrm{sink}}\big)$, so the token-dependent key rate is
\begin{equation}
R_{\mathrm{window}}(L) = \frac{(L-W(L))(J + B_c/d) + 16\,W(L)}{L}.
\label{eq:window_rate_app}
\end{equation}
Equation~\eqref{eq:window_rate_app} excludes fixed per-head tables $\vmu,\mA,\valpha,\{\veps_j\}$ and the ($J{=}2$, $d{=}128$, BF16) $416$~KiB/head encoder matrices $\mB_j$, $\mW_j$, $\mR$, $\mE_j$, $\mE_j^\top$, $\mH_{jk}$.
For $W_{\mathrm{sink}}=16$, $W_{\mathrm{recent}}=128$, $F=128$, and $J=2$ ($2.125$ payload \bpe), a flush-aligned prefix of length $L=2048$ retains $W(2048)=144$ BF16 tokens ($R_{\mathrm{window}}\approx 3.10$~\bpe).
Immediately before a flush, $W(L)$ peaks at $W_{\mathrm{sink}}+W_{\mathrm{recent}}+F-1=271$; by $L=16{,}384$, this yields $R_{\mathrm{window}}\le 2.36$~\bpe\ ($2.25$~\bpe\ when flush-aligned).
For the packed SGLang window ($W_{\mathrm{sink}}=64$, $W_{\mathrm{recent}}=256$, $F=8$), flush-aligned $W(L)=320$ adds $+2.17$, $+0.54$, and $+0.135$~\bpe\ at $L=2\mathrm{K}$, $8\mathrm{K}$, and $32\mathrm{K}$ ($R_{\mathrm{window}}\approx 4.29$, $2.67$, and $2.26$~\bpe).

\subsection{Direct Compressed-Domain Scoring Arithmetic}
\label{app:direct_complexity}
For dense $\mA$ and $O(d\log d)$ DCT patterns $\mP_j$, explicitly reconstructing $N_{\mathrm{ctx}}$ keys before attention costs $O(N_{\mathrm{ctx}}(d^2+Jd\log d))$ ops.
Instead, transforming the query once into $\tilde{\vq}_j=\mP_j^\top\mA^\top\vq$ reduces scoring to $O(d^2+Jd\log d + N_{\mathrm{ctx}}Jd)$ ops plus the exact mean inner product $\vq^\top\mR_t\vmu$ ($\mR_t$: position-$t$ RoPE rotation, distinct from whitening $\mR$). Our fused SGLang kernel uses dense precomputed $\mB_j$ ($O(Jd^2)$ query transform per decode step), and evaluating $\vq^\top\mR_t\vmu$ across cached positions adds $O(N_{\mathrm{ctx}}d)$ per-token work alongside $O(N_{\mathrm{ctx}}Jd)$ sign scoring.

\section{Fast-Frame Extension and Theoretical Remarks}
\label{app:extensions}

This appendix derives optional 1-step $\mM_\lambda$-orthogonal fast frames for prefill-bound regimes (\appref{sec:sys_morth}) and notes the energy-weighted residual covariance plus two untested extensions left for future work (\appref{app:ext_remarks}).

\subsection{Calibration-Time Fast Frames: \texorpdfstring{$\mM_\lambda$}{M-lambda}-Orthogonal Kashin Frames}
\label{sec:sys_morth}

If encoding latency outweighs the last fraction of distortion, one can replace iterative refinement with a single-pass closed-form encoder by making the patterns orthogonal directly in the regularized query metric $\mM_\lambda$.
Each block update in Hollow-Q block coordinate descent is iterative only because $\mH_{jj} = \mB_j^\top\mM\mB_j$ has non-zero off-diagonal couplings.
To remove those couplings at calibration time, we build $\mM_\lambda$-orthogonal Kashin frames:
\begin{equation}
\mB_j := \mM_\lambda^{-1/2}\mQ_j,
\quad
\mM_\lambda := \mM + \lambda\mI_d \succ 0,
\quad
\mQ_j \in O(d),
\label{eq:morth_def}
\end{equation}
where $\lambda > 0$ regularizes near-null query directions, since empirical $\mM$ has low intrinsic dimension~\citep{tropp2015}.
By construction, orthogonality holds in the regularized metric ($\mB_j^\top\mM_\lambda\mB_j = \mI_d$, so $\mB_j^\top\mM\mB_j = \mI_d - \lambda\mB_j^\top\mB_j$).
Minimizing in the regularized upper-bound norm $\|\cdot\|_{\mM_\lambda}^2$ instead of $\|\cdot\|_{\mM}^2$ therefore eliminates all within-block off-diagonal couplings.
This places Eq.~\eqref{eq:morth_def} in the $\lambda$-regularized $\mM$-orthogonal tier (\thmref{thm:hierarchy_app}) while keeping the packed decoder unchanged, trading higher distortion for faster one-pass encoding.
\begin{proposition}[Single-step closed-form block optimum and one-pass contraction]
\label{prop:morth}
Let $\lambda\ge 0$ be any constant such that $\mM_\lambda:=\mM+\lambda\mI_d\succ 0$, and let $\mB_j=\mM_\lambda^{-1/2}\mQ_j$ with $\mQ_j\in O(d)$ (equivalently $\mB_j^\top\mM_\lambda\mB_j=\mI_d$).
Given residual $\vr_{-j}:=\vk-\sum_{\ell\ne j}c_\ell\mB_\ell\vs_\ell$, set $\tilde{\vr}_j:=\mM_\lambda^{1/2}\vr_{-j}$ and $\vu_j:=\mQ_j^\top\tilde{\vr}_j=\mB_j^\top\mM_\lambda\vr_{-j}$.
Minimizing $\|\vr_{-j}-c_j\mB_j\vs_j\|_{\mM_\lambda}^2$ over $(\vs_j,c_j)\in\{\pm 1\}^d\times\R_{\ge 0}$ admits the exact global minimizer in one non-increasing block update:
\begin{equation}
\vs_j^\star = \sign(\vu_j),
\qquad
c_j^\star = \frac{\|\vu_j\|_1}{d},
\qquad
\|\vr_{-j}-c_j^\star\mB_j\vs_j^\star\|_{\mM_\lambda}^2 = \|\vr_{-j}\|_{\mM_\lambda}^2 - \frac{\|\vu_j\|_1^2}{d}.
\end{equation}
In particular, let $\mQ_j=\mU^\top\diag(\veps_j)\mU$ for a $d{\times}d$ orthogonal matrix $\mU$ with row spread $\beta(\mU)$ (\propref{prop:codec_contraction}) and independent Rademacher masks $\veps_1,\ldots,\veps_J$.
Writing $\widehat{\vk}_J$ for the $J$-block reconstruction after one greedy pass (and any subsequent block sweeps), we have
\begin{equation*}
\E_{\veps}\|\vk-\widehat{\vk}_J\|_{\mM}^2 \le \E_{\veps}\|\vk-\widehat{\vk}_J\|_{\mM_\lambda}^2 \le \rho^J\|\vk\|_{\mM_\lambda}^2, \qquad \rho = 1-\frac{\beta(\mU)^2}{2}.
\end{equation*}
For specific bases, this gives $\rho<1-4/\pi^2\approx 0.595$ for power-of-two DCT-II, $\rho\le 3/4$ for general DCT-II, and $\rho\le 1/2$ for Walsh--Hadamard at $d=2^m$.
\end{proposition}
Proposition~\ref{prop:morth} (proved in \appref{app:sys_proofs}) removes coordinate descent and damped temperature ($\tau$) annealing altogether, requiring only a single block pass of $O(J)$ projections per key.
This cuts \texttt{DeepSeek-V2-Lite} 27-layer encoder latency from $473.35$~ms to $182.56$~ms (\tabref{tab:deepseek_v2_lite_app}), but lowers accuracy: $\mM$-NMSE rises from $0.0235$ to $0.0689$ and WikiText-2 2K/8K PPL from $8.6559/7.7394$ to $9.4680/8.5197$.
Similarly, on \texttt{Qwen3-8B} (NOVA INT2 values), 32K PPL rises from $8.1189$ to $8.5441$ and 32K NIAH-8 drops from $98.38\%$ to $75.03\%$ (\tabref{tab:qwen3_controlled}, \tabref{tab:calib_morth_app}).

\subsection{Energy-Weighted Covariance and Future Extensions}
\label{app:ext_remarks}

This section separates an evaluated calibration diagnostic ($\mN^{\mathrm{pop}}$) from one implemented gain refit and untested algorithmic extensions left for future work.

\paragraph{Evaluated diagnostic: exact energy-weighted covariance ($\mN^{\mathrm{pop}}$).}
Recall from \appref{app:descent_proof} the per-key coordinate energy $a_{\mA}(\vk):=\|\vy\|_2^2/d$, residual $\vr_{\mA}:=\vy-\codec(\vy)$, normalized residual $\veta_{\mA}:=\vr_{\mA}/\sqrt{a_{\mA}}$, mean energy $s(\mA):=\E[a_{\mA}]$, and pullback metric $\mG(\mA):=\mA^\top\mM\mA$.
Unweighted averaging $\mN(\mA)=\E[\veta_{\mA}\veta_{\mA}^\top]$ introduces the scale--shape covariance residual $\tau(\mA)=\Cov(a_{\mA},\veta_{\mA}^\top\mG(\mA)\veta_{\mA})$ (distinct from the $\tau$-annealing parameter).
Defining the energy-weighted residual covariance $\mN^{\mathrm{pop}}(\mA):=\E[\vr_{\mA}\vr_{\mA}^\top]/s(\mA)=\E\!\left[\frac{a_{\mA}(\vk)}{\E[a_{\mA}]}\veta_{\mA}\veta_{\mA}^\top\right]$ makes the query-weighted loss $L_M(\mA)=s(\mA)\tr(\mG(\mA)\mN^{\mathrm{pop}}(\mA))$ exact ($\tau^{\mathrm{pop}}\equiv 0$).
It also preserves scale invariance $\mN^{\mathrm{pop}}(\alpha\mA)=\mN^{\mathrm{pop}}(\mA)$ (\propref{prop:scale_equiv_app}) and eliminates $|\tau_{m+1}-\tau_m|$ from Theorem~\ref{thm:descent_app} (\corref{cor:descent_pop_app}).
Empirically in \tabref{tab:w2_w3_app}, the unweighted token-averaged estimate $\mN^{\mathrm{tok}}$ (empirical $\mN(\mA)$) has $<0.4\%$ relative scale--shape discrepancy (max $0.382\%$, vs.\ $0.000\%$ for $\mN^{\mathrm{pop}}$), and both estimators produce nearly identical trajectories.

\paragraph{Implementation note and untested extensions.}
Among the items below, the continuous $J\times J$ Gram gain refit is implemented in \algref{alg:rank1_polish_app}; the fast-DCT gauge, correlated orthogonal masks, and bitwise query quantization are untested:
\begin{itemize}[leftmargin=1.25em,itemsep=2pt,topsep=2pt]
\item \textbf{Joint $J\times J$ Gram refit (implemented):} For fixed signs $\mZ(\vs)=[\mP_1\vs_1,\ldots,\mP_J\vs_J]$ (of full column rank), solving the global $\mG$-optimal gain system $\vc^\star=(\mZ^\top\mG\mZ)^{-1}\mZ^\top\mG\vy$ takes $O(J^3)$ scalar ops per token once $\mZ^\top\mG\mZ$ and $\mZ^\top\mG\vy$ are formed, and the equivalent key-coordinate system (with ridge $\epsilon{=}10^{-10}$ for $J{\ge}3$ and $10^{-8}$ clamping, no sign flips) is used for $J\in\{2,3,4\}$ refinement in \algref{alg:rank1_polish_app}.
\item \textbf{$\mA_0$ fast-DCT gauge (untested):} Recall the unit-scale isotropic initializer $\mA_0=\mM^{-1/2}\mU\diag(\gamma_i^{1/4})\mU_{\mathrm{r}}^\top$ (\thmref{thm:hierarchy_app}, where $\gamma_i$ are the eigenvalues of $\mM^{1/2}\mC\mM^{1/2}$; \appref{app:calib_alg} instead picks the canonical SPD square root).
Setting its free right factor to $\mU_{\mathrm{r}}=\mD^\top$ (inverse DCT-II, Eq.~\eqref{eq:dct_v2}) gives $\mG(\mA_0)=\mD^\top\diag(\sqrt{\gamma_i})\mD$.
Because $\mD\mD^\top=\mI$ and $\diag(\veps_j)^2=\mI$, the mask $\veps_j$ cancels inside $\mH_j=\mP_j^\top\mG(\mA_0)\mP_j$, leaving $\mH_j=\mD^\top\diag(\sqrt{\gamma_i})\mD$ (up to the global scale factor when $\|\mA_0\|_F=\sqrt{d}$).
Such a pattern-independent $\mH_j$ would replace $O(d^2)$ GEMMs with $O(d\log d)$ fast DCTs.
\item \textbf{Orthogonal masks (untested):} For $d=2^k$ and $J\le d$, setting $\veps_j=\veps_0\odot\vu^{\mathrm{H}}_{r_j}$ with a shared seed $\veps_0\sim\mathrm{Unif}(\{\pm 1\}^d)$ and distinct unnormalized ($\pm 1$) Walsh--Hadamard rows $\vu^{\mathrm{H}}_{r_j}$ preserves marginal $\mathrm{Unif}(\{\pm 1\}^d)$ single-pattern contraction while enforcing $\tr(\mP_j^\top\mP_\ell)=0$ for $j\ne\ell$. Unlike the independent Rademacher masks assumed in \propref{prop:codec_contraction} and \propref{prop:morth}, these masks are correlated and remain untested.
\item \textbf{Bitwise XNOR+POPCNT query scoring (untested):} Decomposing each transformed query $\tilde{\vq}_j=\mP_j^\top\mA^\top\vq$ into $L_q$ coordinate-basis binary sign planes turns cached dot products into $L_q$ \texttt{XNOR+POPCNT} operations with scalar gain accumulation at zero KV-cache memory overhead, giving deterministic squared-error decay $\le(1-1/d)^{L_q}$ per query atom. Replacing coordinate planes with $L_q$ independent randomized-DCT planes improves expected decay to $\rho^{L_q}$ (\propref{prop:codec_contraction}), but would require transforming the cached signs $\vs_{t,j}$.
\end{itemize}

\section{Extended Experimental Results and Reproducibility}
\label{app:extended_exp}

This appendix is organized into five parts: \texttt{Qwen3-8B} per-task RULER, paired bootstrap intervals, and rate--distortion plots (\appref{app:qwen3_extended}); calibration dynamics, head selection, and encoder ablations (\appref{app:ablation_details}); kernel microbenchmarks and H200 SGLang serving (\appref{app:serving_details}); cross-architecture validation on \texttt{GPT-OSS-20B}, \texttt{Qwen3-32B}, \texttt{Llama-8B}, and \texttt{DeepSeek-V2-Lite} (\appref{app:cross_arch_details}); and formal metric definitions, baseline protocols, and reproducibility details (\appref{app:repro_metrics}).
Across the tables below, \texttt{NOVA-V} denotes NOVA INT2 values, \texttt{OSCAR-V} denotes WUSH-KV's per-head $T_V$ clipped asymmetric INT2 values (\texttt{clip} $0.92$, labeled Clipped INT2 ($T_V$) in \tabref{tab:qwen3_controlled} and distinct from OSCAR's per-layer $R_v$), \texttt{QuEST-2 V} denotes 2-bit symmetric QuEST values, and \texttt{WT}/\texttt{WT-2} abbreviate WikiText-2.

\subsection{Qwen3-8B Per-Task RULER, Bootstrap CIs, and Rate--Distortion}
\label{app:qwen3_extended}

\Tabref{tab:ruler_32k_tasks} breaks down the 32K RULER NIAH-8 results from \tabref{tab:qwen3_controlled} into all eight subtasks.
In these runs, the simulator keeps the current prefill chunk in BF16 to match SGLang.
Every transform and vector-quantization method is close to ceiling on single-needle tasks (\texttt{s1}--\texttt{s3}, at least $95\%$, compared with $86\%$ on \texttt{s3} for KIVI-2) and stays strong on multi-value (\texttt{mv}) and multi-query (\texttt{mq}) retrieval, so the separation appears on multi-key retrieval (\texttt{mk2} and \texttt{mk3}).
On \texttt{mk2}/\texttt{mk3}, non-NOVA $\sim 2$-bit baselines range from $18\%/3\%$ (WUSH-KV, QuEST-2 V) up to $81\%$ on \texttt{mk2} (clipped WUSH-KV) and $39\%$ on \texttt{mk3} (OSCAR); full per-task scores appear in \tabref{tab:ruler_32k_tasks}.
Rank-1 \method{} reaches $94\%$ and $83\%$ with QuEST-2 values ($95.84\%$ overall), $95\%$ and $94\%$ with clipped INT2 (\texttt{OSCAR-V}) values ($97.88\%$), and $97\%$ and $96\%$ with NOVA INT2 values ($98.38\%$, matching NOVA-KV's $98.22\%$ within $95\%$ confidence intervals).
\Tabref{tab:ruler_32k_bf16chunk} records an early $15$-item-per-task diagnostic slice (first $15$ rows) under the same BF16-current-chunk protocol, illustrating small-sample variance on \texttt{mk2}/\texttt{mk3} relative to the full $n{=}100$ evaluation in \tabref{tab:ruler_32k_tasks}.

\Tabref{tab:ruler_13_app} adds the five non-needle tasks at $L=32{,}768$: variable tracking (\texttt{vt}), common and frequent word extraction (\texttt{cwe}, \texttt{fwe}), and question answering (\texttt{qa\_1}, \texttt{qa\_2}).
Under all three value quantizers, \method{} stays within $95\%$ confidence intervals of NOVA-KV: $90.79\%$ versus $90.06\%$ with \texttt{NOVA-V} ($\Delta=+0.74$, CI $[-0.13,+1.60]$), $90.46\%$ with \texttt{OSCAR-V} ($\Delta=+0.40$, CI $[-0.52,+1.35]$), and $88.83\%$ versus $89.04\%$ with \texttt{QuEST-2 V} ($\Delta=-0.21$, CI $[-1.24,+0.81]$).

\begin{table}[htbp]
\centering
\caption{\textbf{Per-task 32K NIAH-8 on \texttt{Qwen3-8B}:} multi-key tasks (\texttt{mk2}, \texttt{mk3}) drive almost all separation between $\sim 2$-bit methods.
\texttt{Qwen3-8B} RULER NIAH-8 per-task accuracy ($\uparrow$, \%) at $L=32{,}768$ ($100$ rows/task, sink $16$, recent $128$, flush $128$, current prefill chunk in BF16; Rank-1 encoder keys for \method{}).
\textbf{Bold}: best $\sim 2$-bit compressed entry.}
\label{tab:ruler_32k_tasks}
\renewcommand{\arraystretch}{0.9}
\resizebox{0.92\textwidth}{!}{%
\begin{tabular}{lccccccccc}
\toprule
Method & \texttt{s1} ($\uparrow$) & \texttt{s2} ($\uparrow$) & \texttt{s3} ($\uparrow$) & \texttt{mk1} ($\uparrow$) & \texttt{mk2} ($\uparrow$) & \texttt{mk3} ($\uparrow$) & \texttt{mv} ($\uparrow$) & \texttt{mq} ($\uparrow$) & Suite Mean ($\uparrow$) \\
\midrule
BF16 (uncompressed) & 100 & 100 & 100 & 99 & 97 & 99 & 97.75 & 100.00 & 99.09 \\
FP8 (E4M3, 8-bit) & 100 & 100 & 100 & 99 & 97 & 99 & 97.75 & 99.50 & 99.03 \\
\midrule
KIVI-2 (per-ch.\ K / per-tok.\ V) & \textbf{100} & 95 & 86 & 88 & 48 & 7 & 89.50 & 91.25 & 75.59 \\
WUSH-KV (QuEST-2 V) & 99 & 95 & \textbf{100} & 68 & 18 & 3 & 71.75 & 61.75 & 64.56 \\
WUSH-KV (clipped INT2 K+V) & \textbf{100} & \textbf{100} & 99 & 95 & 81 & 37 & 96.75 & 92.50 & 87.66 \\
OSCAR-K (QuEST-2 V) & \textbf{100} & \textbf{100} & 98 & 88 & 70 & 18 & 96.25 & 93.75 & 83.00 \\
OSCAR (native INT2 V) & \textbf{100} & 99 & 99 & 91 & 73 & 39 & \textbf{99.00} & 95.75 & 86.97 \\
OptR (OSCAR+OptR INT2 K+V) & \textbf{100} & \textbf{100} & 99 & 95 & 74 & 38 & 98.25 & 96.50 & 87.59 \\
TurboQuant 2.5 (QuEST-2 V) & \textbf{100} & \textbf{100} & \textbf{100} & 96 & 62 & 27 & 96.00 & 98.25 & 84.91 \\
NOVA-KV (VQ-2 + QuEST-2 V) & \textbf{100} & \textbf{100} & \textbf{100} & 97 & 90 & 92 & 95.25 & 98.50 & 96.59 \\
\method{} (QuEST-2 V, ours) & \textbf{100} & \textbf{100} & \textbf{100} & 97 & 94 & 83 & 94.00 & 98.75 & 95.84 \\
NOVA-KV (VQ-2 + INT2 V) & \textbf{100} & \textbf{100} & \textbf{100} & 97 & 96 & \textbf{97} & 96.25 & \textbf{99.50} & 98.22 \\
\method{} (NOVA-V, ours) & \textbf{100} & \textbf{100} & \textbf{100} & 98 & \textbf{97} & 96 & 97.25 & 98.75 & \textbf{98.38} \\
\method{} (OSCAR-V, ours) & \textbf{100} & \textbf{100} & \textbf{100} & \textbf{99} & 95 & 94 & 96.25 & 98.75 & 97.88 \\
\bottomrule
\end{tabular}%
}
\end{table}

\begin{table}[htbp]
\centering
\caption{\textbf{Small-sample 15-row diagnostic slice:} \texttt{Qwen3-8B} 32K NIAH-8 on the first $15$ rows (kept alongside the full $n{=}100$ pass) under the protocol of \tabref{tab:ruler_32k_tasks} (every method scores $100$ on \texttt{s1}--\texttt{s3}).
\textbf{Bold}: best in this $15$-row slice.}
\label{tab:ruler_32k_bf16chunk}
\resizebox{0.92\textwidth}{!}{%
\begin{tabular}{lccccc}
\toprule
Method & \texttt{mk1} ($\uparrow$) & \texttt{mk2} ($\uparrow$) & \texttt{mk3} ($\uparrow$) & \texttt{mv} / \texttt{mq} ($\uparrow$) & NIAH-8 ($\uparrow$) \\
\midrule
TurboQuant 2.5 & \textbf{100} & 60.00 & 33.33 & 96.67 / 96.67 & 85.83 \\
OSCAR (native INT2 V) & \textbf{100} & 66.67 & 46.67 & \textbf{100} / 95.00 & 88.54 \\
WUSH-KV (clipped INT2 K+V) & \textbf{100} & 86.67 & 66.67 & 96.67 / 90.00 & 92.50 \\
\method{} (QuEST-2 V, ours) & 93.33 & \textbf{100} & 80.00 & 96.67 / 98.33 & 96.04 \\
\method{} (NOVA-V, ours) & \textbf{100} & 93.33 & 80.00 & 98.33 / 98.33 & 96.25 \\
NOVA-KV (VQ-2 + INT2 V) & \textbf{100} & 93.33 & \textbf{100} & 98.33 / \textbf{100} & \textbf{98.96} \\
\bottomrule
\end{tabular}%
}
\end{table}

\begin{table}[htbp]
\centering
\caption{\textbf{Full 13-task 32K RULER on \texttt{Qwen3-8B}:} \method{} leads every $\sim 2$-bit method overall and on Non-NIAH-5.
\texttt{Qwen3-8B} full 13-task RULER at $L=32{,}768$ ($n{=}100$/task, combining the NIAH-8 pass of \tabref{tab:ruler_32k_tasks} with the five non-NIAH tasks).
\textbf{Bold}: best $\sim 2$-bit entry.}
\label{tab:ruler_13_app}
\resizebox{0.94\textwidth}{!}{%
\begin{tabular}{lcccccccc}
\toprule
Method & \texttt{vt} ($\uparrow$) & \texttt{cwe} ($\uparrow$) & \texttt{fwe} ($\uparrow$) & \texttt{qa\_1} ($\uparrow$) & \texttt{qa\_2} ($\uparrow$) & Non-NIAH 5 ($\uparrow$) & NIAH-8 ($\uparrow$) & 13-Task Mean ($\uparrow$) \\
\midrule
BF16 (uncompressed) & 100.0 & 82.1 & 84.7 & 80.0 & 58.0 & 80.95 & 99.09 & 92.12 \\
FP8 (E4M3, 8-bit) & 100.0 & 82.9 & 85.3 & 78.0 & 58.0 & 80.85 & 99.03 & 92.04 \\
\midrule
KIVI-2 (2-bit, $G{=}128$) & 89.8 & 74.2 & 83.0 & 42.0 & 43.0 & 66.40 & 75.59 & 72.06 \\
WUSH-KV (2-bit, QuEST-2 V) & 52.0 & 74.0 & \textbf{88.7} & 27.0 & 34.0 & 55.13 & 64.56 & 60.94 \\
WUSH-KV (2-bit, clipped INT2 K+V) & 95.2 & 72.7 & 84.7 & 59.0 & 52.0 & 72.71 & 87.66 & 81.91 \\
OSCAR-K (QuEST-2 V) & 96.2 & 73.1 & 82.7 & 63.0 & 51.0 & 73.19 & 83.00 & 79.23 \\
OSCAR (OSCAR INT2 V) & 91.8 & 66.9 & 84.0 & 59.0 & 46.0 & 69.54 & 86.97 & 80.27 \\
OptR (2-bit, OptR INT2 K+V) & 97.4 & 80.0 & 83.0 & 67.0 & 51.0 & 75.68 & 87.59 & 83.01 \\
TurboQuant 2.5 (QuEST-2 V) & 97.6 & 73.9 & 87.0 & 61.0 & 48.0 & 73.50 & 84.91 & 80.52 \\
NOVA-KV (VQ-2 + QuEST-2 V) & 98.6 & 78.9 & 83.3 & 73.0 & 51.0 & 76.97 & 96.59 & 89.04 \\
\method{} (QuEST-2 V, ours) & 99.2 & 79.9 & 85.0 & 69.0 & 55.0 & 77.62 & 95.84 & 88.83 \\
NOVA-KV (VQ-2 + INT2 V) & 98.6 & 77.4 & 84.0 & \textbf{74.0} & 51.0 & 77.00 & 98.22 & 90.06 \\
\method{} (NOVA-V, ours) & \textbf{99.4} & 80.6 & 84.3 & 72.0 & \textbf{57.0} & \textbf{78.67} & \textbf{98.38} & \textbf{90.79} \\
\method{} (OSCAR-V, ours) & 98.8 & \textbf{81.2} & 85.0 & 72.0 & 56.0 & 78.60 & 97.88 & 90.46 \\
\bottomrule
\end{tabular}}
\end{table}

\Tabref{tab:higher_bit_app} extends \tabref{tab:qwen3_controlled} to three and four bits ($J\in\{3,4\}$).
At $J{=}4$, \method{} stays within $0.006$ perplexity points of BF16 at every context length (confidence intervals cross zero from 2K to 16K, and $J{=}4$ edges $0.0056$ below BF16 at 32K) and reaches $99.13\%$ NIAH-8 and $91.85\%$ 13-task accuracy at 32K, compared with $99.09\%$ and $92.12\%$ for BF16.
At $J{=}3$, \method{} achieves $99.00\%$ NIAH-8 and $91.91\%$ 13-task accuracy, ahead of $97.34\%$ and $90.34\%$ for 3-bit WUSH-KV (\tabref{tab:bootstrap_app}).

\begin{table}[htbp]
\centering
\caption{\textbf{Higher-bitrate \texttt{Qwen3-8B} ($J\in\{3,4\}$):} $J{=}3$ matches FP8 retrieval and $J{=}4$ matches BF16 PPL across 2K--32K.
Evaluated vs.\ WUSH-KV QuEST-3/4, BF16, and FP8 under the protocol of \tabref{tab:qwen3_controlled}.
$J{=}3$ uses $15$ gain bits ($3.117\le 3.125$~\bpe).
\textbf{Bold}: best point estimate per column within a bitrate; \underline{underline}: same-bitrate entry whose $95\%$ paired bootstrap CI against the best includes zero (\tabref{tab:bootstrap_app}).}
\label{tab:higher_bit_app}
\renewcommand{\arraystretch}{0.90}%
\resizebox{\textwidth}{!}{%
\begin{tabular}{lllcccccccccc}
\toprule
& & & \multicolumn{5}{c}{WikiText-2 Perplexity ($\downarrow$)} & \multicolumn{4}{c}{RULER NIAH-8 ($\uparrow$, \%)} & 13-Task ($\uparrow$) \\
\cmidrule(lr){4-8}\cmidrule(lr){9-12}\cmidrule(lr){13-13}
Key method & Value quantizer & K / V \bpe & 2K & 4K & 8K & 16K & 32K & 4K & 8K & 16K & 32K & 32K \\
\midrule
BF16 & BF16 & 16.0 / 16.0 & 9.7263 & 8.9993 & 8.5644 & 8.2575 & 8.0494 & 99.88 & 100.00 & 99.88 & 99.09 & 92.12 \\
FP8 (E4M3) & FP8 & 8.0 / 8.0 & 9.7313 & 9.0074 & 8.5721 & 8.2644 & 8.0593 & 100.00 & 100.00 & 99.88 & 99.03 & 92.04 \\
\midrule
WUSH-KV & QuEST-3 & 3.125 / 3.125 & 9.8359 & 9.1093 & 8.6840 & 8.3976 & 8.1915 & \underline{99.81} & \textbf{100.00} & \underline{99.28} & 97.34 & 90.34 \\
\method{} ($J{=}3$, ours) & QuEST-3 & 3.117 / 3.125 & \textbf{9.7453} & \textbf{9.0094} & \textbf{8.5725} & \textbf{8.2691} & \textbf{8.0595} & \textbf{100.00} & \textbf{100.00} & \textbf{99.78} & \textbf{99.00} & \textbf{91.91} \\
WUSH-KV & QuEST-4 & 4.125 / 4.125 & 9.7537 & 9.0251 & 8.5936 & 8.2885 & 8.0804 & \textbf{100.00} & \textbf{100.00} & \underline{99.88} & \underline{98.84} & \underline{91.61} \\
\method{} ($J{=}4$, ours) & QuEST-4 & 4.125 / 4.125 & \textbf{9.7291} & \textbf{9.0001} & \textbf{8.5649} & \textbf{8.2544} & \textbf{8.0438} & \textbf{100.00} & \textbf{100.00} & \textbf{99.91} & \textbf{99.13} & \textbf{91.85} \\
\bottomrule
\end{tabular}%
}
\end{table}

\begin{figure}[htbp]
\centering
\includegraphics[width=0.8\textwidth]{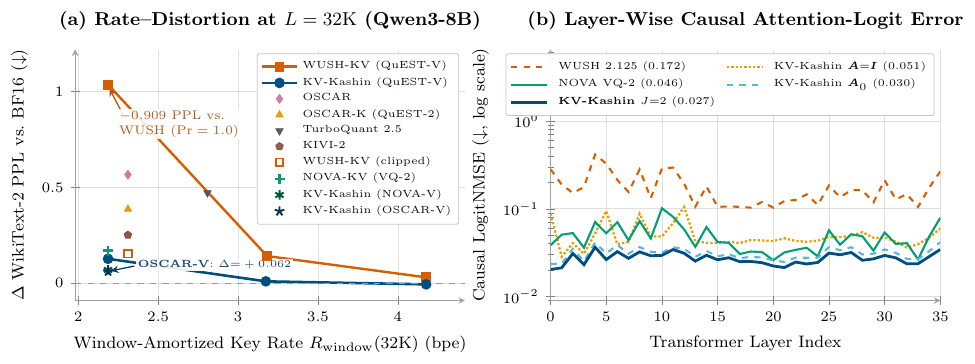}
\vspace{-1.5mm}
\caption{\textbf{(a) Rate--distortion at 32K on \texttt{Qwen3-8B}.}
We plot the perplexity gap to BF16 against the key rate averaged with the BF16 window, matching \tabref{tab:qwen3_controlled}.
\method{} uses the single-sign encoder of \secref{sec:sys_whitening}, and \texttt{NOVA-KV} is charged at its $2.125$-\bpe\ key rate.
\textbf{(b) Per-layer causal attention-logit error.}
LogitNMSE (log scale) across all 36 layers at $L{=}2048$, matching \tabref{tab:ablation_logits}.}
\label{fig:rd_logit}
\end{figure}

\Tabref{tab:bootstrap_app} reports all paired $10{,}000$-resample bootstrap comparisons on \texttt{Qwen3-8B} WikiText-2 ($145/72/36/18/9$ chunks) and 32K RULER (uncorrected pairwise $95\%$ CIs; $\Pr(\Delta<0)$ and $\Pr(\Delta>0)$ give directional bootstrap probabilities).
\Tabref{tab:tq_qjl_rabitq_app} adds QJL-equipped TurboQuant and in-place rotated-binary RaBitQ baselines under the exact \tabref{tab:qwen3_controlled} protocol: TurboQuant 2.5+QJL ($2.875$ key \bpe) and 1-bit unbiased RaBitQ ($1.250$ key \bpe) collapse at 32K (PPL $11{,}308.98$ and $3{,}558.33$), while 2-bit residual RaBitQ ($2.250$ key \bpe) reaches $66.40\%$ 32K RULER-13 and 3.875-\bpe\ TurboQuant 3.5+QJL reaches $88.12\%$ ($8.4224$ PPL), both below 2.125-\bpe\ \method{} ($88.83\%$ / $8.1773$ on the same QuEST-2 V).
Finally, \figref{fig:rd_logit} visualizes the 32K rate--distortion frontier and layer-wise causal logit error.

\begin{table}[htbp]
\centering
\caption{\textbf{TurboQuant+QJL and in-place RaBitQ on \texttt{Qwen3-8B}:} 2.125-\bpe\ \method{} beats 3.875-\bpe\ TurboQuant 3.5+QJL and 2.250-\bpe\ 2-bit RaBitQ on both PPL and 32K RULER-13.
Exact \tabref{tab:qwen3_controlled} protocol ($16/128/128$ window, folded $T_V$, \texttt{QuEST-2 V} except the \texttt{NOVA-V} reference row; RULER-13 $n{=}1{,}300$; ``--'': skipped after PPL collapse).
RaBitQCache~\citep{rabitqcache2026} is originally a 1-bit sparse top-$p$ selector over full-precision KV; here we evaluate in-place key replacement.
\textbf{Bold}: best per column among \texttt{QuEST-2 V} rows.}
\label{tab:tq_qjl_rabitq_app}
\resizebox{\textwidth}{!}{%
\begin{tabular}{llccccccc}
\toprule
Key method & Value quantizer & K / V \bpe & WT-2 2K ($\downarrow$) & WT-2 32K ($\downarrow$) & 32K NIAH-8 ($\uparrow$) & Non-NIAH-5 ($\uparrow$) & 13-Task ($\uparrow$) & \texttt{mk2} / \texttt{mk3} ($\uparrow$) \\
\midrule
TurboQuant 2.5 + QJL & QuEST-2 & 2.875 / 2.125 & 46.9746 & 11,308.98 & -- & -- & -- & -- \\
TurboQuant 3.5 + QJL & QuEST-2 & 3.875 / 2.125 & 10.1563 & 8.4224 & \textbf{96.91} & 74.07 & 88.12 & 93.0 / \textbf{86.0} \\
RaBitQ (1-bit unbiased, in-place) & QuEST-2 & 1.250 / 2.125 & 12.2434 & 3,558.33 & -- & -- & -- & -- \\
RaBitQ (2-bit residual, in-place) & QuEST-2 & 2.250 / 2.125 & 10.2367 & 9.0012 & 71.88 & 57.63 & 66.40 & 34.0 / 7.0 \\
\method{} (ours) & QuEST-2 & 2.125 / 2.125 & \textbf{9.8442} & \textbf{8.1773} & 95.84 & \textbf{77.62} & \textbf{88.83} & \textbf{94.0} / 83.0 \\
\midrule
\method{} (ref., ours) & NOVA INT2 & 2.125 / 2.250 & 9.8268 & 8.1189 & 98.38 & 78.67 & 90.79 & 97.0 / 96.0 \\
\bottomrule
\end{tabular}}
\end{table}

\begin{table}[htbp]
\centering
\caption{\textbf{Paired $10{,}000$-resample bootstrap CIs on \texttt{Qwen3-8B}} (Rank-1 encoder keys): \textbf{Top:} chunk-level $\Delta$-PPL ($\downarrow$, $<0$ favors Method A; entries show $\Delta$-PPL, $95\%$ CI, and $(\Pr(\Delta<0))$; key bitrates appear in \tabref{tab:qwen3_controlled} and \tabref{tab:higher_bit_app}; \textbf{bold} when zero is excluded).
\textbf{Bottom:} $800$-item ($100$ for \texttt{mk3}, $1{,}300$ for 13-task, $500$ for Non-NIAH 5) paired $\Delta$-accuracy ($\uparrow$, $>0$ favors A) on 32K RULER.}
\label{tab:bootstrap_app}
\resizebox{\textwidth}{!}{%
\begin{tabular}{lccccc}
\toprule
WikiText-2 PPL Comparison ($\downarrow$; $\Delta$ [CI] ($\Pr(\Delta{<}0)$)) & $L=2\mathrm{K}$ ($n{=}145$) & $L=4\mathrm{K}$ ($n{=}72$) & $L=8\mathrm{K}$ ($n{=}36$) & $L=16\mathrm{K}$ ($n{=}18$) & $L=32\mathrm{K}$ ($n{=}9$) \\
\midrule
\method{} $J{=}2$ (QuEST-2, ours) vs.\ WUSH 2-bit & $\mathbf{-0.640}$ $[-0.688,-0.595]$ ($1.00$) & $\mathbf{-0.690}$ $[-0.750,-0.634]$ ($1.00$) & $\mathbf{-0.743}$ $[-0.819,-0.672]$ ($1.00$) & $\mathbf{-0.843}$ $[-0.939,-0.751]$ ($1.00$) & $\mathbf{-0.909}$ $[-1.002,-0.818]$ ($1.00$) \\
\method{} (NOVA-V, ours) vs.\ NOVA-KV & $-0.005$ $[-0.016,+0.006]$ ($0.80$) & $+0.001$ $[-0.011,+0.014]$ ($0.43$) & $\mathbf{-0.020}$ $[-0.037,-0.004]$ ($0.99$) & $\mathbf{-0.062}$ $[-0.081,-0.047]$ ($1.00$) & $\mathbf{-0.101}$ $[-0.115,-0.089]$ ($1.00$) \\
\method{} (OSCAR-V, ours) vs.\ WUSH (clipped INT2) & $\mathbf{-0.021}$ $[-0.041,-0.001]$ ($0.98$) & $-0.004$ $[-0.025,+0.017]$ ($0.63$) & $\mathbf{-0.024}$ $[-0.047,-0.003]$ ($0.99$) & $-0.020$ $[-0.047,+0.007]$ ($0.92$) & $\mathbf{-0.092}$ $[-0.124,-0.064]$ ($1.00$) \\
\method{} (OSCAR-V, ours) vs.\ NOVA-KV & $\mathbf{-0.019}$ $[-0.030,-0.008]$ ($1.00$) & $\mathbf{-0.015}$ $[-0.029,-0.001]$ ($0.98$) & $\mathbf{-0.034}$ $[-0.050,-0.019]$ ($1.00$) & $\mathbf{-0.071}$ $[-0.086,-0.057]$ ($1.00$) & $\mathbf{-0.109}$ $[-0.131,-0.093]$ ($1.00$) \\
\method{} $J{=}3$ (ours) vs.\ WUSH 3-bit & $\mathbf{-0.091}$ $[-0.101,-0.081]$ ($1.00$) & $\mathbf{-0.100}$ $[-0.111,-0.089]$ ($1.00$) & $\mathbf{-0.112}$ $[-0.128,-0.097]$ ($1.00$) & $\mathbf{-0.128}$ $[-0.148,-0.110]$ ($1.00$) & $\mathbf{-0.132}$ $[-0.143,-0.119]$ ($1.00$)\\
\method{} $J{=}4$ (ours) vs.\ WUSH 4-bit & $\mathbf{-0.025}$ $[-0.029,-0.020]$ ($1.00$) & $\mathbf{-0.025}$ $[-0.030,-0.020]$ ($1.00$) & $\mathbf{-0.029}$ $[-0.035,-0.023]$ ($1.00$) & $\mathbf{-0.034}$ $[-0.040,-0.028]$ ($1.00$) & $\mathbf{-0.037}$ $[-0.042,-0.032]$ ($1.00$) \\
\method{} $J{=}3$ (ours) vs.\ BF16 & $\mathbf{+0.0190}$ $[+0.0122,+0.0256]$ ($0.00$) & $\mathbf{+0.0102}$ $[+0.0036,+0.0168]$ ($0.00$) & $+0.0080$ $[-0.0007,+0.0170]$ ($0.04$) & $\mathbf{+0.0116}$ $[+0.0029,+0.0209]$ ($0.00$) & $+0.0101$ $[-0.0010,+0.0217]$ ($0.04$) \\
\method{} $J{=}4$ (ours) vs.\ BF16 & $+0.0028$ $[-0.0016,+0.0073]$ ($0.11$) & $+0.0008$ $[-0.0035,+0.0055]$ ($0.36$) & $+0.0005$ $[-0.0039,+0.0051]$ ($0.41$) & $-0.0031$ $[-0.0079,+0.0023]$ ($0.88$) & $\mathbf{-0.0056}$ $[-0.0105,-0.0003]$ ($0.98$)\\
\midrule
RULER 32K Comparison & Mean A vs.\ Mean B & $\Delta$ Accuracy ($\uparrow$, \%) & 95\% Paired CI & $\Pr(\Delta>0)$ & Scope \\
\midrule
\method{} (QuEST-2, ours) vs.\ WUSH & $95.84$ vs.\ $64.56$ & $+31.28$ & $[+28.25, +34.28]$ & $1.000$ & 800 items (NIAH-8) \\
\method{} (QuEST-2, ours) vs.\ WUSH (clipped INT2) & $95.84$ vs.\ $87.66$ & $+8.19$ & $[+6.22, +10.25]$ & $1.000$ & 800 items (NIAH-8) \\
\method{} (NOVA-V, ours) vs.\ WUSH (clipped INT2) & $98.38$ vs.\ $87.66$ & $+10.72$ & $[+8.56, +12.94]$ & $1.000$ & 800 items (NIAH-8) \\
WUSH (clipped INT2) vs.\ WUSH & $87.66$ vs.\ $64.56$ & $+23.09$ & $[+20.31, +26.00]$ & $1.000$ & 800 items (NIAH-8) \\
\method{} (NOVA-V, ours) vs.\ TurboQuant 2.5 & $98.38$ vs.\ $84.91$ & $+13.47$ & $[+11.09, +15.84]$ & $1.000$ & 800 items (NIAH-8) \\
\method{} (NOVA-V, ours) vs.\ OSCAR & $98.38$ vs.\ $86.97$ & $+11.41$ & $[+9.09, +13.75]$ & $1.000$ & 800 items (NIAH-8) \\
\method{} (NOVA-V, ours) vs.\ OSCAR-K & $98.38$ vs.\ $83.00$ & $+15.38$ & $[+12.84, +17.94]$ & $1.000$ & 800 items (NIAH-8) \\
\method{} (NOVA-V, ours) vs.\ \method{} (QuEST-2) & $98.38$ vs.\ $95.84$ & $+2.53$ & $[+1.44, +3.72]$ & $1.000$ & 800 items (NIAH-8) \\
\method{} (NOVA-V, ours) vs.\ NOVA-KV & $98.38$ vs.\ $98.22$ & $+0.16$ & $[-0.78, +1.06]$ & $0.616$ & 800 items (NIAH-8) \\
\method{} (NOVA-V, ours) vs.\ NOVA-KV (QuEST-2 V) & $98.38$ vs.\ $96.59$ & $+1.78$ & $[+0.72, +2.91]$ & $0.999$ & 800 items (NIAH-8) \\
\method{} (OSCAR-V, ours) vs.\ WUSH (clipped INT2) & $97.88$ vs.\ $87.66$ & $+10.22$ & $[+8.16, +12.41]$ & $1.000$ & 800 items (NIAH-8) \\
\method{} (OSCAR-V, ours) vs.\ NOVA-KV & $97.88$ vs.\ $98.22$ & $-0.34$ & $[-1.38, +0.66]$ & $0.242$ & 800 items (NIAH-8) \\
\texttt{mk3}: \method{} (NOVA-V, ours) vs.\ QuEST-2 / NOVA-KV & $96.00$ vs.\ $83.00$ / $97.00$ & $+13.00$ / $-1.00$ & $[+7.0, +20.0]$ / $[-5.0, +3.0]$ & $1.000$ / $0.243$ & 100 items (\texttt{mk3}) \\
\texttt{mk3}: \method{} (QuEST-2 / NOVA-V) vs.\ WUSH (clip) & $83.00$ / $96.00$ vs.\ $37.00$ & $+46.00$ / $+59.00$ & $[+36.0, +56.0]$ / $[+49.0, +68.0]$ & $1.000$ / $1.000$ & 100 items (\texttt{mk3}) \\
13-task: \method{} (NOVA-V, ours) vs.\ NOVA-KV & $90.79$ vs.\ $90.06$ & $+0.74$ & $[-0.13, +1.60]$ & $0.951$ & 1,300 items (RULER-13) \\
13-task: \method{} (NOVA-V, ours) vs.\ WUSH & $90.79$ vs.\ $60.94$ & $+29.86$ & $[+27.46, +32.28]$ & $1.000$ & 1,300 items (RULER-13) \\
13-task: \method{} (NOVA-V, ours) vs.\ WUSH (clipped INT2) & $90.79$ vs.\ $81.91$ & $+8.89$ & $[+7.29, +10.50]$ & $1.000$ & 1,300 items (RULER-13) \\
13-task: \method{} (NOVA-V, ours) vs.\ TurboQuant 2.5 & $90.79$ vs.\ $80.52$ & $+10.28$ & $[+8.49, +12.08]$ & $1.000$ & 1,300 items (RULER-13) \\
13-task: \method{} (OSCAR-V, ours) vs.\ NOVA-KV & $90.46$ vs.\ $90.06$ & $+0.40$ & $[-0.52, +1.35]$ & $0.805$ & 1,300 items (RULER-13) \\
13-task: \method{} (OSCAR-V, ours) vs.\ WUSH (clipped INT2) & $90.46$ vs.\ $81.91$ & $+8.55$ & $[+7.03, +10.13]$ & $1.000$ & 1,300 items (RULER-13) \\
\method{} (NOVA-V, ours) vs.\ OptR & $98.38$ vs.\ $87.59$ & $+10.78$ & $[+8.56, +13.06]$ & $1.000$ & 800 items (NIAH-8) \\
13-task: \method{} (NOVA-V, ours) vs.\ OptR & $90.79$ vs.\ $83.01$ & $+7.78$ & $[+6.19, +9.44]$ & $1.000$ & 1,300 items (RULER-13) \\
13-task: \method{} (OSCAR-V, ours) vs.\ OptR & $90.46$ vs.\ $83.01$ & $+7.45$ & $[+5.87, +9.08]$ & $1.000$ & 1,300 items (RULER-13) \\
13-task: \method{} (QuEST-2, ours) vs.\ NOVA-KV (QuEST-2 V) & $88.83$ vs.\ $89.04$ & $-0.21$ & $[-1.24, +0.81]$ & $0.351$ & 1,300 items (RULER-13) \\
13-task: \method{} (QuEST-2, ours) vs.\ WUSH (clipped INT2) & $88.83$ vs.\ $81.91$ & $+6.93$ & $[+5.41, +8.49]$ & $1.000$ & 1,300 items (RULER-13) \\
13-task: WUSH (clipped INT2) vs.\ WUSH & $81.91$ vs.\ $60.94$ & $+20.97$ & $[+18.68, +23.21]$ & $1.000$ & 1,300 items (RULER-13) \\
Non-NIAH 5: \method{} (NOVA-V, ours) vs.\ NOVA-KV & $78.67$ vs.\ $77.00$ & $+1.67$ & $[-0.02, +3.42]$ & $0.973$ & 500 items (5 tasks) \\
Non-NIAH 5: \method{} (NOVA-V, ours) vs.\ WUSH (clip) & $78.67$ vs.\ $72.71$ & $+5.95$ & $[+3.59, +8.45]$ & $1.000$ & 500 items (5 tasks) \\
Non-NIAH 5: \method{} (OSCAR-V, ours) vs.\ NOVA-KV & $78.60$ vs.\ $77.00$ & $+1.60$ & $[-0.16, +3.43]$ & $0.963$ & 500 items (5 tasks) \\
\method{} $J{=}3$ (ours) vs.\ WUSH 3-bit & $99.00$ vs.\ $97.34$ & $+1.66$ & $[+0.84, +2.56]$ & $1.000$ & 800 items (NIAH-8) \\
13-task: \method{} $J{=}3$ (ours) vs.\ WUSH 3-bit & $91.91$ vs.\ $90.34$ & $+1.56$ & $[+0.74, +2.44]$ & $1.000$ & 1,300 items (RULER-13) \\
\method{} $J{=}4$ (ours) vs.\ WUSH 4-bit & $99.13$ vs.\ $98.84$ & $+0.28$ & $[-0.31, +0.91]$ & $0.808$ & 800 items (NIAH-8) \\
13-task: \method{} $J{=}4$ (ours) vs.\ WUSH 4-bit & $91.85$ vs.\ $91.61$ & $+0.24$ & $[-0.27, +0.77]$ & $0.823$ & 1,300 items (RULER-13) \\
13-task: \method{} (NOVA-V, ours) vs.\ $\mA_0$ & $90.79$ vs.\ $89.63$ & $+1.17$ & $[+0.36, +2.00]$ & $0.998$ & 1,300 items (RULER-13) \\
13-task: \method{} (OSCAR-V, ours) vs.\ $\mA_0$ & $90.46$ vs.\ $88.85$ & $+1.61$ & $[+0.76, +2.52]$ & $1.000$ & 1,300 items (RULER-13) \\
13-task: \method{} (NOVA-V, ours) vs.\ $\mA{=}\mI$ & $90.79$ vs.\ $82.84$ & $+7.95$ & $[+6.46, +9.46]$ & $1.000$ & 1,300 items (RULER-13) \\
13-task: \method{} ($\mN^{\mathrm{tok}}$, ours) vs.\ $\mN^{\mathrm{pop}}$ & $90.79$ vs.\ $90.27$ & $+0.52$ & $[-0.12, +1.17]$ & $0.944$ & 1,300 items (RULER-13) \\
\bottomrule
\end{tabular}%
}
\end{table}

\paragraph{Separating key error from value quantization at two bits.}
The Clipped INT2 ($T_V$) row of \tabref{tab:qwen3_controlled} (abbreviated \texttt{OSCAR-V} in this appendix) differs from \texttt{NOVA-V} only in the value quantizer, replacing NOVA INT2 values with WUSH-KV's per-head value transform $T_V$ and clipped asymmetric INT2 (\texttt{clip} $0.92$).
Holding Rank-1 \method{} keys fixed on 32K RULER NIAH-8, QuEST-2 scores $95.84\%$ ($\texttt{mk1}/\texttt{mk2}/\texttt{mk3} = 97/94/83$), NOVA INT2 scores $98.38\%$ ($98/97/96$), \texttt{OSCAR-V} scores $97.88\%$ ($99/95/94$), and BF16 values score $98.09\%$ ($96/94/98$).
In the same order, the matching 32K WikiText-2 perplexities are $8.1773$ (QuEST-2), $8.1189$ (NOVA INT2), and $8.1111$ (\texttt{OSCAR-V}); BF16-value PPL is omitted here (uncompressed BF16 is $8.0494$ in \tabref{tab:qwen3_controlled}).
Thus, swapping only the value quantizer from \texttt{QuEST-2 V} to \texttt{NOVA-V}/\texttt{OSCAR-V} moves 32K PPL by $0.058$--$0.066$ and \texttt{mk3} by $11$--$13$ points ($83\%$ to $94\%$--$96\%$, close to BF16 values' $98\%$), whereas at matched \texttt{OSCAR-V} values the key quantizer accounts for $+10.22$ NIAH-8 points and $+57$ \texttt{mk3} points over clipped WUSH-KV (\tabref{tab:ruler_32k_tasks}, \tabref{tab:bootstrap_app}).

\subsection{Calibration Dynamics, Encoder Ablations, and Sensitivity}
\label{app:ablation_details}

\begin{figure}[htbp]
\centering
\includegraphics[width=0.62\textwidth]{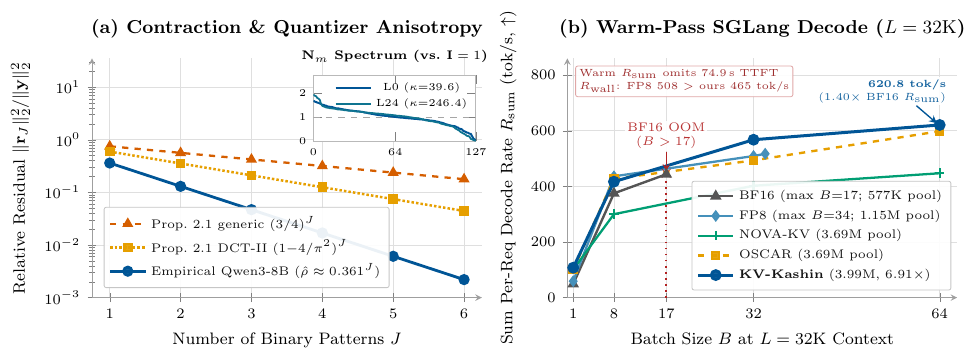}
\vspace{-2mm}
\caption{\textbf{(a) Greedy contraction and residual anisotropy on \texttt{Qwen3-8B}.}
The curve tracks the greedy residual after each added pattern against both the generic coherence bound $(3/4)^J$ and the tighter power-of-two DCT-II bound $(1-4/\pi^2)^J \approx 0.595^J$ of \propref{prop:codec_contraction} ($(1/2)^J$ for Hadamard).
The inset shows normalized single-sign residual covariance spectra $\mN_m$ (indexed by iteration $m$, not layer) on head~0 at Layer~0 (initial $\mN_0$) and Layer~24 (post-step-1 $\mN_1$), relative to an isotropic baseline at $1$.
\textbf{(b) Warm-prefix H200 SGLang sweep at 32K.}
Decode throughput $R_{\mathrm{sum}}$ against batch size for the radix-cached serving sweep of \appref{app:serving_details}, where $R_{\mathrm{sum}}$, warm-prefix reuse, and the fused WGMMA encoder are defined (matching the bottom block of \tabref{tab:sglang_5method_app}, which also reports full wall-clock $R_{\mathrm{wall}}$ including the $74.9$~s re-prefill TTFT).
BF16 runs out of memory above batch size $17$.}
\label{fig:theory_speed}
\end{figure}

This subsection documents how per-head transform selection behaves across iterations (\tabref{tab:head_hist_app}, \tabref{tab:w2_w3_app}), compares greedy contraction against residual anisotropy (\figref{fig:theory_speed}), isolates each stage of \algref{alg:rank1_polish_app} (\tabref{tab:w4_encoder_ablation_app}), and tests sensitivity to reservoir length, calibration domain, and random seeds (\tabref{tab:calib_morth_app}).

Across both \texttt{NOVA-V} and \texttt{OSCAR-V} values, per-head calibration consistently adds $+1.17$ to $+1.61$ points on 32K RULER-13 over $\mA_0$.
In the $T{=}10$ trajectory of \tabref{tab:w2_w3_app}, $269$ of $288$ KV heads ($93.4\%$) select $\mA_1$ under both token-averaged $\mN^{\mathrm{tok}}$ and energy-weighted $\mN^{\mathrm{pop}}$, and the scale--shape discrepancy $|L_M{-}s\tr(\mG\mN(\mA))|/L_M$ stays below $0.4\%$ (max $0.382\%$ for $\mN^{\mathrm{tok}}$, vs.\ $0.000\%$ for $\mN^{\mathrm{pop}}$).
With \texttt{NOVA-V} values at 32K, 13-task RULER climbs from $82.84\%$ without a transform ($\mA{=}\mI$) and $89.63\%$ with $\mA_0$ to $90.18\%$ with $\mA_1$, $90.27\%$ with per-head $\mN^{\mathrm{pop}}$, and $90.79\%$ with per-head $\mN^{\mathrm{tok}}$ ($+1.17$ points over $\mA_0$, CI $[+0.36,+2.00]$).
The same gain appears with \texttt{OSCAR-V} values: $\mA_0$ scores $96.78\%$ on NIAH-8, $76.16\%$ on Non-NIAH-5, and $88.85\%$ across all 13 tasks, whereas the calibrated transform reaches $97.88\%$ on NIAH-8 and $90.46\%$ overall ($+1.61$ points, CI $[+0.76,+2.52]$ in \tabref{tab:bootstrap_app}).
Across all $288$ heads, the 32K selection-loss drop $\Delta L_{\mathrm{sel}}(\mA_0{\to}\text{best})$ tracks the drop in logit error $\Delta\text{LogitNMSE}$ with Pearson $r{=}0.625$ and Spearman $\rho{=}0.582$, confirming that held-out selection tracks downstream causal attention error.

\paragraph{When does error-aware calibration help?}
By \thmref{thm:hierarchy_app}, the surrogate gain $\Delta_0$ vanishes whenever $\mN_0\propto\mI$, and by \thmref{thm:descent_app}, actual descent is certified when $\Delta_0$ exceeds the weighted covariance drift $D_0^{(\pi)}$ (plus $|\tau_1{-}\tau_0|$ under $\mN^{\mathrm{tok}}$; $\tau^{\mathrm{pop}}\equiv 0$ in \corref{cor:descent_pop_app}).
We test this prediction across six quantizer regimes under the same pre-RoPE centering and sequence-disjoint \texttt{Qwen3-8B} split ($288$ KV heads, QuEST-2 values; \tabref{tab:generality_eq14_app}).

When residuals are nearly isotropic, $\mA_0$ is already close to optimal.
This happens for Hadamard clipped INT2 ($\kappa_{\mathrm{med}}(\mN_0){=}1.23$, the median residual condition number; $\mA_1$ wins on $13/288$ heads) and Hadamard QuEST-2 ($\kappa_{\mathrm{med}}{=}2.35$, $0/288$ heads).
Despite a low $\kappa_{\mathrm{med}}$ ($1.72$) and nearly flat mean selection loss ($0.0532$ to $0.0534$), greedy-only DCT-II binary is a partial exception: $\mA_1$ still wins on $124/288$ heads, cutting 2K KL by $14\%$ from $0.1486$ to $0.1272$ and 32K PPL from $8.244$ to $8.235$.
Still, the two Hadamard baselines (QuEST-2 and clipped INT2) keep a $1.9$--$2.8\times$ higher 2K attention-KL floor ($0.1085$--$0.1614$) than \method{} after $\mA_1$ ($0.0570$; vs.\ $0.0957$ at $\mA_0$).

Once residuals become strongly anisotropic ($\kappa_{\mathrm{med}}(\mN_0)\in[6.17,65.10]$), a single closed-form step~\eqref{eq:A_update_v2} helps consistently across quantizer families.
On unmixed asymmetric clipped scalar INT2 ($\kappa_{\mathrm{med}}{=}6.17$), $\mA_1$ improves $285/288$ heads ($99.0\%$), lowering held-out loss by $44\%$, 32K PPL by $1.90$, and 2K KL by $43\%$.
Both Rank-1 binary quantizers show the same pattern: Hadamard ($\kappa_{\mathrm{med}}{=}65.02$) improves on $275/288$ heads ($95.5\%$) and cuts 2K KL by $41\%$ ($0.0940$ to $0.0556$), while \method{} DCT-II ($\kappa_{\mathrm{med}}{=}65.10$) improves on $277/288$ heads ($96.2\%$; $269/288$ choose $\mA_1$ at $T{=}10$) and cuts 2K KL by $40\%$ ($0.0957$ to $0.0570$).
Under the decomposition of \thmref{thm:hierarchy_app}, roughly $6\%$ of the held-out gain comes from eigenbasis alignment ($0.03359$ to $0.03339$) and roughly $94\%$ from anisotropic scaling $(\gamma_i/\nu_i)^{1/4}$ ($0.03339$ to $0.03045$; \tabref{tab:thm_a1_damping_app}).
Comparing greedy-only ($\kappa_{\mathrm{med}}{=}1.72$, KL $0.1486$) with Rank-1 ($\kappa_{\mathrm{med}}{=}65.1$, KL $0.0957{\to}0.0570$) clarifies how the two stages interact: query-weighted sign refinement lowers baseline distortion and leaves an anisotropic residual, which gives Eq.~\eqref{eq:A_update_v2} headroom for the second $40\%$ KL drop.

Finally, damping the covariance update via $\tilde{\mN}_m=(1-\beta)\tilde{\mN}_{m-1}+\beta\mN(\mA_m)$ with $\beta\in\{0.25,0.50\}$ removes step-to-step oscillation, but does not stop drift after step~$1$.
By step~$5$, held-out loss rises monotonically from $0.03045$ to $0.03128$ ($\beta{=}0.25$) and $0.03241$ ($\beta{=}0.50$), leaving step~$1$ best on $251$--$259$ of $288$ damped heads ($270/288$ undamped) because $\mN(\mA)$ shifts with $\mG(\mA)$.
This motivates our one-step update paired with $\gD_{\mathrm{sel}}$ selection.

Separately, we test the optional sufficient condition from the remark to \corref{cor:attention_contraction}, which brings the anisotropy discount directly into~\eqref{eq:cor_rd_uncond_a}.
Across $32$ tested heads (layers $0$, $12$, $24$, and $35$) and $8$ Rademacher mask seeds, $\Cov_{\veps}(\eta_{\mathrm{aniso}}(\mN_0),\bar{\nu})\le 0$ (random sign masks $\veps$; anisotropy discount factor $\eta_{\mathrm{aniso}}(\mN_0)$; mean residual eigenvalue $\bar{\nu}$) holds on all $32/32$ heads under greedy initialization (mean Pearson $r{=}-0.600$, median $-0.680$).

\begin{table}[htbp]
\centering
\caption{\textbf{Per-head winning candidate counts (\texttt{Qwen3-8B}, $T{=}3$ Rank-1 replay):} $268$--$288$ of $288$ KV heads choose $\mA_1$ across $J\in\{2,3,4\}$ (in the main $T{=}10$ run of \tabref{tab:w2_w3_app}, $269/288$ heads select $\mA_1$).}
\label{tab:head_hist_app}
\begin{tabular}{lccccc}
\toprule
Bitrate / Patterns (ours) & $\mI$ & $\mA_0$ & $\mA_1$ & $\mA_2$ & $\mA_3$ \\
\midrule
$2.125$ \bpe\ ($J=2$) & 1 & 6 & 268 & 11 & 2 \\
$3.117$ \bpe\ ($J=3$) & 0 & 1 & 287 & 0 & 0 \\
$4.125$ \bpe\ ($J=4$) & 0 & 0 & 288 & 0 & 0 \\
\bottomrule
\end{tabular}
\end{table}

\begin{table}[htbp]
\centering
\caption{\textbf{Calibration dynamics and causal logit diagnostics on \texttt{Qwen3-8B}} ($288$ KV heads, Rank-1 encoder).
\textbf{Top:} per-iteration fit/selection losses, scale--shape gaps $|L_M{-}s\tr(\mG\mN)|/L_M$, covariance drift $\|\mN_m-\mN_{m-1}\|_F/\|\mN_{m-1}\|_F$ (``--'' at $\mI$ and $\mA_0$: no prior empirical-noise iterate before $\mA_0{\to}\mA_1$), and median transform condition numbers $\kappa_{\mathrm{med}}(\mA_m)$ comparing $\mN^{\mathrm{tok}}$ against $\mN^{\mathrm{pop}}$ (\appref{app:ext_remarks}).
\textbf{Bottom:} causal LogitNMSE / Forward KL at $2\mathrm{K}$, $8\mathrm{K}$, and $32\mathrm{K}$, 32K PPL/RULER with NOVA INT2 values, and $288$-head Pearson $r$ / Spearman $\rho$ between $\Delta L_{\mathrm{sel}}$ and $\Delta\text{LogitNMSE}$ for $\mA_0{\to}\text{best}$ (``--'': reference $\mA_0$ or $\Delta$-correlation not computed for $\mI$ and $\mA_1$).
\textbf{Bold}: best.}
\label{tab:w2_w3_app}
\resizebox{\textwidth}{!}{%
\begin{tabular}{lcccccccc}
\toprule
Iter & $\mN^{\mathrm{tok}}$ Fit / Sel Loss & $\mN^{\mathrm{tok}}$ Scale--Shape Gap & $\mN^{\mathrm{tok}}$ Cov Drift & $\mN^{\mathrm{tok}}$ $\kappa_{\mathrm{med}}$ & $\mN^{\mathrm{pop}}$ Fit / Sel Loss & $\mN^{\mathrm{pop}}$ Scale--Shape Gap & $\mN^{\mathrm{pop}}$ Cov Drift & $\mN^{\mathrm{pop}}$ $\kappa_{\mathrm{med}}$ \\
\midrule
$-1$ ($\mI$) & 0.05625 / 0.05631 & 0.382\% & -- & 1.00 & 0.05625 / 0.05631 & \textbf{0.000\%} & -- & 1.00 \\
$0$ ($\mA_0$) & 0.03360 / 0.03359 & 0.210\% & -- & 6.58 & 0.03360 / 0.03359 & \textbf{0.000\%} & -- & 6.58 \\
$1$ ($\mA_1$) & \textbf{0.03046} / \textbf{0.03045} & 0.138\% & 12.73\% & 7.46 & \textbf{0.03043} / \textbf{0.03043} & \textbf{0.000\%} & 12.92\% & 7.47 \\
$2$ ($\mA_2$) & 0.03325 / 0.03326 & 0.111\% & 10.10\% & 8.89 & 0.03330 / 0.03330 & \textbf{0.000\%} & 10.27\% & 8.94 \\
$3$ ($\mA_3$) & 0.03243 / 0.03243 & 0.129\% & 8.35\% & 9.36 & 0.03240 / 0.03238 & \textbf{0.000\%} & 8.50\% & 9.38 \\
$5$ ($\mA_5$) & 0.03334 / 0.03332 & 0.125\% & 7.44\% & 9.90 & 0.03330 / 0.03331 & \textbf{0.000\%} & 7.60\% & 9.91 \\
$10$ ($\mA_{10}$) & 0.03381 / 0.03380 & 0.126\% & 7.22\% & 10.13 & 0.03382 / 0.03382 & \textbf{0.000\%} & 7.36\% & 10.18 \\
\midrule
Variant & $2\mathrm{K}$ LogitNMSE / KL & $8\mathrm{K}$ LogitNMSE / KL & $32\mathrm{K}$ LogitNMSE / KL & 32K PPL (NOVA-V) & 32K NIAH-8 & 32K Non-NIAH-5 & 32K 13-Task & \begin{tabular}{@{}c@{}}Corr.\ $\Delta L_{\mathrm{sel}}$ vs.\ $\Delta\text{NMSE}$\\($2\mathrm{K}/8\mathrm{K}/32\mathrm{K}$, $\mA_0{\to}\text{best}$)\end{tabular} \\
\midrule
$\mA = \mI$ & 0.05052 / 0.10838 & 0.03962 / 0.13282 & 0.02018 / 0.16990 & 8.2745 & 87.47 & 75.45 & 82.84 & -- \\
$\mA_0$ (one-shot) & 0.03037 / 0.09572 & 0.02314 / 0.13992 & 0.01129 / 0.18925 & \textbf{8.0681} & 98.00 & 76.23 & 89.63 & -- \\
$\mA_1$ ($\mN^{\mathrm{tok}}$) & 0.02692 / \textbf{0.05704} & 0.02039 / \textbf{0.07807} & 0.01006 / \textbf{0.10410} & 8.1244 & 98.25 & 77.27 & 90.18 & -- \\
Per-head $\mN^{\mathrm{tok}}$ & 0.02681 / 0.05995 & 0.02029 / 0.08090 & 0.00999 / 0.10668 & 8.1189 & \textbf{98.38} & \textbf{78.67} & \textbf{90.79} & \begin{tabular}{@{}c@{}}$r$: $0.456 / 0.649 / 0.625$\\$\rho$: $0.426 / 0.590 / 0.582$\end{tabular} \\
\addlinespace[2pt]
Per-head $\mN^{\mathrm{pop}}$ & \textbf{0.02679} / 0.06010 & \textbf{0.02026} / 0.08040 & \textbf{0.00998} / 0.10589 & 8.1362 & 97.91 & 78.05 & 90.27 & \begin{tabular}{@{}c@{}}$r$: $0.448 / 0.640 / 0.616$\\$\rho$: $0.425 / 0.583 / 0.576$\end{tabular} \\
\bottomrule
\end{tabular}}
\end{table}

\begin{table}[htbp]
\centering
\caption{\textbf{Empirical \thmref{thm:hierarchy_app} decomposition and damped covariance trace on \texttt{Qwen3-8B}} ($288$ KV heads, $2.125$ key \bpe, QuEST-2 V).
\textbf{Top:} isolating eigenbasis alignment ($\mQ_N^\top$) vs.\ full anisotropic scaling ($(\gamma_i/\nu_i)^{1/4}$); per-head selection across $\{\mA_0,\text{align},\mA_1\}$ chooses $\mA_1$ on $277/288$ heads and alignment-only on $11/288$.
\textbf{Bottom:} $T{=}5$ held-out loss trace under damped covariance updates $\tilde{\mN}_m=(1-\beta)\tilde{\mN}_{m-1}+\beta\mN(\mA_m)$.
\textbf{Bold}: best per column/row.
A standalone diagnostic replay uses freshly fitted caches and no CUDA graphs, accounting for the $\le 0.005$ PPL drift relative to \tabref{tab:ablation_logits}, \tabref{tab:generality_eq14_app}, and \tabref{tab:w4_encoder_ablation_app} (and $\le 0.0022$ 2K KL drift vs.\ \tabref{tab:w2_w3_app}).}
\label{tab:thm_a1_damping_app}
\resizebox{\textwidth}{!}{%
\begin{tabular}{lcccccc}
\toprule
\thmref{thm:hierarchy_app} Variant & Surrogate $\surr_0$ ($\downarrow$) & Sel.\ Loss ($\downarrow$) & 2K PPL ($\downarrow$) & 32K PPL ($\downarrow$) & 2K LogitNMSE ($\downarrow$) & 2K KL ($\downarrow$) \\
\midrule
$\mA_0$ (isotropic) & 371,366 & 0.03359 & 9.8479 & 8.1162 & 0.03018 & 0.09405 \\
Alignment only ($\mQ_N^\top$, no scaling) & 369,137 & 0.03339 & \textbf{9.8370} & \textbf{8.1062} & 0.02996 & 0.09199 \\
Full $\mA_1$ (align + $(\gamma_i/\nu_i)^{1/4}$) & \textbf{306,053} & 0.03045 & 9.8481 & 8.1699 & 0.02674 & \textbf{0.05489} \\
Per-head ($\mA_0$/align/$\mA_1$) & -- & \textbf{0.03036} & 9.8463 & 8.1791 & \textbf{0.02667} & 0.06027 \\
\midrule
Damping $\beta$ ($T{=}5$) & Iter $0$ ($\mA_0$) & Iter $1$ ($\mA_1$) & Iter $2$ & Iter $3$ & Iter $4$ & Iter $5$ ($\mA_1$ winners) \\
\midrule
$\beta = 1.00$ (undamped) & 0.03359 & \textbf{0.03045} & 0.03327 & 0.03242 & 0.03371 & 0.03333 ($270/288$) \\
$\beta = 0.50$ & 0.03359 & \textbf{0.03045} & 0.03088 & 0.03149 & 0.03199 & 0.03241 ($259/288$) \\
$\beta = 0.25$ & 0.03359 & \textbf{0.03045} & 0.03055 & 0.03078 & 0.03103 & 0.03128 ($251/288$) \\
\bottomrule
\end{tabular}}
\end{table}

\begin{table}[htbp]
\centering
\caption{\textbf{Generality of Eq.~\eqref{eq:A_update_v2} across six quantizer regimes on \texttt{Qwen3-8B}} ($288$ KV heads, sequence-disjoint split, QuEST-2 values).
When residuals are nearly isotropic (Hadamard clipped INT2, Hadamard QuEST-2, or greedy-only binary), $\mA_0$ is near-optimal; Rank-1 refinement concentrates residuals anisotropically (median residual condition number $\kappa_{\mathrm{med}}(\mN_0){\approx}65$) under both DCT-II and Hadamard bases, enabling a $-40\%$ to $-41\%$ 2K KL drop. Separately, unmixed scalar INT2 ($\kappa_{\mathrm{med}}{=}6.17$) improves by $-43\%$ 2K KL, $-1.90$ 32K PPL, and $+7.94$ 32K NIAH-8 (\tabref{tab:scalar_int2_ruler_app}).
\textbf{Bold}: best $\mA_1$ outcome / highest anisotropy / most heads improved.}
\label{tab:generality_eq14_app}
\resizebox{\textwidth}{!}{%
\begin{tabular}{lcccccc}
\toprule
Quantizer ($2$-bit K, QuEST-2 V) & $\kappa_{\mathrm{med}}(\mN_0)$ & Heads $\mA_1$ Won & Sel.\ Loss ($\mA_0{\to}\mA_1$) & 32K PPL ($\mA_0{\to}\mA_1$) & 2K NMSE ($\mA_0{\to}\mA_1$) & 2K KL ($\mA_0{\to}\mA_1$) \\
\midrule
Hadamard clipped INT2 & 1.23 & 13 / 288 & 0.0621 $\to$ 0.0632 & 8.104 $\to$ \textbf{8.149} & 0.0571 $\to$ 0.0582 & 0.1614 $\to$ 0.1622 \\
DCT-II binary ($J{=}2$, greedy only) & 1.72 & 124 / 288 & 0.0532 $\to$ 0.0534 & 8.244 $\to$ 8.235 & 0.0498 $\to$ 0.0498 & 0.1486 $\to$ 0.1272 \\
Hadamard QuEST-2 & 2.35 & 0 / 288 & 0.0528 $\to$ 0.0887 & 8.584 $\to$ 8.936 & 0.0471 $\to$ 0.0733 & 0.1085 $\to$ 0.1998 \\
Unmixed clipped INT2 & 6.17 & \textbf{285 / 288} & 0.1443 $\to$ 0.0802 & 10.381 $\to$ 8.482 & 0.1065 $\to$ 0.0756 & 0.3866 $\to$ 0.2197 \\
Hadamard binary ($J{=}2$, Rank-1) & 65.02 & 275 / 288 & 0.0336 $\to$ \textbf{0.0305} & 8.117 $\to$ 8.187 & 0.0302 $\to$ \textbf{0.0267} & 0.0940 $\to$ \textbf{0.0556} \\
\method{} ($J{=}2$, DCT-II, Rank-1) & \textbf{65.10} & 277 / 288 & 0.0336 $\to$ \textbf{0.0305} & 8.113 $\to$ 8.166 & 0.0304 $\to$ 0.0269 & 0.0957 $\to$ 0.0570 \\
\bottomrule
\end{tabular}}
\end{table}

\paragraph{Standalone downstream retrieval ablation on unmixed scalar INT2.}
Because \method{} with $\mA_0$ already sits near the BF16 ceiling on \texttt{Qwen3-8B} RULER, we isolate the downstream effect of one closed-form error-aware step~\eqref{eq:A_update_v2} on a standard, unsaturated quantizer: unmixed clipped asymmetric scalar INT2 (\texttt{clip} $0.96$, QuEST-2 values, pre-RoPE centered, zero gradient training).
As shown in \tabref{tab:scalar_int2_ruler_app}, one closed-form step from $\mA_0$ to $\mA_1$ raises 32K RULER NIAH-8 ($n{=}800$ items) by $+7.94$ points, from $58.44\%$ to $66.38\%$ ($95\%$ paired bootstrap CI $[+4.97,+10.94]$, $\Pr(\Delta{>}0){=}1.000$).
It improves $7$ of $8$ subtasks, with gains reaching $+15.0$ on \texttt{s2} and $+14.0$ on \texttt{mv}.
Even after this jump, scalar INT2 still sits far below \method{} ($95.84\%$ with QuEST-2 values and $98.38\%$ with \texttt{NOVA-V}), confirming that both the binary codec and the error-aware transform contribute substantially.

\begin{table}[htbp]
\centering
\caption{\textbf{Standalone 32K RULER NIAH-8 ablation of Eq.~\eqref{eq:A_update_v2} on unmixed clipped scalar INT2} (\texttt{Qwen3-8B}, \texttt{clip} $0.96$, QuEST-2 V, pre-RoPE centered, $n{=}800$ items, $10{,}000$-resample paired bootstrap).
One closed-form step ($\mA_0{\to}\mA_1$) improves $7/8$ subtasks by $+7.94$ points overall ($[+4.97,+10.94]$); for reference, \method{} with the same QuEST-2 values scores $95.84\%$ ($98.38\%$ NOVA-V).
\textbf{Bold}: higher per column.}
\label{tab:scalar_int2_ruler_app}
\resizebox{\textwidth}{!}{%
\begin{tabular}{lccccccccc}
\toprule
Transform & \texttt{s1} & \texttt{s2} & \texttt{s3} & \texttt{mk1} & \texttt{mk2} & \texttt{mk3} & \texttt{mv} & \texttt{mq} & NIAH-8 ($\uparrow$) \\
\midrule
$\mA_0$ (isotropic, white-noise) & 87.0 & 82.0 & 85.0 & 59.0 & 22.0 & \textbf{5.0} & 59.5 & 68.0 & 58.44 \\
$\mA_1$ (one step of Eq.~\eqref{eq:A_update_v2}) & \textbf{99.0} & \textbf{97.0} & \textbf{89.0} & \textbf{70.0} & \textbf{27.0} & 4.0 & \textbf{73.5} & \textbf{71.5} & \textbf{66.38} \\
\midrule
$\Delta$ ($\mA_1 - \mA_0$) & $+12.0$ & $+15.0$ & $+4.0$ & $+11.0$ & $+5.0$ & $-1.0$ & $+14.0$ & $+3.5$ & $\mathbf{+7.94}$ $[+4.97,+10.94]$ \\
\bottomrule
\end{tabular}}
\end{table}

\paragraph{Iteration budget, noise-free spectral controls, and KL-vs.-PPL diagnosis.}
\Tabref{tab:lvl1_controls_app} adds three controls on \texttt{Qwen3-8B} (Rank-1 encoder, \texttt{NOVA-V}, $10{,}000$-resample paired bootstrap, seed $42$).

\textbf{(1) Iteration budget.} One error-aware step already delivers most of the gain: restricting per-head selection to $T{=}1$ among $\{\mI,\mA_0,\mA_1\}$ reaches $90.26\%$ on 32K RULER-13, above NOVA-KV's $90.06\%$ ($+0.64$ over $\mA_0$, CI $[-0.05,+1.33]$, $\Pr(\Delta{>}0){=}0.965$).
Extending to $T{=}3$ reaches $90.28\%$ ($+0.65$, CI $[-0.13,+1.45]$).
The remaining $+0.5$ points at $T{=}10$, reaching $90.79\%$ ($+1.17$, CI $[+0.36,+1.99]$, $\Pr{=}0.998$), come from Non-NIAH tasks on the subset of non-$\mA_1$ heads ($19/288$ choose $\mI$, $\mA_0$, or $m\ge 2$) selecting later iterates $m\ge 2$; full CIs appear in \tabref{tab:lvl1_controls_app}.

\textbf{(2) Noise-free spectral controls.} We test whether replacing $\mN_0$ with a tuned exponent $\alpha$ on the key covariance $\mC$ and query metric $\mM$ alone can reproduce $\mA_1$.
Specifically, $\mA_\alpha$ scales singular values as $\gamma_i^\alpha$, where $\gamma_i$ are the eigenvalues of $\mM^{1/2}\mC\mM^{1/2}$, so $\alpha{=}0.25$ recovers $\mA_0$ in the top row of \tabref{tab:lvl1_controls_app}.
At its best selection-loss exponent $\alpha{=}0.375$, $\mA_\alpha$ matches $\mA_1$'s 32K KL ($0.1059$ vs.\ $0.1015$), yet fails to improve 32K RULER-13 over $\mA_0$: $89.68\%$ global ($+0.06$, $[-0.79,+0.89]$) and $89.41\%$ per-head ($-0.22$, $[-1.04,+0.59]$, where $287/288$ heads pick $0.375$).
By contrast, $T{=}1$ beats $\mA_\alpha$ per-head by $+0.86$ ($[+0.11,+1.63]$, $\Pr{=}0.988$), and $T{=}10$ beats $\mA_\alpha$ global by $+1.11$ ($[+0.30,+1.96]$, $\Pr{=}0.997$) and per-head by $+1.39$ ($[+0.55,+2.28]$, $\Pr{=}1.000$).
Sweeping the exponent $\beta$ on $\mN_0$ in $\mA_\beta$ likewise achieves its lowest 32K KL ($0.1015$) right at the theoretical $\beta{=}0.25$ of \propref{prop:closed_form}, degrading sharply at $\beta{=}0.375$ ($0.1381$) and $\beta{=}0.50$ ($1.1759$).

\textbf{(3) KL-vs.-PPL context-length diagnosis.} To diagnose why 32K WikiText-2 PPL rises by $+0.04$--$0.05$ from $\mA_0$ to $\mA_1$ while 32K KL drops by $45\%$, we run a strictly held-out in-domain FineWeb-Edu split (sequences $96$--$127$, forward chunk size $128$) together with exact BF16 values.

\textit{At 2K:} $\mA_1$ (and $T{=}10$ on WikiText-2) \emph{improves} perplexity by $0.014$--$0.023$ on both datasets and cuts mean layer-wise attention-output relative $L_2$ error by $13.6\%$--$17.4\%$.
On WikiText-2 (WT-2), \texttt{NOVA-V} moves by $-0.016$ $[-0.031,-0.002]$ ($\mA_1$) and $-0.023$ $[-0.038,-0.008]$ ($T{=}10$), while \texttt{BF16-V} moves by $-0.014$ ($\mA_1$) and $-0.023$ $[-0.038,-0.007]$ ($T{=}10$) with $L_2$ error $0.1899{\to}0.1640$.
On FineWeb-Edu (FW) \texttt{BF16-V}, $\mA_1$ moves perplexity by $-0.020$ and cuts $L_2$ error $0.1973{\to}0.1630$.

\textit{At 32K:} the $+0.04$--$0.05$ PPL shift reproduces identically on OOD WikiText-2 ($+0.053$, $[+0.030,+0.077]$), in-domain FineWeb-Edu ($+0.048$, $[+0.030,+0.066]$), and exact \texttt{BF16-V} ($+0.043$ $[+0.018,+0.072]$ on WT-2; $+0.046$ $[+0.032,+0.059]$ on FW), confirming a pure context-length trade-off rather than domain shift or value quantization.

\begin{table}[htbp]
\centering
\caption{\textbf{Iteration-budget ($T\in\{1,3,10\}$) and noise-free spectral controls ($\mA_\alpha$: $\gamma_i^\alpha$ without $\mN_0$, $\mA_\beta$: $\nu_i^{-\beta}$ on $\mN_0$) on \texttt{Qwen3-8B}} (Rank-1 encoder, \texttt{NOVA-V}, 32K RULER-13 $n{=}1{,}300$; $10{,}000$-resample paired bootstrap vs.\ $\mA_0$, seed $42$; $c\in\{16,128\}$ notes the WikiText-2 forward chunk size).
Tuning $\alpha$ without $\mN_0$ mimics 32K KL but stalls at $\mA_0$'s RULER-13, whereas strict one-step $T{=}1$ already exceeds NOVA-KV ($90.06\%$).
Bottom: sweeping the $\mN_0$ exponent $\beta$ confirms minimum 32K KL at the theoretical $\beta{=}0.25$ (\propref{prop:closed_form}).
A standalone control-suite replay explains the $\le 0.004$ 32K KL drift and $0.01$ bootstrap-CI rounding shift ($[+0.36,+1.99]$ vs.\ $[+0.36,+2.00]$) relative to Tables~\ref{tab:ablation_logits}, \ref{tab:bootstrap_app}, and~\ref{tab:w2_w3_app}.
\textbf{Bold}: best per metric/block.}
\label{tab:lvl1_controls_app}
\resizebox{\textwidth}{!}{%
\begin{tabular}{lccccccc}
\toprule
Variant (32K \texttt{NOVA-V}) & Sel.\ Loss ($\downarrow$) & 32K KL ($\downarrow$) & WT-2 32K PPL ($\downarrow$) & NIAH-8 ($\uparrow$) & Non-NIAH-5 ($\uparrow$) & RULER-13 ($\uparrow$) & $\Delta$ vs.\ $\mA_0$ [95\% CI] \\
\midrule
$\mA_0$ ($T{=}0$, $\alpha{=}0.25$, no $\mN_0$) & 0.03359 & 0.1851 & \textbf{8.0694} ($c{=}16$) & 98.00 & 76.23 & 89.63 & -- \\
$\mA_\alpha$ global ($\alpha{=}0.375$, no $\mN_0$) & 0.02959 & 0.1059 & 8.1128 ($c{=}16$) & 97.81 & 76.67 & 89.68 & $+0.06$ $[-0.79,+0.89]$ \\
$\mA_\alpha$ per-head (no $\mN_0$; $287/288$: $0.375$) & \textbf{0.02958} & 0.1067 & 8.1123 ($c{=}16$) & 97.22 & 76.91 & 89.41 & $-0.22$ $[-1.04,+0.59]$ \\
Pure $\mA_1$ (no selection) & 0.03045 & \textbf{0.1015} & 8.1414 ($c{=}128$) & 98.25 & 77.27 & 90.18 & $+0.56$ $[-0.23,+1.35]$ \\
Per-head $T{=}1$ ($\{\mI,\mA_0,\mA_1\}$) & -- & 0.1057 & 8.1228 ($c{=}16$) & 98.19 & 77.58 & 90.26 & $+0.64$ $[-0.05,+1.33]$ \\
Per-head $T{=}3$ & -- & 0.1036 & 8.1324 ($c{=}16$) & 98.34 & 77.37 & 90.28 & $+0.65$ $[-0.13,+1.45]$ \\
Per-head $T{=}10$ (\tabref{tab:qwen3_controlled}) & -- & 0.1037 & 8.1189 ($c{=}16$) & \textbf{98.38} & \textbf{78.67} & \textbf{90.79} & $\mathbf{+1.17}$ $[+0.36,+1.99]$ \\
\midrule
$\mA_\beta$ sweep ($\beta$ on $\mN_0$) & $\beta{=}0.000$ & $\beta{=}0.125$ & $\beta{=}0.250$ (Thm.) & $\beta{=}0.375$ & $\beta{=}0.500$ & & \\
Sel.\ Loss ($\downarrow$) / 32K KL ($\downarrow$) & 0.03340 / 0.1822 & \textbf{0.03021} / 0.1212 & 0.03045 / \textbf{0.1015} & 0.04193 / 0.1381 & 0.25928 / 1.1759 & & \\
\bottomrule
\end{tabular}}
\end{table}

In \tabref{tab:w4_encoder_ablation_app}, the stage ladder uses $S_{\mathrm{L2}}{=}2$ (dual-$L_2$ sweeps in \algref{alg:rank1_polish_app}) rather than $S_{\mathrm{L2}}{=}6$ so that the effects of Hollow-Q and Rank-1 refinement stand out clearly.
Adding $2{\times}8$ Rank-1 margin flips after saturated \texttt{h3} ($n_{\mathrm{sw}}{=}3$ damped Hollow-Q sweeps) reduces 2K LogitNMSE by $28\%$ and Forward KL by $29\%$.
Sensitivity to the random sign masks is negligible: across three independent Rademacher seeds under $\mA_0$ (DCT-II), the mean $\pm$ std is $9.8561\pm 0.0046$ for 2K PPL, $8.1006\pm 0.0118$ for 32K PPL, $0.03039\pm 0.00002$ for 2K LogitNMSE, and $0.09608\pm 0.00054$ for 2K Forward KL.

\begin{table}[htbp]
\centering
\caption{\textbf{Encoder-stage, basis, and seed ablations on \texttt{Qwen3-8B} ($2.125$ key \bpe, QuEST-2 V):} Rank-1 flips cut 2K KL by $48\%$ vs.\ greedy, DCT-II matches Hadamard, and removing mixing degrades 32K PPL to $10.03$.
Top block holds the Rank-1-calibrated $\mA^{\mathrm{final}}$ fixed across stages (so Greedy-only differs from greedy-calibrated \tabref{tab:generality_eq14_app}). \textbf{Bold}: best per block.}
\label{tab:w4_encoder_ablation_app}
\resizebox{0.88\textwidth}{!}{%
\begin{tabular}{lcccc}
\toprule
Configuration & WT 2K PPL ($\downarrow$) & WT 32K PPL ($\downarrow$) & 2K LogitNMSE ($\downarrow$) & 2K Forward KL ($\downarrow$) \\
\midrule
\multicolumn{5}{l}{\textit{Encoder stages (calibrated $\mA^{\mathrm{final}}$, DCT-II, seed 0)}} \\
Greedy only ($J{=}2$) & 9.9041 & 8.3115 & 0.06017 & 0.11702 \\
+ Dual-$L_2$ sweeps & 9.8828 & 8.2672 & 0.05325 & 0.10428 \\
+ Damped Hollow-Q ($n_{\mathrm{sw}}{=}3$) & 9.8944 & 8.2364 & 0.03763 & 0.08574 \\
+ Damped Hollow-Q ($n_{\mathrm{sw}}{=}6$) & 9.8930 & 8.2403 & 0.03753 & 0.08550 \\
Full (\texttt{h3} + $2{\times}8$ Rank-1 flips) & \textbf{9.8498} & \textbf{8.1778} & \textbf{0.02720} & \textbf{0.06125} \\
\midrule
\multicolumn{5}{l}{\textit{Orthogonal mixing basis ($\mA_0$, full \texttt{h3}+Rank-1, seed 0)}} \\
DCT-II (default) & 9.8521 & 8.1131 & \textbf{0.03037} & \textbf{0.09572} \\
Hadamard & \textbf{9.8499} & \textbf{8.1100} & 0.03040 & 0.09602 \\
Identity (no orthogonal mixing) & 11.6171 & 10.0328 & 0.09566 & 0.36925 \\
\midrule
\multicolumn{5}{l}{\textit{Random sign-mask seed stability ($\mA_0$, DCT-II, full \texttt{h3}+Rank-1)}} \\
Seed 0 & 9.8521 & 8.1131 & 0.03037 & 0.09572 \\
Seed 1 & 9.8552 & 8.0991 & 0.03040 & 0.09581 \\
Seed 2 & 9.8611 & 8.0896 & 0.03040 & 0.09670 \\
\bottomrule
\end{tabular}}
\end{table}

\begin{table}[htbp]
\centering
\caption{\textbf{\texttt{Qwen3-8B} calibration sensitivity, PG19 check, and 1-step $\mM_\lambda$-orthogonal fast frame (\appref{sec:sys_morth}):} 32K PPL varies $\le 0.016$ across $4$K--$64$K reservoirs and PG19 fits match FineWeb-Edu.
Rank-1 encoder (separate calibration-seed and replay runs explain the $\le 0.011$ 32K PPL shift on 64K/disjoint replays and up to $0.022$ across seeds/reservoirs vs.\ Tables~\ref{tab:qwen3_controlled} and~\ref{tab:ablation_logits}); PG19~\citep{rae2020pg19} uses strict-disjoint calibration.}
\label{tab:calib_morth_app}
\resizebox{0.94\textwidth}{!}{%
\begin{tabular}{lccccl}
\toprule
\method{} Variant (Value Quantizer, ours) & Fit Time ($\downarrow$) & 2K PPL ($\downarrow$) & 8K PPL ($\downarrow$) & 32K PPL ($\downarrow$) & 32K Long-Context Check (NIAH-8 / PG19-32K) \\
\midrule
Reservoir 4K / 16K / 64K (QuEST-2 V) & 77 / 106 / 239s & 9.863 / 9.845 / 9.847 & 8.690 / 8.681 / 8.676 & 8.191 / 8.175 / 8.188 & Max 32K spread $0.016$ PPL \\
Out-of-domain PG19~\citep{rae2020pg19} (QuEST-2 V) & 294s & 9.8663 & 8.6979 & 8.1821 & Matches FineWeb-calibrated PPL \\
FineWeb Seed~1 / Seed~2 (QuEST-2 V) & 296 / 295s & 9.857 / 9.866 & 8.687 / 8.699 & 8.169 / 8.199 & Seed spread $0.030$ at 32K \\
\midrule
Strict-disjoint, frozen $\valpha$ ($T{=}3$/$10$, QuEST-2 V) & -- & 9.851 / 9.852 & -- & 8.170 / 8.173 & PG19-32K ($n{=}32$): $12.120$/$12.119$ (BF16 $11.948$, $\mA_0$ $12.093$, WUSH $13.148$) \\
\midrule
$\mM_\lambda$-orth.\ (1-step, NOVA-V) & -- & 10.2013 & 9.0701 & 8.5441 & NIAH-8: $75.03\%$ (\texttt{s}=99/100/98, \texttt{mk}=86/36/4, \texttt{mv/mq}=90.0/87.25) \\
$\mM_\lambda$-orth.\ (1-step, QuEST-2 V) & -- & 10.2446 & 9.1101 & 8.6126 & NIAH-8: $70.53\%$ (\texttt{s}=100/98/98, \texttt{mk}=83/20/2, \texttt{mv/mq}=89.0/74.25) \\
\bottomrule
\end{tabular}}
\end{table}

\subsection{Encoder Microbenchmarks and H200 SGLang Serving}
\label{app:serving_details}

This subsection collects standalone encoder kernel timings (\tabref{tab:acc_gqa_app}) together with all live H200 SGLang serving and accuracy evaluations (Tables~\ref{tab:sglang_5method_app}--\ref{tab:sglang_ruler13_app}; \tabref{tab:cold_rps_lbv2_app} pairs matched-load RPS with the \texttt{LongBench-v2} check).
In \tabref{tab:acc_gqa_app}, Triton and Hopper WGMMA accelerate the full \texttt{h3}+Rank-1 encoder on \texttt{Qwen3-8B} by up to $26.4\times$ during prefill ($60.7$~ms for $N{=}8192$ with WGMMA) and by $20.3\times$ ($2.24$~ms, Triton) or $18.2\times$ ($2.50$~ms, WGMMA) during flush ($N{=}256$).
On \texttt{GPT-OSS-20B} ($d{=}64$, $12{\times}8$ heads), fused Triton \texttt{h3}+Rank-1 runs in $6.47$~ms at prefill ($N{=}4096$, $16.5\times$ faster than $107.0$~ms in PyTorch) and $0.46$~ms at flush ($N{=}256$, $37.3\times$ faster than $17.17$~ms in PyTorch).

\paragraph{Capacity and throughput metrics.}
On the single-H200 SGLang server (Tables~\ref{tab:sglang_5method_app}--\ref{tab:w6_matched_serving_app}), packed \method{} expands KV pool capacity to $3{,}987{,}864$ tokens ($6.91\times$ BF16 and $3.45\times$ FP8) and serves $B{=}64$ concurrent 32K requests where BF16 tops out at $B{=}17$.
To separate throughput definitions cleanly from prefix-cache effects, \tabref{tab:sglang_5method_app} reports four rates ($R_{\mathrm{wall}}$ for strict end-to-end speed, $R_{\mathrm{win}}$ for post-prefill throughput, $R_{\mathrm{srv}}$ for steady decode, and $R_{\mathrm{sum}}$ for NOVA-KV's client metric omitting TTFT):
\begin{itemize}[leftmargin=1.4em,itemsep=1pt,parsep=0pt,topsep=2pt]
\item \textbf{Wall-clock throughput} $R_{\mathrm{wall}} := \sum_{i=1}^B N_i / T_{\mathrm{wall}}$ (strict end-to-end tokens/s including prefill);
\item \textbf{Sum-of-per-request decode rate} $R_{\mathrm{sum}} := \sum_{i=1}^B N_i / (t_i^{\mathrm{end}} - t_i^{\mathrm{first}})$ (\texttt{sum\_per\_req\_rate}, NOVA-KV's client metric omitting each request's own TTFT);
\item \textbf{Post-prefill window throughput} $R_{\mathrm{win}} := \sum_{i=1}^B N_i / (T_{\mathrm{wall}} - \max_i t_i^{\mathrm{first}})$;
\item \textbf{Steady-state server decode rate} $R_{\mathrm{srv}}$ (SGLang's reported decode rate with all $B$ requests active, empty queue, and CUDA graphs enabled).
\end{itemize}

Under symmetric cold prefill with the radix cache disabled and $1{,}024$ output tokens (\tabref{tab:sglang_5method_app}, top), \method{} reaches $366.6$ tok/s $R_{\mathrm{wall}}$ at 32K ($1.33\times$ BF16, $1.17\times$ FP8, and $1.14\times$ NOVA-KV, trailing \texttt{OSCAR}'s $387.9$ tok/s) and $985.5$ tok/s $R_{\mathrm{srv}}$ ($2.26\times$ BF16, $1.95\times$ FP8, $1.54\times$ NOVA-KV, and $1.22\times$ \texttt{OSCAR}).

\textbf{Three-repeat stability.} A three-repeat check at 32K (seeds $901$--$903$, passing all $60$ runtime gates: full output length, zero retractions, full batch coexistence, and no NaNs across $5$ methods $\times$ $3$ repeats) confirms tight run-to-run stability across all five systems.
Reporting mean $\pm$ std of $R_{\mathrm{wall}}$ / $R_{\mathrm{srv}}$ in tok/s: BF16 ($B{=}17$) achieves $272.2\pm 2.8$ / $432.5\pm 3.7$, FP8 ($B{=}34$) $312.8\pm 0.3$ / $503.6\pm 1.5$, \texttt{OSCAR} ($B{=}64$) $387.3\pm 0.8$ / $803.7\pm 3.7$, \texttt{NOVA-KV} ($B{=}64$) $318.5\pm 1.9$ / $635.9\pm 3.5$, and \method{} ($B{=}64$) $366.0\pm 0.9$ / $982.5\pm 3.6$.
Those \method{} averages correspond to $1.34\times$ wall-clock and $2.27\times$ steady-state speedup over BF16, and $1.54\times$ steady-state over \texttt{NOVA-KV}, with $R_{\mathrm{win}} = 989.3\pm 6.6$ tok/s.

\paragraph{Warm prefixes and matched-load serving.}
When the radix cache is enabled (\tabref{tab:sglang_5method_app}, bottom; \figref{fig:theory_speed}(b)), BF16 and FP8 reuse the full prompt prefix ($\max t_i^{\mathrm{first}} = 0.50$~s and $0.96$~s), so all four throughput definitions agree within $2.2\%$.
Because packed pools currently bypass BF16 radix-tree sharing, they still incur staggered re-prefill ($51.5$--$74.9$~s TTFT, including $74.91$~s for \method{}).
As a result, \method{}'s warm-pass $R_{\mathrm{sum}} = 620.8$ tok/s ($1.40\times$ BF16) falls between its warm-pass $R_{\mathrm{wall}} = 464.7$ tok/s ($1.06\times$ BF16, $1.23\times$ NOVA-KV) and $R_{\mathrm{srv}} = 983.1$ tok/s ($2.26\times$ BF16).
This warm-prefix penalty reflects an engineering limit of our current two-tier SGLang fork rather than a fundamental obstacle, since page-aligned chunked flushes support radix reuse.

Under matched-load cold prefill (\tabref{tab:cold_rps_lbv2_app}, \tabref{tab:w6_matched_serving_app}), FP8 and packed \texttt{OSCAR} stay faster overall, tracing out the accuracy--speed Pareto frontier: \texttt{OSCAR} loses $8.5$ live and $10.5$ simulator RULER points on \texttt{Qwen3-8B} and collapses on \texttt{GPT-OSS-20B}.
Among accurate 2-bit caches, \method{} outperforms both \texttt{NOVA-KV} and BF16 across all decode-heavy ($512$-token output) settings.

\paragraph{Encoder table footprint.}
For $J{=}2$ and $d{=}128$, the fused encoder stores $13$ BF16 $d{\times}d$ matrices per KV head ($\mB_j, \mW_j, \mR, \mE_j, \mE_j^\top, \mH_{jk}$), totaling $416$~KiB per head: $117$~MiB across \texttt{Qwen3-8B}'s $288$ heads and $208$~MiB across \texttt{Qwen3-32B}'s $512$ heads, under $0.2\%$ of one H200.
For larger head dimensions ($d{>}128$, such as $d{=}256$ or MLA $d{=}576$), resident Gram blocks $\mH_{jk}$ exceed per-SM SRAM ($228$~KB on H200), so Rank-1 kernels can instead stream single $2d$-byte columns from the $50$~MB L2 cache.

\paragraph{Live 32K RULER-13 inside SGLang.}
\Tabref{tab:sglang_ruler13_app} reports full 13-task 32K RULER accuracy ($n{=}1{,}300$ items, $100$ per task, greedy decoding at temperature $0.0$, FlashAttention-3~\citep{shah2024flashattention3} prefill, Triton decode, radix cache disabled) inside the same packed SGLang server as \tabref{tab:serving_main}, with a $64$-token sink, $256$-token recent window, and flush interval $8$.
Three numbers confirm simulator-to-server parity: packed \method{} (fused WGMMA Rank-1, direct sign scoring, per-layer OSCAR $R_v$ INT2 values) reaches $90.39\%$; the \tabref{tab:qwen3_controlled} simulator (per-head $T_V$, $16/128/128$ window) hits $90.46\%$; and the exact matched-protocol simulator (per-layer $R_v$, clip $0.92$, $64/256/8$ window) hits $89.77\%$ ($97.28\%$ NIAH-8, $77.75\%$ Non-NIAH-5).
Live packed SGLang statistically matches this simulator ($\Delta{=}+0.62$, $95\%$ CI $[-0.26,+1.49]$, $\Pr{=}0.915$; NIAH-8 $+0.47$, $[-0.50,+1.50]$), confirming zero hidden loss from WGMMA packing or direct sign scoring.
NOVA-KV similarly tracks its simulator within $0.01$ points ($90.05\%$ vs.\ $90.06\%$), and BF16 within $0.28$ points ($91.84\%$ vs.\ $92.12\%$).

Compared with packed baselines and live FP8, \method{} shows no statistically significant gap to NOVA-KV ($+0.34$, CI $[-0.68,+1.36]$, $\Pr{=}0.739$) or to uncalibrated live FP8 ($-0.22$ points, $95\%$ CI $[-1.32,+0.86]$, $\Pr(\Delta{>}0){=}0.343$; $+0.47$ on NIAH-8).
It beats packed \texttt{OSCAR} by $+8.53$ points (CI $[+6.88,+10.21]$, $\Pr{=}1.000$), driven largely by \texttt{mk3} ($94\%$ vs.\ $37\%$), and trails BF16 by $1.46$ points (CI $[-2.33,-0.64]$).
Inspecting all $10$ live FP8 \texttt{mk3} errors explains why FP8 drops from $99\%$ simulated ($92.04\%$ RULER-13) to $90\%$ live ($90.61\%$): every failure outputs a valid but wrong UUID because SGLang's \texttt{--kv-cache-dtype fp8\_e4m3} uses an uncalibrated static scale of $1.0$ without a BF16 sink or recent window.
A complementary sampled live SGLang check on 32K NIAH ($200{\times}3$ samples, temperature $0.6$, top-$p$ $0.95$, top-$k$ $20$) likewise reached $95.5\pm 2.6\%$ ($95\%$ CI $[92.67, 97.83]$), compared with $98.2\pm 1.8\%$ ($[96.17, 99.67]$) for BF16.

\begin{table}[htbp]
\centering
\caption{\textbf{Standalone \texttt{Qwen3-8B} encoder timings ($36$ layers, $J{=}2$, one H200 NVL):} WGMMA accelerates \texttt{h3}+Rank-1 by $26.4\times$ on 8K prefill and $18.2\times$ on flush.
Top block: pre-Rank-1 schedules (\texttt{h6}/\texttt{h3}, $n_{\mathrm{sw}}\in\{6,3\}$, speedups vs.\ pre-Rank-1 PyTorch).
Bottom block: fused \texttt{h3}+Rank-1 ($2\times 8$ single-sign flips, \secref{sec:sys_whitening}; speedups vs.\ PyTorch \texttt{h3}+Rank-1).
Flush $N{=}256$ benchmarks a 256-token batched flush (e.g., $B{=}32$ at SGLang stride $F{=}8$, or $B{=}2$ at simulator stride $F{=}128$). \textbf{Bold}: fastest fused \texttt{h3}+Rank-1 kernel per column.}
\label{tab:acc_gqa_app}
\begin{tabular}{lcccccc}
\toprule
& \multicolumn{2}{c}{Prefill, $N{=}4096$} & \multicolumn{2}{c}{Prefill, $N{=}8192$} & \multicolumn{2}{c}{Flush, $N{=}256$} \\
\cmidrule(lr){2-3}\cmidrule(lr){4-5}\cmidrule(lr){6-7}
Encoder & ms ($\downarrow$) & speedup ($\uparrow$) & ms ($\downarrow$) & speedup ($\uparrow$) & ms ($\downarrow$) & speedup ($\uparrow$) \\
\midrule
PyTorch (ours, pre-Rank-1) & 203.3 & $1.00\times$ & 406.3 & $1.00\times$ & 11.65 & $1.00\times$ \\
Triton, \texttt{h6} (ours, pre-Rank-1) & 46.4 & $4.39\times$ & 91.7 & $4.43\times$ & 2.91 & $4.00\times$ \\
Triton, \texttt{h3} (ours, pre-Rank-1) & 29.3 & $6.94\times$ & 58.2 & $6.98\times$ & 1.87 & $6.24\times$ \\
WGMMA, \texttt{h6} (ours, pre-Rank-1) & 21.6 & $9.41\times$ & 41.5 & $9.79\times$ & 1.62 & $7.21\times$ \\
WGMMA, \texttt{h3} (ours, pre-Rank-1) & 14.4 & $14.1\times$ & 27.1 & $15.0\times$ & 1.11 & $10.5\times$ \\
\midrule
PyTorch, \texttt{h3}+Rank-1 (ours, ref.) & 800.6 & $1.00\times$ & 1603.9 & $1.00\times$ & 45.48 & $1.00\times$ \\
Triton, \texttt{h3}+Rank-1 (ours) & 35.9 & $22.3\times$ & 70.7 & $22.7\times$ & \textbf{2.24} & $\mathbf{20.3\times}$ \\
WGMMA, \texttt{h3}+Rank-1 (ours) & \textbf{31.8} & $\mathbf{25.2\times}$ & \textbf{60.7} & $\mathbf{26.4\times}$ & 2.50 & $18.2\times$ \\
\bottomrule
\end{tabular}
\end{table}

\begin{table}[htbp]
\centering
\caption{\textbf{H200 NVL SGLang max-batch serving of \texttt{Qwen3-8B}} (solo GPU, static memory fraction $0.68$, $N{=}1{,}024$ generated tokens, \texttt{ignore\_eos}, $0$ retractions; fused WGMMA Rank-1 encoder for \method{}).
We report strict wall-clock generation throughput $R_{\mathrm{wall}} = BN/T_{\mathrm{wall}}$, NOVA-KV's sum-of-per-request decode rate $R_{\mathrm{sum}} = \sum_{i=1}^B N/(t_i^{\mathrm{end}}-t_i^{\mathrm{first}})$, post-prefill window rate $R_{\mathrm{win}} = BN/(T_{\mathrm{wall}}-\max_i t_i^{\mathrm{first}})$, and SGLang's server-reported steady-state decode rate $R_{\mathrm{srv}}$ (all $B$ requests active, zero queue).
\textbf{Top:} symmetric cold-prefill run with radix cache disabled across all five methods (verified with zero prefix-cache hits; NOVA-KV uses its FineWeb bundle; feeds \tabref{tab:serving_main}).
A three-repeat 32K stability check gives $366.0\pm 0.9$ $R_{\mathrm{wall}}$ and $982.5\pm 3.6$ $R_{\mathrm{srv}}$ for \method{}, vs.\ $272.2\pm 2.8$ / $432.5\pm 3.7$ (BF16) and $318.5\pm 1.9$ / $635.9\pm 3.5$ (\texttt{NOVA-KV}); $60/60$ runtime gates passed.
\textbf{Bottom:} warm-prefix-pass sweep with radix cache enabled (matches \figref{fig:theory_speed}(b); BF16/FP8 reuse full prompts while packed pools still incur staggered re-prefill).
\textbf{Bold}: best capacity or throughput per column.}
\label{tab:sglang_5method_app}
\resizebox{\textwidth}{!}{%
\begin{tabular}{lccccccc}
\toprule
Cold Max-$B$ (no radix cache) & Pool Tokens (Ratio $\uparrow$) & Max $B$ (32K) & 8K $R_{\mathrm{wall}}$ / $R_{\mathrm{srv}}$ ($\uparrow$) & 32K $R_{\mathrm{wall}}$ ($\uparrow$) & 32K $R_{\mathrm{sum}}$ ($\uparrow$) & 32K $R_{\mathrm{win}}$ / $R_{\mathrm{srv}}$ ($\uparrow$) & 32K $t_{\max}^{\mathrm{first}}$ / $T_{\mathrm{wall}}$ (s) \\
\midrule
BF16 (uncompressed) & 577,125 ($1.00\times$) & 17 & 1,318.6 / 1,880.3\,($B{=}62$) & 275.0 & 350.2 & 440.7 / 436.8 & 23.80 / 63.3 \\
FP8 (E4M3) & 1,154,250 ($2.00\times$) & 34 & 1,352.3 / 1,905.7 & 313.1 & 399.8 & 512.1 / 505.4 & 43.20 / 111.2 \\
\midrule
\texttt{OSCAR} (packed) & 3,688,776 ($6.39\times$) & \textbf{64} & \textbf{1,599.6} / 2,532.2 & \textbf{387.9} & 553.8 & 815.9 / 807.9 & 88.63 / 169.0 \\
\texttt{NOVA-KV} (packed, FineWeb) & 3,688,776 ($6.39\times$) & \textbf{64} & 1,203.2 / 1,802.5 & 320.4 & 450.0 & 647.8 / 640.0 & 103.36 / 204.5 \\
\method{} (packed, ours) & \textbf{3,987,864} ($\mathbf{6.91\times}$) & \textbf{64} & 1,539.4 / \textbf{2,614.1} & 366.6 & \textbf{585.5} & \textbf{993.9} / \textbf{985.5} & 112.85 / 178.8 \\
\bottomrule
\end{tabular}}

\vspace{3pt}
\resizebox{\textwidth}{!}{%
\begin{tabular}{lccccc}
\toprule
Warm-Prefix Sweep (radix on) & 8K $B{=}32$/Max $R_{\mathrm{sum}}$ ($\uparrow$) & 32K $B{=}32$/Max $R_{\mathrm{sum}}$ ($\uparrow$) & 32K Max $R_{\mathrm{wall}}$ ($\uparrow$) & 32K Max $R_{\mathrm{win}}$ / $R_{\mathrm{srv}}$ ($\uparrow$) & 32K Max $t_{\max}^{\mathrm{first}}$ / $T_{\mathrm{wall}}$ (s) \\
\midrule
BF16 (uncompressed) & 1,419.8 / 1,966.3\,($B{=}62$) & -- / 443.5\,($B{=}17$) & 436.8 & 442.4 / 435.7 & 0.50 / 39.9 \\
FP8 (E4M3) & 1,688.7 / 1,976.9 & 509.1 / 517.2\,($B{=}34$) & \textbf{508.3} & 515.5 / 506.4 & 0.96 / 68.5 \\
\midrule
\texttt{OSCAR} (packed) & \textbf{2,055.3} / 2,355.4 & 493.4 / 598.3 & 497.0 & 815.8 / 807.8 & 51.52 / 131.9 \\
\texttt{NOVA-KV} (packed) & 1,455.8 / 1,688.5 & 402.2 / 447.2 & 378.8 & 585.2 / 576.9 & 61.04 / 173.0 \\
\method{} (packed, ours) & 1,875.0 / \textbf{2,519.0} & \textbf{567.7} / \textbf{620.8} & 464.7 & \textbf{991.4} / \textbf{983.1} & 74.91 / 141.0 \\
\bottomrule
\end{tabular}}
\end{table}

\begin{table}[htbp]
\centering
\caption{\textbf{Matched-load cold RPS and \texttt{LongBench-v2} on \texttt{Qwen3-8B}.}
\textbf{Left:} Cold-prefill end-to-end RPS ($\uparrow$, req/s; wall time in parentheses; columns show prompt/output length and batch size $B$) on solo H200 \texttt{Qwen3-8B} without prefix caching (memory fraction $0.68$; \method{} uses fused WGMMA Rank-1 encoding).
\textbf{Right:} \texttt{Qwen3-8B} \texttt{LongBench-v2}~\citep{bai2025longbenchv2} ($\le 31.5\mathrm{K}$, $n{=}114$) accuracy ($\uparrow$, \%).
\textbf{Bold}: best $\sim 2$-bit (left) or compressed (right) entry.}
\label{tab:cold_rps_lbv2_app}
\resizebox{\textwidth}{!}{%
\begin{tabular}{lcccc@{\qquad}lc}
\toprule
SGLang Method (Cold Prefill) & 8K/128 ($B{=}32$, $\uparrow$) & 8K/1024 ($B{=}32$, $\uparrow$) & 32K/128 ($B{=}16$, $\uparrow$) & 32K/1024 ($B{=}16$, $\uparrow$) & \texttt{LongBench-v2} Variant & Acc.\ ($\uparrow$, Correct/114) \\
\midrule
FP8 (E4M3) & 3.264 (9.80s) & 1.194 (26.80s) & 0.659 (24.27s) & 0.309 (51.84s) & BF16 (uncompressed) & 43.86\% (50/114) \\
\texttt{OSCAR} (packed) & \textbf{3.248} (9.85s) & \textbf{1.356} (23.59s) & \textbf{0.636} (25.14s) & \textbf{0.349} (45.80s) & WUSH 2-bit K + QuEST-2 V & 37.72\% (43/114) \\
\texttt{NOVA-KV} (packed) & 2.686 (11.91s) & 1.036 (30.88s) & 0.525 (30.46s) & 0.250 (63.91s) & \method{} 2-bit K ($\mA_0$) + QuEST-2 V & 43.86\% (50/114) \\
\method{} (packed pool, ours) & 2.829 (11.31s) & 1.277 (25.06s) & 0.510 (31.38s) & 0.316 (50.67s) & \method{} 2-bit K ($\mA_1$) + QuEST-2 V & 44.74\% (51/114) \\
 & & & & & \method{} 2-bit K (per-head, ours) + QuEST-2 V & 44.74\% (51/114) \\
 & & & & & WUSH 3-bit K + QuEST-2 V & 42.11\% (48/114) \\
 & & & & & WUSH 3-bit K + QuEST-3 V & 40.35\% (46/114) \\
 & & & & & \method{} 2-bit K + QuEST-3 V (ours) & \textbf{46.49\%} (53/114) \\
\bottomrule
\end{tabular}}
\end{table}

\begin{table}[htbp]
\centering
\caption{\textbf{Matched-load cold-prefill H200 SGLang serving ($3$ repeats, mean $\pm$ std)} with radix prefix caching disabled across all five methods (\texttt{Qwen3-8B}, static memory fraction $0.68$, distinct random prompts, fused WGMMA encoder for \method{}; columns show prompt/output length and batch size $B$).
Across all $512$-output-token decode-heavy cells, \method{} outperforms BF16 and NOVA-KV in both TPOT ($\downarrow$) and throughput ($\uparrow$), while FP8 and packed \texttt{OSCAR} remain faster under matched load (at lower \texttt{OSCAR} accuracy, \tabref{tab:qwen3_controlled}).
\textbf{Bold}: best overall per metric.}
\label{tab:w6_matched_serving_app}
\resizebox{\textwidth}{!}{%
\begin{tabular}{lccccc}
\toprule
Method & 8K/128 ($B{=}16$) & 8K/512 ($B{=}16$) & 32K/64 ($B{=}8$) & 32K/512 ($B{=}8$) & 32K/512 ($B{=}16$) \\
\midrule
\multicolumn{6}{l}{\textit{Time to First Token (TTFT, s $\downarrow$)}} \\
BF16 & \textbf{2.06$\pm$0.01} & 2.04$\pm$0.00 & 6.33$\pm$0.01 & 6.32$\pm$0.02 & 11.89$\pm$0.00 \\
FP8 & 2.33$\pm$0.29 & \textbf{1.99$\pm$0.00} & \textbf{5.75$\pm$0.01} & \textbf{5.75$\pm$0.00} & \textbf{10.83$\pm$0.01} \\
\texttt{OSCAR} & 2.12$\pm$0.01 & 2.13$\pm$0.05 & 6.35$\pm$0.23 & 6.22$\pm$0.01 & 11.75$\pm$0.01 \\
\texttt{NOVA-KV} & 2.63$\pm$0.09 & 2.68$\pm$0.10 & 7.51$\pm$0.15 & 7.33$\pm$0.01 & 13.74$\pm$0.02 \\
\method{} (ours) & 2.67$\pm$0.24 & 2.50$\pm$0.00 & 7.98$\pm$0.02 & 7.99$\pm$0.03 & 15.02$\pm$0.01 \\
\midrule
\multicolumn{6}{l}{\textit{Time Per Output Token (TPOT, ms $\downarrow$) and End-to-End Generation Throughput (tok/s $\uparrow$)}} \\
BF16 & 27.81$\pm$0.08 / 365.3 & 17.30$\pm$0.00 / 751.9 & 98.80$\pm$0.13 / 40.7 & 30.86$\pm$0.03 / 185.3 & 58.14$\pm$0.08 / 196.8 \\
FP8 & 25.88$\pm$0.02 / 364.5 & 15.56$\pm$0.03 / 822.9 & \textbf{88.90$\pm$0.16 / 45.1} & 27.05$\pm$0.03 / 209.2 & 49.16$\pm$0.08 / 227.7 \\
\texttt{OSCAR} & \textbf{25.24$\pm$0.01 / 383.8} & \textbf{14.32$\pm$0.05 / 865.7} & 91.58$\pm$0.12 / 42.2 & \textbf{24.60$\pm$0.01 / 217.8} & \textbf{43.17$\pm$0.01 / 242.1} \\
\texttt{NOVA-KV} & 29.51$\pm$0.01 / 320.3 & 17.31$\pm$0.02 / 709.8 & 110.03$\pm$0.07 / 35.4 & 33.34$\pm$0.06 / 168.0 & 60.41$\pm$0.14 / 183.5 \\
\method{} (ours) & 28.29$\pm$1.00 / 326.4 & 15.11$\pm$0.03 / 800.1 & 116.64$\pm$3.60 / 33.4 & 26.56$\pm$0.01 / 189.8 & 47.02$\pm$0.02 / 209.7 \\
\bottomrule
\end{tabular}}
\end{table}

\begin{table}[htbp]
\centering
\caption{\textbf{Full end-to-end live SGLang 32K RULER-13 on \texttt{Qwen3-8B}} ($n{=}1{,}300$ items, $100$/task, greedy decoding, exact \tabref{tab:serving_main} server: FlashAttention-3 prefill, Triton decode, no radix cache, memory fraction $0.68$; compressed pools share sink $64$ / recent $256$ / flush $8$).
\method{} runs fused WGMMA Rank-1 encoding, direct sign scoring, and OSCAR INT2 values; \texttt{NOVA-KV} runs its exported \tabref{tab:qwen3_controlled} FineWeb-Edu 32K VQ-2 bundle.
\textbf{Top:} per-task accuracy (\%, $\uparrow$).
\textbf{Bottom:} live vs.\ \tabref{tab:qwen3_controlled} simulator 13-task scores (Clipped INT2 ($T_V$) / \texttt{OSCAR-V} row for \method{}) and paired $10{,}000$-resample bootstrap $\Delta$ (\method{} minus baseline, seed $42$), plus an exact matched-protocol \method{} simulator row with OSCAR value rotation $R_v$ and $64/256/8$.
\textbf{Bold}: best $\sim 2$-bit entry per column (and $\Delta$ excluding zero); \underline{underline}: $\sim 2$-bit entry whose $95\%$ CI vs.\ best includes zero (checked on NIAH-8 and RULER-13).}
\label{tab:sglang_ruler13_app}
\resizebox{\textwidth}{!}{%
\begin{tabular}{lccccccccccccc}
\toprule
Method (live SGLang) & \texttt{s1} & \texttt{s2} & \texttt{s3} & \texttt{mk1} & \texttt{mk2} & \texttt{mk3} & \texttt{mv} & \texttt{mq} & \texttt{vt} & \texttt{cwe} & \texttt{fwe} & \texttt{qa\_1} & \texttt{qa\_2} \\
\midrule
BF16 & 100 & 100 & 100 & 99 & 96 & 99 & 97.75 & 99.50 & 99.8 & 83.6 & 84.3 & 78.0 & 57.0 \\
FP8 (E4M3) & 100 & 100 & 100 & 98 & 93 & 90 & 98.50 & 98.75 & 99.6 & 82.4 & 85.7 & 78.0 & 54.0 \\
\midrule
\texttt{OSCAR} (packed) & \textbf{100} & 99 & 98 & 95 & 79 & 37 & \textbf{96.75} & 97.25 & 95.0 & 71.9 & \textbf{85.3} & 59.0 & 51.0 \\
\texttt{NOVA-KV} (packed) & \textbf{100} & \textbf{100} & \textbf{100} & 97 & 92 & \textbf{94} & 95.75 & \textbf{99.50} & \textbf{99.0} & \textbf{83.4} & 84.0 & 71.0 & 55.0 \\
\method{} (packed, ours) & \textbf{100} & \textbf{100} & \textbf{100} & \textbf{99} & \textbf{93} & \textbf{94} & \textbf{96.75} & 99.25 & \textbf{99.0} & 80.4 & 82.7 & \textbf{72.0} & \textbf{59.0} \\
\midrule
\method{} (sim., matched $R_v$ $64/256/8$) & 100 & 100 & 99 & 98 & 95 & 90 & 97.25 & 99.00 & 99.0 & 79.1 & 83.7 & 72.0 & 55.0 \\
\bottomrule
\end{tabular}}

\vspace{3pt}
\resizebox{\textwidth}{!}{%
\begin{tabular}{lccccccc}
\toprule
Method (live SGLang) & NIAH-8 ($\uparrow$) & Non-NIAH-5 ($\uparrow$) & Live RULER-13 ($\uparrow$) & Sim.\ RULER-13 & $\Delta$ RULER-13 ($95\%$ CI) & $\Pr(\Delta{>}0)$ & $\Delta$ NIAH-8 ($95\%$ CI) \\
\midrule
BF16 & 98.91 & 80.55 & 91.84 & 92.12 & $\mathbf{-1.46}$ ($[-2.33, -0.64]$) & 0.000 & $\mathbf{-1.16}$ ($[-2.09, -0.31]$) \\
FP8 (E4M3) & 97.28 & 79.93 & 90.61 & 92.04 & $-0.22$ ($[-1.32, +0.86]$) & 0.343 & $+0.47$ ($[-0.62, +1.56]$) \\
\midrule
\texttt{OSCAR} (packed) & 87.75 & 72.45 & 81.86 & 80.27 & $\mathbf{+8.53}$ ($[+6.88, +10.21]$) & 1.000 & $\mathbf{+10.00}$ ($[+7.81, +12.28]$) \\
\texttt{NOVA-KV} (packed) & \underline{97.28} & 78.48 & \underline{90.05} & 90.06 & $+0.34$ ($[-0.68, +1.36]$) & 0.739 & $+0.47$ ($[-0.59, +1.59]$) \\
\method{} (packed, ours) & \textbf{97.75} & \textbf{78.61} & \textbf{90.39} & 90.46 & -- & -- & -- \\
\midrule
\method{} (sim., matched $R_v$ $64/256/8$) & 97.28 & 77.75 & -- & 89.77 & $+0.62$ ($[-0.26, +1.49]$) & 0.915 & $+0.47$ ($[-0.50, +1.50]$) \\
\bottomrule
\end{tabular}}
\end{table}

\FloatBarrier
\subsection{Cross-Architecture and Long-Context Validation}
\label{app:cross_arch_details}

This subsection gives full breakdowns on four additional architectures (\texttt{GPT-OSS-20B}, \texttt{Qwen3-32B}, \texttt{DeepSeek-R1-Distill-Llama-8B}, and \texttt{DeepSeek-V2-Lite-Chat}) together with the YaRN-extended 2K reference (Tables~\ref{tab:multi_arch}--\ref{tab:lowbit_145_app}).

\paragraph{\texttt{GPT-OSS-20B}.}
In Tables~\ref{tab:multi_arch} and~\ref{tab:gptoss_raw_app}, normalized-digit scoring strips grouping separators before substring matching.
The main \method{} row uses strict sequence-disjoint $24/8$ calibration with $\valpha$ frozen on $\gD_{\mathrm{fit}}$ ($96/96$ heads selecting $\mA_1$).
Under stricter raw exact match, \method{} leads NOVA-KV at 16K ($67.5\%$ vs.\ $62.4\%$) and 32K ($69.5\%$ vs.\ $63.2\%$), and trails slightly at 8K ($68.9\%$ vs.\ $73.4\%$) and 64K ($58.2\%$ vs.\ $61.2\%$).
At 64K, both 2-bit caches fall well below BF16 ($93.3\%$ normalized, $82.0\%$ raw) because narrow $d{=}64$ heads spread half the per-head bit budget of $d{=}128$ across twice as many distractors.
Relative to its $\mA_0$ ablation, \method{} reaches $69.5\pm 4.6\%$ on raw 32K NIAH (within noise of $\mA_0$'s $68.6\pm 4.8\%$) while keeping MATH-500 flat ($88.9\%$ vs.\ $90.3\%$); across reasoning and coding, it hits $80.0\pm 3.7\%$ on HumanEval and $66.4\pm 6.7\%$ on LiveCodeBench (above BF16's $61.8\%$ and NOVA-KV's $61.7\%$).

\textit{Window-matched baselines:} adding pre-RoPE centering and the $64/256$ window raises OSCAR's 8K NIAH from $1.9\%$ to $41.3\%$, though it still drops to $26.0\%$ at 32K ($60.7$ points below \method{}).
Giving WUSH-KV (\texttt{QuEST-2}) and 3-bit TurboQuant the exact same $64/256$ BF16 window brings 32K normalized NIAH only to $27.0\%$ and $70.0\%$, leaving 2-bit \method{} $11$--$17$ points ahead of 3-bit TurboQuant and $18$--$69$ points ahead of 2-bit WUSH-KV across 8K--64K.

\paragraph{\texttt{Qwen3-32B} and \texttt{DeepSeek-R1-Distill-Llama-8B}.}
On \texttt{Qwen3-32B} (\tabref{tab:qwen3_32b_app}), both \method{} variants beat every baseline and nearly saturate 32K NIAH-8 against BF16's $99.84\%$ ceiling ($99.72\%$ for $\mA_0$ and $99.56\%$ for strict sequence-disjoint per-head selection, matching the pooled token-split control's $99.66\%$ and $6.3614$ 32K PPL within noise).
As in \tabref{tab:ablation_logits}, $\mA_0$ achieves slightly lower WikiText-2 PPL ($6.3322$ vs.\ $6.3610$).

On \texttt{DeepSeek-R1-Distill-Llama-8B} (\tabref{tab:deepseek_r1_llama_app}, \tabref{tab:llama_calib_length}), \method{} avoids NOVA-KV's collapse after short $48{\times}4$K calibration: at 32K NIAH-8, per-head selection reaches $86.03\%$ and $\mA_0$ reaches $87.28\%$, compared with $0.63\%$ for NOVA-KV.
In the same run, per-head selection lowers 32K PPL from $10.7490$ to $10.7154$, while $\mA_0$ edges it out on NIAH-8 under $8\times$ length extrapolation.
The $6{\times}32$K split matches the token count of $48{\times}4$K ($196{,}608$ tokens total, $4$ fit and $2$ selection documents, $21\times$ smaller than \texttt{Qwen3-8B}'s $96/32$ split).
With only two selection documents, fitting $\mN(\mA_0)$ and choosing per head overfits slightly relative to the regularized $\mA_0$ fallback ($90.81\%$ vs.\ $93.56\%$ at 16K and $86.81\%$ vs.\ $87.84\%$ at 32K). Both \method{} variants still stay far ahead of NOVA-KV ($86.63\%$ / $75.72\%$) and WUSH-KV ($41.34\%$ / $34.97\%$), while trailing BF16's $95.88\%$.

\paragraph{Takeaway, MLA, and YaRN reference.}
Across all tested models, error-aware calibration pays off reliably when the calibration split is large enough and anisotropic error leaves headroom, as on \texttt{Qwen3-8B} RULER-13 ($96/32$), \texttt{DeepSeek-V2-Lite} MLA, and unmixed scalar INT2.
When the selection split is tiny ($4/2$ documents) or the benchmark is already near ceiling ($99.7\%$ on \texttt{Qwen3-32B} NIAH-8), $\mA_0$ is the safer regularized choice.
Finally, \tabref{tab:deepseek_v2_lite_app} evaluates shared Multi-Head Latent Attention (MLA) latents ($d{=}576$) using the eager PyTorch reference without a fused kernel, and \tabref{tab:lowbit_145_app} gives the YaRN $\times 4$ 2K perplexity reference (verifying compatibility under YaRN RoPE scaling).

\begin{table}[htbp]
\centering
\caption{\textbf{\texttt{GPT-OSS-20B} in packed SGLang} ($12$ full-attention layers, $d{=}64$, BF16 prefix $64$ / recent $256$).
Left: RULER NIAH ($\uparrow$, \%; $200\times 3$, normalized digits: case-insensitive substring match after stripping digit-group separators such as commas/spaces; raw exact match in \tabref{tab:gptoss_raw_app}).
Right: reasoning/coding ($5$ rollouts up to 32K, $\uparrow$, \%; temperature $1.0$, top-$p$ $1.0$) on MATH-500 ($n{=}500$)~\citep{lightman2023lets}, AIME25 ($n{=}30$)~\citep{aime2025}, GPQA ($n{=}198$)~\citep{rein2024gpqa}, HumanEval (HE, $n{=}164$)~\citep{chen2021humaneval}, and LiveCodeBench (LCB, $n{=}131$)~\citep{jain2024livecodebench}.
Means $\pm$ $95\%$ bootstrap CIs ($10{,}000$ resamples).
OSCAR omits centering; WUSH-KV and TurboQuant are reported both without a window (full suite) and with the exact matched $64/256$ BF16 window on RULER NIAH.
The main \method{} row uses strict sequence-disjoint $24/8$ calibration (frozen $\valpha$, $96/96$ heads choosing $\mA_1$).
\textbf{Bold}: best $\sim 2$-bit compressed method.}
\label{tab:multi_arch}
\resizebox{\textwidth}{!}{%
\begin{tabular}{@{}llccccccccc@{}}
\toprule
& & \multicolumn{4}{c}{RULER NIAH (normalized digits, $200\times 3$, $\uparrow$, \%)} & \multicolumn{5}{c}{Reasoning and coding ($5$ rollouts, max $32$K, $\uparrow$, \%)} \\
\cmidrule(lr){3-6}\cmidrule(lr){7-11}
Method & K / V \bpe & 8K & 16K & 32K & 64K & MATH & AIME & GPQA & HE & LCB \\
\midrule
BF16 (packed) & 16.0 / 16.0 & 96.2$\pm$1.8 & 95.9$\pm$1.9 & 95.5$\pm$2.0 & 93.3$\pm$2.5 & 89.2$\pm$2.0 & 69.3$\pm$12.0 & 63.0$\pm$5.3 & 83.5$\pm$3.1 & 61.8$\pm$6.8 \\
FP8 (packed) & 8.0 / 8.0 & 95.8$\pm$1.9 & 96.0$\pm$1.9 & 94.8$\pm$2.1 & 92.4$\pm$2.7 & 89.8$\pm$2.0 & 72.0$\pm$13.0 & 62.7$\pm$5.4 & 85.5$\pm$3.3 & 61.5$\pm$6.8 \\
\midrule
NOVA-KV (VQ-2 / INT2) & 2.25 / 2.50 & 92.4$\pm$2.6 & 82.7$\pm$4.1 & 76.0$\pm$4.4 & 69.5$\pm$5.0 & 88.5$\pm$2.1 & 68.0$\pm$12.3 & 62.3$\pm$5.3 & \textbf{81.0}$\pm$3.2 & 61.7$\pm$6.9 \\
\method{} ($J{=}2$, $\mA_0$, packed) & 2.25 / 2.50 & -- & -- & 86.6$\pm$3.5 & -- & \textbf{90.3}$\pm$2.0 & -- & -- & -- & -- \\
\method{} ($J{=}2$ / INT2, ours) & 2.25 / 2.50 & \textbf{94.4}$\pm$2.3 & \textbf{90.4}$\pm$3.0 & \textbf{86.7}$\pm$3.4 & \textbf{69.7}$\pm$5.0 & 88.9$\pm$2.1 & \textbf{69.3}$\pm$12.7 & \textbf{63.8}$\pm$5.3 & 80.0$\pm$3.7 & \textbf{66.4}$\pm$6.7 \\
OSCAR (packed INT2, uncentered) & 2.50 / 2.50 & 1.9$\pm$1.4 & 0.1$\pm$0.1 & 0.0$\pm$0.0 & 0.0$\pm$0.0 & 35.4$\pm$3.3 & 0.0$\pm$0.0 & 17.9$\pm$2.5 & 0.7$\pm$0.7 & 0.0$\pm$0.0 \\
\midrule
OSCAR (sim, centered 64/256) & 2.50 / 2.50 & 41.3$\pm$5.2 & 29.5$\pm$4.5 & 26.0$\pm$4.7 & -- & -- & -- & -- & -- & -- \\
WUSH-KV (sim, QuEST-2, 64/256) & 2.25 / 2.25 & 76.2$\pm$4.7 & 64.8$\pm$5.4 & 27.0$\pm$4.8 & 0.7$\pm$0.8 & -- & -- & -- & -- & -- \\
TurboQuant (sim, 3-bit, 64/256) & 3.25 / 3.25 & 83.3$\pm$3.7 & 77.0$\pm$4.4 & 70.0$\pm$5.0 & 57.5$\pm$5.5 & -- & -- & -- & -- & -- \\
WUSH-KV (sim, QuEST-2) & 2.25 / 2.25 & 74.5$\pm$4.6 & 60.3$\pm$5.5 & 24.3$\pm$5.0 & 1.0$\pm$1.1 & 76.8$\pm$2.8 & 28.7$\pm$13.7 & 50.5$\pm$5.3 & 79.4$\pm$3.4 & 34.7$\pm$6.8 \\
TurboQuant (sim, 3-bit) & 3.25 / 3.25 & 76.8$\pm$4.0 & 68.6$\pm$4.6 & 65.8$\pm$5.4 & 56.7$\pm$5.3 & 66.2$\pm$2.9 & 15.3$\pm$10.3 & 34.1$\pm$3.9 & 46.8$\pm$3.8 & 19.5$\pm$4.9 \\
\bottomrule
\end{tabular}%
}
\end{table}

\begin{table}[htbp]
\centering
\caption{\textbf{Normalized vs.\ raw exact-match NIAH on \texttt{GPT-OSS-20B} ($200\times 3$):} \method{} leads 16K--32K under both scoring modes.
OSCAR (packed INT2) uses uncentered scalar INT2 on NOVA's precomputed QQT/SST key/value rotations (mean carries $6.17\times$ key variance); WUSH-KV and TurboQuant include both no-window simulations from \tabref{tab:multi_arch} and matched $64/256$ BF16-window evaluations.
\textbf{Bold}: best $\sim 2$-bit compressed entry per scoring mode.}
\label{tab:gptoss_raw_app}
\resizebox{0.8\textwidth}{!}{%
\begin{tabular}{llcccc}
\toprule
Method & Scoring & 8K ($\uparrow$) & 16K ($\uparrow$) & 32K ($\uparrow$) & 64K ($\uparrow$) \\
\midrule
BF16 (packed) & normalized digits & 96.2$\pm$1.8 & 95.9$\pm$1.9 & 95.5$\pm$2.0 & 93.3$\pm$2.5 \\
FP8 (packed) & normalized digits & 95.8$\pm$1.9 & 96.0$\pm$1.9 & 94.8$\pm$2.1 & 92.4$\pm$2.7 \\
NOVA-KV (VQ-2 / INT2) & normalized digits & 92.4$\pm$2.6 & 82.7$\pm$4.1 & 76.0$\pm$4.4 & 69.5$\pm$5.0 \\
\method{} ($J{=}2$, $\mA_0$, packed) & normalized digits & -- & -- & 86.6$\pm$3.5 & -- \\
\method{} ($J{=}2$ / INT2, ours) & normalized digits & \textbf{94.4}$\pm$2.3 & \textbf{90.4}$\pm$3.0 & \textbf{86.7}$\pm$3.4 & \textbf{69.7}$\pm$5.0 \\
OSCAR (packed INT2) & normalized digits & 1.9$\pm$1.4 & 0.1$\pm$0.1 & 0.0$\pm$0.0 & 0.0$\pm$0.0 \\
OSCAR (sim, centered 64/256) & normalized digits & 41.3$\pm$5.2 & 29.5$\pm$4.5 & 26.0$\pm$4.7 & -- \\
WUSH-KV (sim, QuEST-2, 64/256) & normalized digits & 76.2$\pm$4.7 & 64.8$\pm$5.4 & 27.0$\pm$4.8 & 0.7$\pm$0.8 \\
TurboQuant (sim, 3-bit, 64/256) & normalized digits & 83.3$\pm$3.7 & 77.0$\pm$4.4 & 70.0$\pm$5.0 & 57.5$\pm$5.5 \\
WUSH-KV (sim, QuEST-2) & normalized digits & 74.5$\pm$4.6 & 60.3$\pm$5.5 & 24.3$\pm$5.0 & 1.0$\pm$1.1 \\
TurboQuant (sim, 3-bit) & normalized digits & 76.8$\pm$4.0 & 68.6$\pm$4.6 & 65.8$\pm$5.4 & 56.7$\pm$5.3 \\
\midrule
BF16 (packed) & raw exact & 71.2$\pm$4.8 & 69.8$\pm$4.8 & 76.7$\pm$4.3 & 82.0$\pm$3.8 \\
FP8 (packed) & raw exact & 71.8$\pm$4.7 & 72.8$\pm$4.7 & 76.2$\pm$4.4 & 79.7$\pm$3.9 \\
NOVA-KV (VQ-2 / INT2) & raw exact & \textbf{73.4}$\pm$4.4 & 62.4$\pm$5.1 & 63.2$\pm$4.9 & \textbf{61.2}$\pm$5.1 \\
\method{} ($J{=}2$, $\mA_0$, packed) & raw exact & -- & -- & 68.6$\pm$4.8 & -- \\
\method{} ($J{=}2$ / INT2, ours) & raw exact & 68.9$\pm$4.8 & \textbf{67.5}$\pm$5.0 & \textbf{69.5}$\pm$4.6 & 58.2$\pm$5.2 \\
OSCAR (packed INT2) & raw exact & 1.4$\pm$1.2 & 0.1$\pm$0.1 & 0.0$\pm$0.0 & 0.0$\pm$0.0 \\
OSCAR (sim, centered 64/256) & raw exact & 30.8$\pm$4.8 & 19.1$\pm$4.0 & 20.2$\pm$4.3 & -- \\
WUSH-KV (sim, QuEST-2, 64/256) & raw exact & 55.2$\pm$5.4 & 45.7$\pm$5.3 & 19.0$\pm$4.2 & 0.7$\pm$0.8 \\
TurboQuant (sim, 3-bit, 64/256) & raw exact & 59.3$\pm$5.4 & 52.3$\pm$5.6 & 54.3$\pm$5.2 & 46.0$\pm$5.4 \\
WUSH-KV (sim, QuEST-2) & raw exact & 52.9$\pm$5.1 & 46.7$\pm$5.4 & 20.1$\pm$4.5 & 1.0$\pm$1.1 \\
TurboQuant (sim, 3-bit) & raw exact & 60.5$\pm$4.8 & 53.9$\pm$5.1 & 60.6$\pm$5.4 & 51.0$\pm$5.3 \\
\bottomrule
\end{tabular}%
}
\end{table}

\begin{table}[htbp]
\centering
\caption{\textbf{Larger-scale \texttt{Qwen3-32B} validation:} \method{} reaches $99.56\%$--$99.72\%$ 32K NIAH-8 and lowest two-bit PPL ($64$ GQA layers, $8$ KV heads, $d{=}128$; $32{\times}32\mathrm{K}$ FineWeb-Edu calibration, sink $16$, recent $128$, flush $128$, greedy).
The NOVA INT2 per-head row uses strict sequence-disjoint $24/8$ calibration (frozen $\valpha$, $489/512$ heads pick $\mA_1$; pooled token-split control: $7.6721 / 6.3614 / 99.66\%$); strict-disjoint QuEST-2 PPL matches the token-split row ($7.6730 / 6.3902$ vs.\ $7.6706 / 6.3870$).
\textbf{Bold}: best compressed entry.}
\label{tab:qwen3_32b_app}
\resizebox{0.86\textwidth}{!}{%
\begin{tabular}{llccccc}
\toprule
Method & Values & K / V \bpe & WT-2 2K ($\downarrow$) & WT-2 32K ($\downarrow$) & 32K NIAH-8 ($\uparrow$) & \texttt{mk2} / \texttt{mk3} ($\uparrow$) \\
\midrule
BF16 (reference) & BF16 & 16 / 16 & 7.6163 & 6.2583 & 99.84 & 99.0 / 100.0 \\
\midrule
WUSH-KV (2-bit) & QuEST-2 & 2.125 / 2.125 & 8.0398 & 6.9237 & 70.25 & 32.0 / 5.0 \\
OSCAR (RotationZoo) & INT2 & 2.250 / 2.250 & 7.7848 & 6.5534 & 86.75 & 82.0 / 47.0 \\
TurboQuant 2.5 & QuEST-2 & 2.750 / 2.125 & 7.6912 & 6.4836 & 89.84 & 89.0 / 62.0 \\
NOVA-KV (VQ-2) & QuEST-2 & 2.125 / 2.125 & 7.6969 & 6.4932 & 99.12 & 96.0 / \textbf{100.0} \\
NOVA-KV (VQ-2) & NOVA INT2 & 2.125 / 2.250 & 7.6971 & 6.4515 & 99.53 & 97.0 / \textbf{100.0} \\
\method{} $J{=}2$ ($\mA_0$, ours) & QuEST-2 & 2.125 / 2.125 & 7.6414 & 6.3554 & -- & -- \\
\method{} $J{=}2$ ($\mA_0$, ours) & NOVA INT2 & 2.125 / 2.250 & \textbf{7.6381} & \textbf{6.3322} & \textbf{99.72} & \textbf{98.0} / \textbf{100.0} \\
\method{} $J{=}2$ (per-head, token-split) & QuEST-2 & 2.125 / 2.125 & 7.6706 & 6.3870 & 99.34 & \textbf{98.0} / \textbf{100.0} \\
\method{} $J{=}2$ (per-head, seq.-disjoint) & NOVA INT2 & 2.125 / 2.250 & 7.6708 & 6.3610 & 99.56 & 97.0 / \textbf{100.0} \\
\bottomrule
\end{tabular}}
\end{table}

\begin{table}[htbp]
\centering
\caption{\textbf{\texttt{DeepSeek-R1-Distill-Llama-8B} evaluation:} \method{} achieves $86\%$--$87\%$ 32K NIAH-8 while NOVA-KV collapses to $0.63\%$ ($32$ GQA layers; $48{\times}4096$ FineWeb calibration, sink $16$, recent $128$, flush $128$; $J{=}3$ NIAH not run).
\textbf{Bold}: best compressed entry.}
\label{tab:deepseek_r1_llama_app}
\resizebox{0.88\textwidth}{!}{%
\begin{tabular}{lccccc}
\toprule
Method & K / V \bpe & WT 2K PPL ($\downarrow$) & WT 8K PPL ($\downarrow$) & WT 32K PPL ($\downarrow$) & RULER NIAH-8 (16K / 32K, $\uparrow$) \\
\midrule
BF16 (uncompressed) & 16.0 / 16.0 & 13.0114 & 10.9933 & 10.2108 & 96.78 / 95.88 \\
\midrule
NOVA-KV (VQ-2 + INT2 V) & 2.125 / 2.250 & -- & -- & -- & 66.75 / 0.63 \\
WUSH-KV (2-bit, QuEST-2 V) & 2.125 / 2.125 & 13.4548 & 11.5106 & 11.1613 & 45.00 / 27.25 \\
\method{} ($J{=}2$, $\mA{=}\mI$, ours) & 2.125 / 2.125 & 13.3436 & 11.4701 & 11.0327 & -- / -- \\
\method{} ($J{=}2$, $\mA_0$, ours) & 2.125 / 2.125 & 13.2418 & 11.2955 & 10.7490 & -- / \textbf{87.28} \\
\method{} ($J{=}2$, per-head $\mN(\mA)$, ours) & 2.125 / 2.125 & 13.2270 & 11.2707 & 10.7154 & \textbf{92.31} / 86.03 \\
\midrule
WUSH-KV (3-bit, QuEST-3 V) & 3.125 / 3.125 & 13.1041 & 11.1024 & 10.3493 & -- / -- \\
\method{} ($J{=}3$, per-head $\mN(\mA)$, ours) & 3.117 / 3.125 & \textbf{13.0570} & \textbf{11.0565} & \textbf{10.3325} & -- / -- \\
\bottomrule
\end{tabular}}
\end{table}

\begin{table}[htbp]
\centering
\caption{\textbf{\texttt{Llama-8B} calibration-length check:} \method{} stays above $86\%$ at 32K under both $4$K and $32$K fits ($800$ rows/length, greedy; \method{}/WUSH-KV: QuEST-2 V at $2.125$~\bpe; NOVA-KV: NOVA INT2 V at $2.250$~\bpe).
\textbf{Bold}: best compressed entry.}
\label{tab:llama_calib_length}
\begin{tabular}{llcc}
\toprule
Fit & Method & 16K ($\uparrow$) & 32K ($\uparrow$) \\
\midrule
reference & BF16 & 96.78 & 95.88 \\
\midrule
$48{\times}4096$ & NOVA-KV & 66.75 & 0.63 \\
$48{\times}4096$ & WUSH-KV & 45.00 & 27.25 \\
$48{\times}4096$ & \method{} $J{=}2$ ($\mA_0$, ours) & -- & 87.28 \\
$48{\times}4096$ & \method{} $J{=}2$ (per-head, ours) & 92.31 & 86.03 \\
\midrule
$6{\times}32768$ & NOVA-KV & 86.63 & 75.72 \\
$6{\times}32768$ & WUSH-KV & 41.34 & 34.97 \\
$6{\times}32768$ & \method{} $J{=}2$ ($\mA_0$, ours) & \textbf{93.56} & \textbf{87.84} \\
$6{\times}32768$ & \method{} $J{=}2$ (per-head, ours) & 90.81 & 86.81 \\
\bottomrule
\end{tabular}
\end{table}

\begin{table}[htbp]
\centering
\caption{\textbf{MLA latent compression on \texttt{DeepSeek-V2-Lite-Chat}:} \method{} cuts $\mM$-NMSE nearly $5\times$ at $7.89\times$ smaller KV ($27$ layers, $d{=}576$, $146$ vs.\ $1{,}152$ B/tok-layer; chunked WT-2, sink $16$/recent $128$; $\mM$-NMSE: $\E[\|\ve\|_{\mM}^2]/\E[\|\vk\|_{\mM}^2]$).
Timings use eager PyTorch (no fused $d{=}576$ kernel).
\textbf{Bold}: best compressed entry.}
\label{tab:deepseek_v2_lite_app}
\resizebox{0.92\textwidth}{!}{%
\begin{tabular}{lccccc}
\toprule
Method (Shared MLA Latent) & KV B/tok-layer ($\downarrow$) & Real-Key $\mM$-NMSE ($\downarrow$) & Encoder, 27 layers ($\downarrow$, ms) & WT 2K PPL ($\downarrow$) & WT 8K PPL ($\downarrow$) \\
\midrule
BF16 (uncompressed) & 1,152 ($1.00\times$) & 0.0000 & -- & 8.1167 & 7.2143 \\
\midrule
Rotated Symm.\ INT2 & $\sim 148$ ($7.8\times$) & 0.1146 & \textbf{7.45} & 8.6200 & 7.8049 \\
\method{} ($\mM_\lambda$-orth., 1-step, ours) & \textbf{146} ($\mathbf{7.89\times}$) & 0.0689 & 182.56 & 9.4680 & 8.5197 \\
\method{} ($J{=}2$, $\mA_0$, ours) & \textbf{146} ($\mathbf{7.89\times}$) & -- & -- & 8.7079 & 7.7999 \\
\method{} ($J{=}2$, per-head $\mN(\mA)$, ours) & \textbf{146} ($\mathbf{7.89\times}$) & \textbf{0.0235} & 473.35 & 8.6559 & 7.7394 \\
\method{} ($J{=}3$, per-head $\mN(\mA)$, ours) & 218 ($5.28\times$) & -- & -- & \textbf{8.1963} & \textbf{7.2970} \\
\bottomrule
\end{tabular}}
\end{table}

\begin{table}[htbp]
\centering
\caption{\textbf{YaRN~\citep{peng2024yarn} $\times 4$ 2K perplexity reference (\texttt{Qwen3-8B}, $145$ seqs):} BF16 $9.7853$; $\Delta$ is the left entry minus BF16; ``(ours)'' marks \method{}; TQ: TurboQuant~\citep{turboquant2026}.}
\label{tab:lowbit_145_app}
\begin{tabular}{lccc}
\toprule
Method & Key \bpe & PPL ($\downarrow$) & $\Delta$ ($\downarrow$) \\
\midrule
\method{} $J{=}2$ (ours) / WUSH & 2.125 & 9.8996 / 10.588 & +0.114 \\
OSCAR-K / TQ 2.5 & 2.25 / 2.75 & 10.170 / 10.381 & +0.384 \\
\method{} $J{=}3$ (ours) / WUSH & 3.117 / 3.125 & 9.7975 / 9.882 & +0.012 \\
\method{} $J{=}4$ (ours) / WUSH & 4.125 & 9.7857 / 9.795 & +0.000 \\
\bottomrule
\end{tabular}
\end{table}

\FloatBarrier
\subsection{Evaluation Metrics, Baseline Protocols, and Reproducibility}
\label{app:repro_metrics}

\paragraph{Formal definitions of LogitNMSE and Forward Attention KL.}
On four held-out length-$L=2048$ WikiText-2 sequences (and analogously at $L\in\{8192,32768\}$ in \tabref{tab:w2_w3_app}) across all $36$ layers and $32$ query heads ($g \in \{1,\ldots,32\}$, $256$ sampled query positions $i_r$ per sequence), let $\mathcal{J}_r=\{j: 0 < j \le i_r\}$ exclude the BF16 attention sink $j=0$.
Writing raw scaled causal logits $z_{r,j}$ and compressed logits $\widehat{z}_{r,j}$ with slice means $\bar{z}_r = |\mathcal{J}_r|^{-1}\sum_{j\in\mathcal{J}_r} z_{r,j}$, we report pooled variance-normalized error and full-support forward KL:
\begin{equation}
\mathrm{LogitNMSE} := \frac{\sum_{\text{seq,layer},g,r}\sum_{j\in\mathcal{J}_r}(z_{r,j}-\widehat{z}_{r,j})^2}{\sum_{\text{seq,layer},g,r}\sum_{j\in\mathcal{J}_r}(z_{r,j}-\bar{z}_r)^2},
\qquad
\mathrm{Forward\ KL} := \E_{\text{seq,layer},g,r}\!\left[\KL\big(\vp_r\,\|\,\widehat{\vp}_r\big)\right],
\end{equation}
where $\vp_r=\softmax(z_{r,0:i_r})$ and $\widehat{\vp}_r=\softmax(\widehat{z}_{r,0:i_r})$ include full causal support $\{0,\ldots,i_r\}$.
Similarly, key-space $\mM$-NMSE denotes $\E[\|\ve_{\mA}(\vk)\|_{\mM}^2]/\E[\|\vk\|_{\mM}^2]$.

\paragraph{Hardware, software stack, and compute budget.}
All experiments ran on NVIDIA H200 NVL ($141$~GB) GPUs: $1$ GPU per solo serving or microbenchmark run and $2$--$4$ GPUs in parallel for offline evaluation queues ($\sim 200$ H200 GPU-hours total).
Offline evaluations use PyTorch~2.11.0 (CUDA~12.8), Triton~3.6.0, and Transformers~5.21.0; packed SGLang serving uses PyTorch~2.9.1 (CUDA~12.8), Triton~3.5.1, and \ificmlshowauthors our SGLang fork\else our anonymized SGLang fork\fi{} built on NOVA-KV's two-tier pool.
Per-model calibration fitting on \texttt{Qwen3-8B} takes $\sim 4$~min on one H200 from the pre-captured $128{\times}32\mathrm{K}$ ($4.19\mathrm{M}$-token) cache (excluding that one-time forward capture pass). Evaluation runtimes are $5$--$20$~min for a 32K WikiText-2 PPL pass, $1.5$--$4.5$~h per method for a 32K RULER NIAH-8 sweep, and $\sim 3.7$~h for the full \texttt{GPT-OSS-20B} SGLang suite.
In SGLang, packed pools bypass BF16 radix-tree page sharing on re-prefill, forfeiting radix prefix caching ($51.5$--$74.9$~s warm-prefix TTFT vs.\ $0.96$~s for FP8; full FP8 accuracy appears in \tabref{tab:qwen3_controlled}, \tabref{tab:serving_main}, and \tabref{tab:multi_arch}).

\paragraph{Baseline protocols and bit accounting.}
To explain subtle gaps against published numbers, we note five protocol details:
\begin{itemize}[leftmargin=1.25em,itemsep=2pt,topsep=2pt]
\item \textbf{OSCAR and OptR:} For OSCAR, the controlled \texttt{Qwen3-8B} runs (\tabref{tab:qwen3_controlled}) use the public \texttt{OSCAR-RotationZoo} 20K-token QQT/SST key/value rotations with K/V clip ratios $0.96$ and $0.92$ (compared with \method{}'s $4.19\mathrm{M}$ moment tokens and $49\mathrm{K}/16\mathrm{K}$ reservoir), reproducing published 32K NIAH-8 accuracy ($86.97\%$ here vs.\ $86.3\pm 0.6\%$ in \citet{oscar2026}).
For OptR~\citep{optr2026}, we run the FineWeb-calibrated \texttt{Qwen3-8B} rotations and post-RoPE key mean ($2.250$~\bpe\ for both K and V, clip ratios $0.96$ and $0.92$) under our shared harness.
\item \textbf{TurboQuant 2.5:} Without QJL residual ($2.750$~\bpe), \tabref{tab:qwen3_controlled} evaluates TurboQuant 2.5 with a leading 64/64 coordinate split (3 bits for the leading 64 channels, 2 bits for the remaining 64).
At $2.5$~\bpe\ without QJL, that split strongly outperforms RoPE-pair channel selection ($8.5217$ vs.\ $11.8627$ on 32K PPL), which becomes helpful only at $3.5$ bits with QJL.
\Tabref{tab:tq_qjl_rabitq_app} adds QJL-equipped TurboQuant 2.5+QJL ($64{\times}2\text{b}{+}64{\times}1\text{b}{+}1\text{b}$ QJL, $2.875$ key \bpe) and 3.5+QJL ($64{\times}3\text{b}{+}64{\times}2\text{b}{+}1\text{b}$ QJL, $3.875$ key \bpe) plus in-place rotated-binary RaBitQ (1-bit unbiased, $1.250$ key \bpe; 2-bit residual, $2.250$ key \bpe) under the identical \texttt{QuEST-2 V} protocol.
At $2.5$~\bpe, reallocating $1$~bit to QJL drops half of the PolarQuant channels to $1$~bit ($64{\times}2\text{b}{+}64{\times}1\text{b}$), inflating pre-QJL residual variance and causing PPL collapse, whereas $3.5{+}$QJL ($64{\times}3\text{b}{+}64{\times}2\text{b}{+}1\text{b}$ QJL) is stable yet still trails 2.125-\bpe\ \method{} on PPL and RULER-13 (while edging \method{} on NIAH-8, $96.91\%$ vs.\ $95.84\%$).
\item \textbf{WUSH-KV:} The WUSH-KV paper reports $76.87\%$ on the eight 32K NIAH subtasks~\citep{wushkv2026}.
Under our shared protocol, symmetric QuEST-2 scores $64.56\%$ ($9.0863$ 32K PPL), while asymmetric clipped INT2 keys and values (WUSH-KV (clipped), $2.25$~\bpe) raise NIAH-8 to $87.66\%$ and cut 32K PPL to $8.2030$.
Clipped INT2 values were run on \texttt{Qwen3-8B} only; on the other models, WUSH-KV uses symmetric QuEST.
\item \textbf{NOVA-KV and FP32 simulator metadata:} Offline tables charge \texttt{NOVA-KV} for VQ-2 plus one BF16 RMS scale ($2.125$ key \bpe; $2.25$~\bpe\ with NOVA INT2 V; $16\mathrm{K}$-token codebooks), though its simulator and SGLang pool keep FP32 key scales and value extrema.
All clipped INT2 rows in \tabref{tab:qwen3_controlled} (\texttt{NOVA-V}, \texttt{OSCAR-V}, clipped WUSH-KV, OSCAR, OptR) likewise keep FP32 scales/zero points in the reference Python routines.
Live \texttt{Qwen3-8B} SGLang (\tabref{tab:serving_main}, \tabref{tab:sglang_ruler13_app}) runs the exported FineWeb-Edu 32K bundle ($90.05\%$ vs.\ $90.06\%$ sim.; a $\sim 200$-token GPQA bundle collapses to $1.56\%$, $0.0\%$ NIAH-8).
On \texttt{GPT-OSS-20B} (\tabref{tab:multi_arch}), we run the released NOVA-KV bundle directly (temp.\ $1.0$, top-$p$ $1.0$, $5$ rollouts; LCB $n{=}131$ vs.\ $100$ in \citet{novakv2026}, Table~10).
\item \textbf{Windows and decoding:} Our reference simulator evaluates NIAH-8 with a shared $16/128$ sink/recent window (flush $128$) and greedy decoding, whereas WUSH-KV reports $64/256$ windows with flush $8$ and seed-averaged scores.
\end{itemize}

\paragraph{Seeds and code release.}
Manifests log seeds (calib.\ $0$, \texttt{GPT-OSS} $0$, TQ $42$, bootstrap $42$, SGLang $1,777$), splits ($75\%/25\%$), RoPE modes, and buffers.
\ificmlshowauthors Code, fused Triton/WGMMA CUDA kernels, SGLang patches, calibration scripts, and tests will be released publicly.\else Anonymized code, fused Triton/WGMMA CUDA kernels, SGLang patches, calibration scripts, and tests are in the supplementary archive.\fi

\end{document}